\documentclass[10pt,twocolumn,letterpaper]{article}

\usepackage[pagenumbers]{arxiv/cosae_arxiv}

\usepackage{amsmath,amsfonts,bm}

\def\eqref#1{equation~\ref{#1}}

\def\1{\bm{1}}

\DeclareMathAlphabet{\mathsfit}{\encodingdefault}{\sfdefault}{m}{sl}
\SetMathAlphabet{\mathsfit}{bold}{\encodingdefault}{\sfdefault}{bx}{n}

\usepackage{colortbl}
\usepackage{tikz}
\usepackage{xspace}
\usetikzlibrary{arrows.meta}
\usepackage{pgfplots}  %
\pgfplotsset{compat=1.18}
\usepgfplotslibrary{groupplots}
\usetikzlibrary{calc}
\pgfplotsset{compat=1.18}
\definecolor{ourmethod}{RGB}{225,239,252}
\newcommand{\best}[1]{\ensuremath{\mathbf{#1}}}
\newcommand{\second}[1]{\ensuremath{\underline{#1}}}
\newcommand{\std}[1]{\ensuremath{\,{\color{black!50}\scriptstyle\pm#1}}}

\newcommand{\cmark}{\ensuremath{\checkmark}}
\newcommand{\xmark}{\ensuremath{\times}}
\usepackage{multirow}
\usepackage{etoc}
\usepackage{placeins}

\newcommand{\methodName}{\textsc{CoSAE}}
\newcommand{\method}{\methodName\xspace}
\newcommand{\methodFull}{\textsc{Consistent SAE}\xspace}

\definecolor{cvprblue}{rgb}{0.21,0.49,0.74}
\usepackage[pagebackref,breaklinks,colorlinks,allcolors=cvprblue]{hyperref}

\def\confName{CVPR}
\def\confYear{2027}

\title{\method: Teaching Sparse Autoencoders a Trick for Semantic Consistency}

\author{%
\fontsize{11}{13}\selectfont
Eyad Alshami$^{1,2}$ \hspace{0.8em}%
Ada G\"org\"un$^{1}$ \hspace{0.8em}%
Robin Hesse$^{1}$ \hspace{0.8em}%
Jonas Fischer$^{1}$ \hspace{0.8em}%
Wolfgang Stammer$^{1}$ \hspace{0.8em}%
Bernt Schiele$^{1,2}$\\[0.5em]
{\normalsize $^{1}$Max Planck Institute for Informatics, Saarland Informatics Campus, Germany}\\
{\normalsize $^{2}$RTG Neuroexplicit Models of Language, Vision, and Action, Saarbr\"ucken, Germany}\\[0.3em]
{\tt\small \{ealshami, agoerguen, rhesse, jonas.fischer, wolfgang.stammer, schiele\}@mpi-inf.mpg.de}%
}

\AddToHook{cmd/@maketitle/after}{%
    \noindent\begin{minipage}{\textwidth}
        \captionsetup{type=figure}
        \centering
        \input{arxiv/image/teaser_opt1}
        \caption{%
        \textbf{\method learns more semantically consistent representations.} (a) First three PCA components of SAE activations, shown as RGB. PCA is shared across images of each class, separately for each model. \method produces more consistent patterns for semantically related regions despite differences in appearance and context. (b) Relative gains over Vanilla MSAE show improved concept localization, concept consistency (C²), representation consistency, and decoder stability.
        }
        \label{fig:teaser}
    \end{minipage}\par
    \vspace{12pt}
}

\begin{document}
\maketitle
\begin{abstract}
Sparse autoencoders (SAEs) learn sparse decompositions of neural network activations through reconstruction and sparsity objectives, supporting concept discovery, model interpretation, and steering through feature interventions. A common limitation of SAEs is that they can learn different codes for semantically related regions.
To account for this problem, we introduce Consistent SAE (\method), which augments patch-level SAE training with a semantic contrastive objective. Using patch affinities from a frozen teacher encoder (e.g. DINO) as a proxy for semantic relatedness, \method encourages similar sparse codes for related patches and dissimilar sparse codes for unrelated patches within each image. Within a Matryoshka SAE, we apply this objective to selected nested prefixes, leaving the final group of concepts without direct semantic supervision to retain capacity for patch-specific variation.
We extensively evaluate \method across several datasets and tasks using complementary measures of concept quality, spatial localization, and representation consistency. \method improves both Locality and Locality consistency over the baselines, and substantially increases representation consistency within and across images. The learned concepts enable more successful steering of downstream vision-language models while requiring interventions on fewer concepts than the baselines. More broadly, this work suggests that external semantic signals can be a practical lever for shaping what SAEs learn, beyond reconstruction and sparsity alone.
Code is available at \mbox{\href{https://github.com/eyad-al-shami/CoSAE}{\nolinkurl{github.com/eyad-al-shami/CoSAE}}}.
\end{abstract}

\section{Introduction}

In the context of interpretability, sparse autoencoders (SAEs) have been successfully employed to identify interpretable directions in a model's embedding space. To this end, they learn a sparse, linear decomposition of the model's activations~\citep{templeton2026scaling, rajamanoharan2024improving, lim2025sparse, rao2024discover, thasarathan2025universal}, where the learned dictionary elements (often called concepts) ideally capture coherent semantic content from which the original activations can be reconstructed. To interpret visual representations, it is particularly useful to examine not only \textit{which} concepts activate, but also \textit{where} they activate in an image. This has led to a focus on \textit{patch-level} SAEs, which produce a spatial activation map for each concept~\citep{lim2025sparse,wittenmayer2026cfm}.

However, a common limitation of SAEs is that reconstruction and sparsity objectives alone do not explicitly encourage patches depicting the same concept to activate the same concepts. %
As a result, %
two patches depicting similar semantic context can be reconstructed well while using different SAE concepts, leading to activation maps that do not consistently indicate where that content appears; see \cref{fig:teaser}. %
Motivated by this observation, we ask: \textbf{\textit{how should concept activations be related across patches in the same image? }}

Recent work has explored similar questions, focusing on semantic and structural relationships that can guide SAE feature learning~\citep{
monoloss, bhalla2025temporal,dokme2026spatiotemporal}. However, the role of \textit{patch relationships} remains underexplored in the context of SAEs.

To close this gap, we introduce Consistent SAE (\method), a patch-level SAE with a contrastive learning objective that uses the semantic information captured by a teacher foundation model (\eg DINOv3~\citep{simeoni2025dinov3}) to compute patch affinities.
For each patch, we use these affinities to form positive and negative pairs with other patches within the same image. During SAE training, the objective encourages related patches to activate similar combinations of concepts and unrelated patches to activate different combinations. This supervision acts directly on the sparse codes, encouraging semantically related patches to activate similar combinations of concepts even when they are spatially separated (\cref{fig:teaser}).

We build on Matryoshka SAEs (MSAE), whose nested dictionaries are designed to retain concepts at different levels of detail~\citep{bussmann2025matryoshka}. Inspired by selective consistency in Temporal SAEs~\citep{bhalla2025temporal}, we apply our semantic consistency objective to selected cumulative prefixes, leaving the final group of concepts without direct semantic supervision. This encourages consistency in the supervised concepts while allowing the remaining concepts to capture visual details needed for reconstruction.
Experimentally, we show that beyond improving concept consistency and localization, \method enables more selective steering of a downstream vision-language model, \eg in the context of image captioning while better preserving the remaining scene content.

In summary, our contributions are threefold:
\textbf{(1) Semantic supervision for patch-level SAEs.}
We introduce a teacher-guided objective that encourages semantically related patches to activate shared high-level concepts while preserving capacity for local variations.
\textbf{(2) More consistent, localized, and stable features.}
We show empirically that \method improves representation consistency within and across images, spatial localization, semantic consistency, and decoder stability compared with baseline SAEs.
\textbf{(3) Downstream utility through selective steering.}
\method enables more successful steering of a downstream VLM with fewer concept interventions, suppressing target objects in captions while preserving other scene content.

\section{Related work}

\paragraph{Mechanistic interpretability and sparse autoencoders.}
Mechanistic interpretability seeks to understand the concepts encoded in a model and how they contribute to its behavior~\citep{olah2020zoom,Fel:2023:HAU,Conmy:2023:TAC}. A major challenge in this context is that individual neurons can respond to multiple concepts, making model representations difficult to interpret through neurons alone~\citep{bricken2023monosemanticity,Olah:2017:FVZ,Elhage:2022:TMS,Hesse:2025:DPC}. Sparse autoencoders (SAEs) aim to address this issue by reconstructing dense, polysemantic activations through a large dictionary with only a small number of active concepts per input~\citep{makhzani2013k, yun2021transformer,sharkey2022superposition, huben2024sparse,Costa:2025:FFH}. Ideally, each learned concept responds to a coherent semantic pattern, making the model's representations easier to interpret.
Various SAEs have been proposed, addressing different aspects of such decomposition. BatchTopK controls sparsity across a batch, allowing the number of active concepts to vary between inputs~\citep{bussmann2024batchtopk}. Matryoshka SAEs train nested dictionaries to retain general concepts alongside more specific concepts~\citep{bussmann2025matryoshka}. In vision, PatchSAE applies a shared SAE to patch representations, producing spatial activation maps that support the analysis of local visual concepts~\citep{lim2025sparse}. We combine the patch-level setting with a Matryoshka dictionary and BatchTopK sparsity.

\paragraph{Consistency-aware SAE training.}
The above design choices control sparsity and concept granularity, but do not directly require patches depicting similar semantic content to represent it through consistent combinations of SAE concepts. Recent methods introduce additional training criteria to encourage consistency. MonoLoss~\citep{monoloss} optimizes the monosemanticity score~\citep{pach2025monosemantic} using semantic similarities between images from a frozen encoder. Its image-based formulation encourages coherent sets of activating images, but does not directly supervise a concept’s spatial activation pattern within an image.
Guided SAEs~\cite{harle:2025:MGM} use concept labels to encourage more monosemantic SAE concepts.
Cross-sample consistency regularization~\cite{Jin:2026:csc} reduces feature splitting~\cite{bricken2023monosemanticity,Leask:2025:SAD} by penalizing co-activation among SAE concepts with similar decoder directions.
Temporal SAEs~\citep{bhalla2025temporal} draw on the intuition that semantic content can persist across adjacent language tokens while syntactic properties vary more locally. They add a contrastive objective to a selected group of Matryoshka SAE concepts, encouraging consistency while leaving the remaining concepts available to reconstruct local variations, a strategy we also employ. Spatiotemporal SAEs~\citep{dokme2026spatiotemporal} apply related constraints to the video domain, pairing patches at the same spatial position
across consecutive frames and neighboring patches within a frame. Spatial-SAE~\cite{mencattini2026independencepriorsaesfragments} uses a graph-based smoothness penalty to encourage spatially neighboring patches to have similar sparse codes. %
In contrast to the above works, our focus is on improving the consistency of SAE concept activations across semantically related, patches within an image, even when these patches are not neighboring patches.

\section{\methodFull}

\begin{figure*}[t]
    \centering
    \input{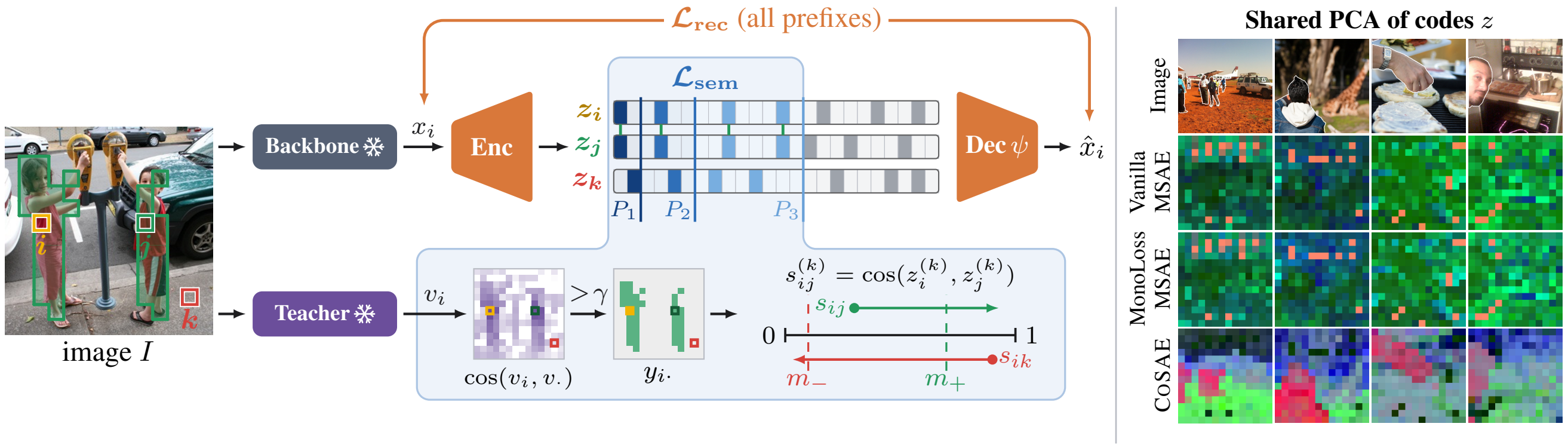}
    \caption{\textbf{\method distills semantic correspondence from a teacher into SAE codes.} The SAE (top) maps frozen backbone features $x_i$ to sparse Matryoshka codes $z_i$ and reconstructs the backbone features using $\mathcal{L}_{\mathrm{rec}}$. A frozen teacher (bottom) marks patches whose similarity to an anchor patch $i$ exceeds $\gamma$ as related. The semantic loss $\mathcal{L}_{\mathrm{sem}}$ pushes the code similarity of related patches $j$ above $m_+$ and of unrelated patches ($k$, red) below $m_-$. It acts only on the prefixes $P_1$--$P_3$, leaving the last group free for patch-specific detail. \textit{Right:} PCA of SAE codes over four COCO images. Although supervision uses only pairs within an image, \method assigns person patches consistent codes across images, whereas Vanilla MSAE and MonoLoss MSAE do not.}
    \label{fig:method-tikz}
\end{figure*}

We propose \method (\cref{fig:method-tikz}), a patch-level SAE that reconstructs a frozen backbone's representations while encoding semantic information in its concept activation patterns. An external teacher provides semantic supervision, encouraging semantically related patches to activate similar combinations of concepts.

\subsection{Background: Patch-level Matryoshka SAE}

We build on a Matryoshka SAE (MSAE)~\citep{bussmann2025matryoshka} applied to patch representations. Given an image $I$, a frozen vision encoder produces $N$ patch representations $x_i\in\mathbb{R}^{d}$, $i=1,\ldots,N$. Following PatchSAE~\citep{lim2025sparse}, a shared patch-level SAE maps each representation to a nonnegative \emph{sparse code} $z_i\in\mathbb{R}_{\geq 0}^{M}$, where $M$ is the dictionary size. We refer to each dictionary entry as a \emph{concept}, whose activation for patch $i$ is the corresponding entry of $z_i$. A concept's activations across all patches form its \emph{activation map}.

The Matryoshka dictionary is divided into $G$ disjoint, ordered groups of concepts. During training, these groups are combined into cumulative prefixes. For example, with $G=4$ groups $g_1,\ldots,g_4$, the prefixes are $P_1=[g_1]$, $P_2=[g_1,g_2]$, $P_3=[g_1,g_2,g_3]$, and $P_4=[g_1,\ldots,g_4]$, the full dictionary. The prefix code $z_i^{(k)}$ keeps the activations of $z_i$ in $P_k$ and sets the rest to zero.

A shared decoder $\psi$ reconstructs $x_i$ from each prefix code $z_i^{(k)}$. The standard training objective combines the reconstruction loss
\begin{equation}
    \mathcal{L}_{\mathrm{standard}}
    =
    \underbrace{
        \frac{1}{G}\sum_{k=1}^{G}
        \left\|
            x_i-\psi\!\left(z_i^{(k)}\right)
        \right\|_2^2
    }_{\mathcal{L}_{\mathrm{rec}}}
    ,
    \label{eq:msae-standard}
\end{equation}
with sparsity enforced by BatchTopK~\citep{bussmann2024batchtopk}. %
The nested prefixes and the way the reconstruction loss is applied encourage earlier prefixes to reconstruct the input using fewer concepts, while later groups can refine that reconstruction. The full training objective and the encoder and decoder architecture are in \cref{app:sae-details}. %

\subsection{Semantic consistency objective}\label{sec:method:semantic}
We augment the standard Matryoshka SAE objective with a contrastive loss that encourages similar activation patterns for semantically related patches and dissimilar patterns for unrelated patches. Applying this loss to the entire code can, however, conflict with faithful reconstruction because semantically related patches may still differ in visual details that the SAE needs to preserve.

To balance these objectives, we use the MSAE nested dictionary structure to encourage shared semantic information in earlier groups. Inspired by selective consistency in Temporal SAEs~\citep{bhalla2025temporal}, we apply semantic consistency regularization only to the first $G-1$ prefixes, $P_1,\ldots,P_{G-1}$. This leaves the last group free to retain capacity for patch-specific variation. \Cref{app:group-analysis} analyzes what each group encodes. All groups, including the final one, are still trained for reconstruction via $\mathcal{L}_{\mathrm{standard}}$.
To supervise these prefixes, we specify which patch pairs within an image should have similar or dissimilar sparse codes. We derive these pairwise targets from a frozen teacher without requiring ground-truth labels.

\paragraph{Teacher-defined patch relations.}
For each patch $i$ in image $I$, we extract a feature $v_i$ from
a frozen teacher, DINOv3~\citep{simeoni2025dinov3}, and use
feature similarity as a proxy for semantic relatedness.
Following the approach of~\citep{wysoczanska2024clipdinoiser},
we construct an affinity map and threshold it to obtain binary pair
targets $y_{ij}=\mathbf{1}[\operatorname{cos}(v_i,v_j)>\gamma]$
for $i\neq j$, where the threshold $\gamma$ is shared across images.
Pairs above the threshold are positive ($y_{ij}=1$), and the remaining
pairs are negative ($y_{ij}=0$).

\paragraph{SAE-code similarity.}
For a supervised prefix $P_k$, we measure code similarity between an anchor patch $i$ and each other patch $j\neq i$ in the same image as $s_{ij}^{(k)}=\operatorname{cos}(z_i^{(k)},z_j^{(k)})$.

\paragraph{Two-margin contrastive loss.}
\method encourages positive pairs to have SAE-code similarity
above $m_+$ and negative pairs to have similarity below $m_-$,
with $0\leq m_-\leq m_+\leq 1$. Thus, $\gamma$ determines
which pairs are related, whereas $m_+$ and $m_-$ specify
the desired similarity of their SAE codes.

Let $\mathcal{N}_i^+$ and $\mathcal{N}_i^-$ contain the teacher-defined positive and negative partners of anchor patch $i$ in the same image, excluding $i$ itself. Let $\mathcal{A}$ contain all anchors across the training batch for which both partner sets are nonempty. For each $i\in\mathcal{A}$ and prefix $P_k$, we define the mean positive and negative pair penalties as
\begin{equation}
\begin{aligned}
    \ell_{i,+}^{(k)}
    &= \frac{1}{|\mathcal{N}_i^+|}
       \sum_{j\in\mathcal{N}_i^+}
       \operatorname{softplus}\!\left(
       \frac{m_+-s_{ij}^{(k)}}{\tau}\right), \\
    \ell_{i,-}^{(k)}
    &= \frac{1}{|\mathcal{N}_i^-|}
       \sum_{j\in\mathcal{N}_i^-}
       \operatorname{softplus}\!\left(
       \frac{s_{ij}^{(k)}-m_-}{\tau}\right),
\end{aligned}
\end{equation}
where $\operatorname{softplus}(t)=\log(1+e^t)$ and
$\tau>0$ controls the sharpness of the penalties.
We weight both terms equally and average over anchors
\begin{equation}
    \mathcal{L}_{\mathrm{sem}}(P_k)
    = \frac{1}{2|\mathcal{A}|}
      \sum_{i\in\mathcal{A}}
      \left(\ell_{i,+}^{(k)}+\ell_{i,-}^{(k)}\right).
    \label{eq:semantic-prefix-loss}
\end{equation}

Both margins are soft, so penalties decrease smoothly and remain nonzero once a margin is met.

\paragraph{Overall objective.}
The total objective adds the semantic losses on the supervised prefixes to the standard objective
\begin{equation}
    \mathcal{L}_{\mathrm{total}} = \mathcal{L}_{\mathrm{standard}}
    + \lambda_{\mathrm{sem}}\sum_{k=1}^{G-1}\omega_k\mathcal{L}_{\mathrm{sem}}(P_k),
    \label{eq:method-objective}
\end{equation}
where $\lambda_{\mathrm{sem}}$ controls the strength of semantic supervision and the nonnegative weights $\omega_k$ satisfy $\sum_{k=1}^{G-1}\omega_k=1$.

\paragraph{Gradients through BatchTopK.}
Semantic consistency should influence which concepts related patches activate. However, BatchTopK blocks gradients through discarded activations, preventing the semantic loss from directly encouraging those concepts to become active. We therefore use a straight-through estimator in the semantic-loss branch.

Let $a_i^{(k)}\in\mathbb{R}_{\geq 0}^{M}$ denote the post-ReLU activations before BatchTopK, with entries outside the supervised prefix $P_k$ set to zero. We define
\begin{equation}
    \tilde{z}_i^{(k)} = a_{i}^{(k)}+ \operatorname{sg}\!\left(z_i^{(k)}-a_{i}^{(k)}\right),
    \label{eq:semantic-ste}
\end{equation}
where $\operatorname{sg}$ stops the gradient. We compute $s_{ij}^{(k)}=\operatorname{cos}(\tilde{z}_i^{(k)},\tilde{z}_j^{(k)})$. The forward pass retains $\tilde{z}_i^{(k)}=z_i^{(k)}$, so the loss measures similarity between sparse codes. The backward pass bypasses BatchTopK, allowing semantic gradients to reach positive pre-selection activations even when discarded. The ReLU derivative and the reconstruction branch remain unchanged.

\section{Experimental Evaluations}

\begin{table*}[t!]
\centering
\caption{\textbf{Semantic supervision increases within-region consistency while reducing similarity to surrounding patches.} Within-image cosine similarity of sparse patch codes, scaled by 100 (mean $\pm$ sample standard deviation over four seeds). \textsc{Same} compares distinct patches sharing a semantic label, while \textsc{Rest} compares patches of that label with all remaining patches in the image, including unlabeled background. Scores are label-balanced. Bold and underline indicate the best and second-best means in each column, respectively.}
\label{tab:representation-consistency}
\label{tab:main-comparison}
\small
\setlength{\tabcolsep}{9pt}
\renewcommand{\arraystretch}{1.18}
\setlength{\medmuskip}{1mu}
\begin{tabular}{l*{6}{c}}
\toprule
& \multicolumn{2}{c}{VOC} & \multicolumn{2}{c}{COCO-Stuff}
& \multicolumn{2}{c}{PartImageNet} \\
\cmidrule(lr){2-3}\cmidrule(lr){4-5}\cmidrule(lr){6-7}
Model & Same $\uparrow$ & Rest $\downarrow$ & Same $\uparrow$ & Rest $\downarrow$
& Same $\uparrow$ & Rest $\downarrow$ \\
\midrule
Vanilla MSAE & $46.46$\std{0.41} & \second{21.75}\std{0.41} & $43.98$\std{0.04} & \second{20.61}\std{0.04} & $44.49$\std{0.54} & \second{21.74}\std{0.33} \\
MonoLoss MSAE & \second{47.37}\std{0.34} & $21.99$\std{0.30} & \second{45.10}\std{0.21} & $21.28$\std{0.35} & \second{45.75}\std{0.58} & $22.21$\std{0.58} \\
\rowcolor{ourmethod} \method & \best{58.01}\std{0.25} & \best{13.78}\std{0.08} & \best{57.94}\std{0.20} & \best{19.21}\std{0.02} & \best{55.79}\std{0.08} & \best{11.31}\std{0.12} \\
\bottomrule
\end{tabular}
\end{table*}

\begin{figure*}[t]
    \centering
    \input{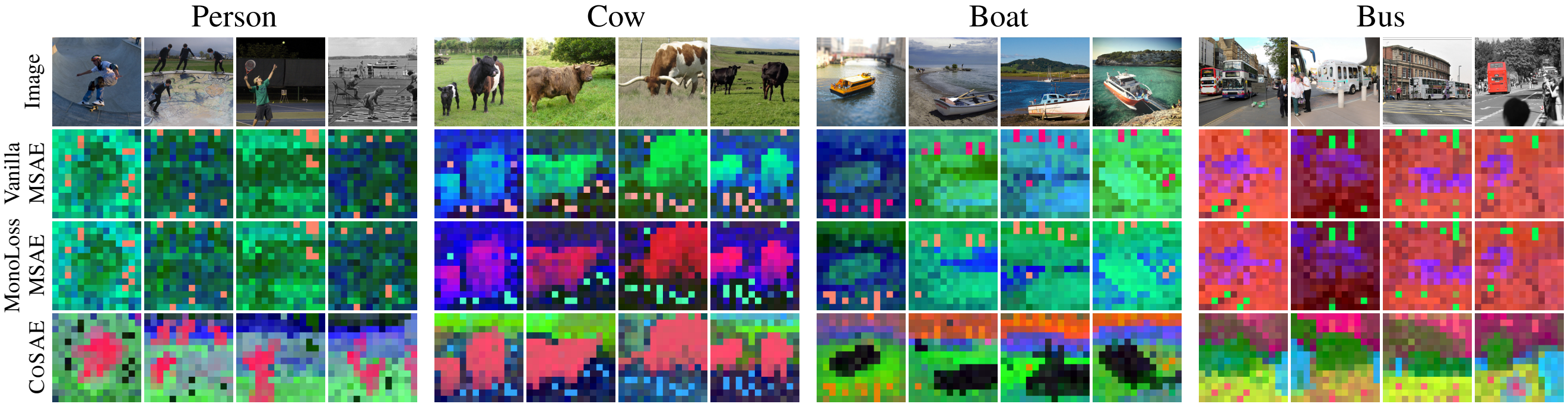}
    \caption{\textbf{\method aligns SAE codes with semantic structure.} Shared PCA of patch-level SAE codes (first three components as RGB) for four COCO images per class, fit separately for each model. \method gives the object one consistent color across images, while the Vanilla MSAE and the MonoLoss MSAE do not.}
    \label{fig:pca-classes}
\end{figure*}

We evaluate whether teacher-guided semantic supervision improves the organization and downstream utility of patch-level SAE concepts. We first examine representation consistency and single-concept localization, then test whether the concepts enable more selective steering of a vision-language model. Additional analyses assess semantic consistency beyond segmentation labels, dictionary reproducibility, and information preservation.

\paragraph{Baselines.}
We compare three training objectives on a common Matryoshka SAE architecture~\citep{bussmann2025matryoshka}. Vanilla MSAE is trained with reconstruction and BatchTopK sparsity. MonoLoss MSAE adds a patch-level adaptation of MonoLoss~\citep{monoloss}, detailed in \cref{app:patch-monoloss}. \method adds our teacher-guided semantic consistency objective (\cref{eq:method-objective}). The architecture, reconstruction objective, training data, and optimization settings are shared across methods. The steering experiment compares \method with Vanilla MSAE and random concept interventions.

\paragraph{Training setup.}
\label{sec:experimental-setup}
We train all SAEs for three epochs on CC3M~\citep{CC3M}, using frozen CLIP ViT-B/16 patch features after the final visual projection~\citep{clip}. Each dictionary has 4096 concepts (expansion factor 8) with BatchTopK sparsity at $k=20$~\citep{bussmann2024batchtopk}, in four groups whose cumulative prefixes cover $6.25\%$, $18.75\%$, $43.75\%$, and $100\%$ of the dictionary. For \method, a frozen DINOv3 ViT-B/16 teacher~\citep{simeoni2025dinov3} supervises the first three prefixes. Unless otherwise stated, evaluations use the full dictionary. We report means and sample standard deviations over four seeds (six seed pairs for decoder stability). Training details are in \cref{app:training-settings}, and metric definitions and evaluation protocols in \cref{app:evaluation-protocol}. We ablate the straight-through estimator (\cref{app:ste}), sparsity $k$ (\cref{app:sparsity-k}), group sizes (\cref{app:layout}), the Matryoshka structure (\cref{app:non-matryoshka}), the teacher (\cref{app:alternative-teachers}), and the semantic loss (\cref{app:semantic-loss}).

\subsection{\texorpdfstring{Representation Consistency}{Representation Consistency}}\label{sec:experiments:consistency} 

We begin our evaluations by investigating: \textbf{(RQ1)} \emph{Does semantic supervision produce consistent concept activations?}
\method's objective encourages related patches to share concepts while retaining distinctions from their surroundings. We test this on the validation splits of PASCAL VOC 2012~\citep{voc}, COCO-Stuff~\citep{cocostuff}, and PartImageNet~\citep{partimagenet} (whole objects), using their segmentation masks only for evaluation. We first examine whether patches belonging to the same semantic region use similar combinations of concepts while remaining different from their context. Within each image, we measure cosine similarity between the sparse codes of patches sharing a label (\textsc{Same}), and between a target label's patches and all remaining patches, including background (\textsc{Rest}). Higher \textsc{Same} with lower \textsc{Rest} indicates agreement within regions rather than a uniform increase in similarity.

\cref{tab:representation-consistency} shows that \method increases \textsc{Same} by 11--14 points over Vanilla MSAE and 10--13 points over MonoLoss MSAE while reducing \textsc{Rest} on all datasets. Sensitivity to $\gamma$ and the margins $m_+,m_-$ is analyzed in \cref{app:sweep}.

\cref{fig:pca-classes} visualizes this structure by projecting patch-level sparse codes onto their first three principal components, with one PCA per class and model shared across its images. The projections reveal coherent object regions and consistent patterns across images for \method, whereas Vanilla MSAE and MonoLoss MSAE yield more fragmented representations. More examples are in \cref{app:more-pca}. Across images, \method also raises \textsc{Same}, although \textsc{Rest} rises as well (see \cref{app:across-image-representation}). Together, these results show that \method aligns SAE representations with semantic structure within and across images.

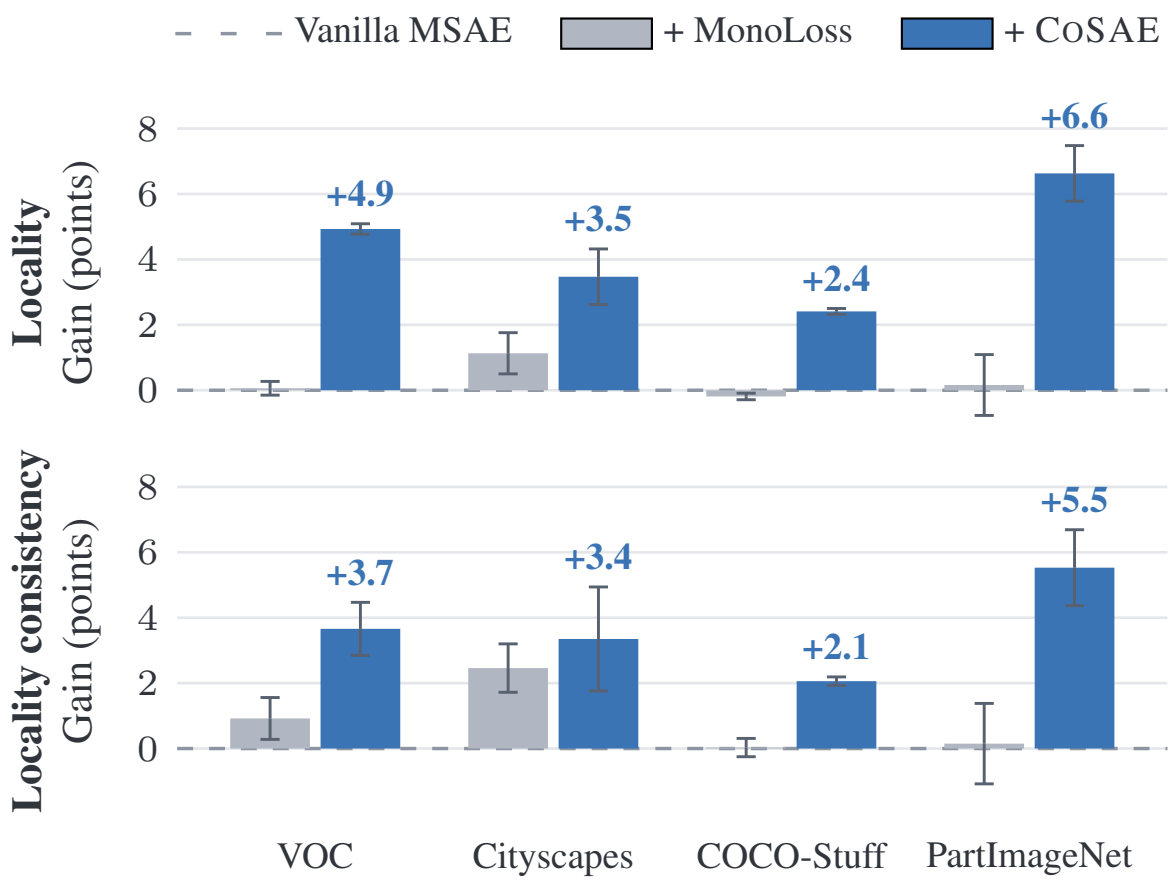
\begin{figure}[t!]
    \centering
    \definecolor{locBlue}{HTML}{3B74B4}
\definecolor{locGrey}{HTML}{B0B7C2}
\definecolor{locInk}{HTML}{30343B}
\definecolor{locError}{HTML}{586170}
\definecolor{locBaseline}{HTML}{8C95A1}
\definecolor{locGrid}{HTML}{E4E6E9}

\begin{tikzpicture}[
  locGainLabel/.style={
    anchor=south,
    xshift=8.5pt,
    yshift=3pt,
    inner sep=0pt,
    /tikz/font=\rmfamily\scriptsize\bfseries,
    text=locBlue
  }
]
\begin{groupplot}[
  group style={
    group size=1 by 2,
    vertical sep=0.12cm
  },
  scale only axis,
  width=6.55cm,
  height=2.25cm,
  ybar,
  /pgf/bar width=15pt,
  xmin=-0.58,
  xmax=3.58,
  ymin=-1.6,
  ymax=8.8,
  enlarge x limits=false,
  enlarge y limits=false,
  xtick={0,1,2,3},
  xticklabels={VOC,Cityscapes,COCO-Stuff,PartImageNet},
  ytick={0,2,4,6,8},
  /tikz/font=\rmfamily\scriptsize,
  xticklabel style={
    /tikz/font=\rmfamily\scriptsize,
    text=locInk
  },
  yticklabel style={
    /tikz/font=\rmfamily\scriptsize,
    text=locInk
  },
  ylabel style={
    /tikz/font=\rmfamily\footnotesize,
    text=locInk,
    align=center
  },
  axis background/.style={fill=white},
  axis lines*=left,
  axis line style={draw=none},
  tick style={draw=none},
  ymajorgrids,
  grid style={
    locGrid,
    line width=0.5pt
  },
  error bars/error bar style={
    locError,
    line width=0.55pt
  },
  error bars/error mark options={
    rotate=90,
    mark size=1.8pt,
    locError,
    line width=0.55pt
  },
  legend style={
    /tikz/font=\rmfamily\scriptsize,
    text=locInk,
    draw=none,
    fill=none,
    legend columns=3,
    /tikz/every even column/.append style={
      column sep=7pt
    }
  }
]

\nextgroupplot[
  ylabel={\textbf{Locality}\\Gain (points)},
  xticklabels={},
  legend to name=localityPaperLegend
]

\draw[
  locBaseline,
  dashed,
  line width=0.65pt
] (axis cs:-0.58,0) -- (axis cs:3.58,0);

\addlegendimage{
  line legend,
  locBaseline,
  dashed,
  line width=0.65pt
}
\addlegendentry{Vanilla MSAE}

\addplot[
  area legend,
  draw=none,
  fill=locGrey,
  /pgf/bar width=15pt,
  /pgf/bar shift=-8.5pt,
  error bars/.cd,
  y dir=both,
  y explicit
] coordinates {
  (0,0.06) +- (0,0.21)
  (1,1.13) +- (0,0.63)
  (2,-0.19) +- (0,0.10)
  (3,0.16) +- (0,0.93)
};
\addlegendentry{+ MonoLoss}

\addplot[
  area legend,
  draw=none,
  fill=locBlue,
  /pgf/bar width=15pt,
  /pgf/bar shift=8.5pt,
  error bars/.cd,
  y dir=both,
  y explicit
] coordinates {
  (0,4.93) +- (0,0.16)
  (1,3.47) +- (0,0.85)
  (2,2.41) +- (0,0.09)
  (3,6.63) +- (0,0.85)
};
\addlegendentry{+ \methodName}

\node[locGainLabel] at (axis cs:0,5.09) {+4.9};
\node[locGainLabel] at (axis cs:1,4.32) {+3.5};
\node[locGainLabel] at (axis cs:2,2.50) {+2.4};
\node[locGainLabel] at (axis cs:3,7.48) {+6.6};

\nextgroupplot[
  ylabel={\textbf{Locality consistency}\\Gain (points)}
]

\draw[
  locBaseline,
  dashed,
  line width=0.65pt
] (axis cs:-0.58,0) -- (axis cs:3.58,0);

\addplot[
  draw=none,
  fill=locGrey,
  /pgf/bar width=15pt,
  /pgf/bar shift=-8.5pt,
  error bars/.cd,
  y dir=both,
  y explicit
] coordinates {
  (0,0.92) +- (0,0.64)
  (1,2.46) +- (0,0.74)
  (2,0.03) +- (0,0.28)
  (3,0.15) +- (0,1.23)
};

\addplot[
  draw=none,
  fill=locBlue,
  /pgf/bar width=15pt,
  /pgf/bar shift=8.5pt,
  error bars/.cd,
  y dir=both,
  y explicit
] coordinates {
  (0,3.66) +- (0,0.81)
  (1,3.35) +- (0,1.59)
  (2,2.06) +- (0,0.13)
  (3,5.53) +- (0,1.16)
};

\node[locGainLabel] at (axis cs:0,4.47) {+3.7};
\node[locGainLabel] at (axis cs:1,4.94) {+3.4};
\node[locGainLabel] at (axis cs:2,2.19) {+2.1};
\node[locGainLabel] at (axis cs:3,6.69) {+5.5};

\end{groupplot}

\node[anchor=south]
  at ($(group c1r1.north)+(0,0.08cm)$)
  {\pgfplotslegendfromname{localityPaperLegend}};

\end{tikzpicture}
    \caption{\textbf{Semantic supervision improves concept localization.} Bars show mean gains over Vanilla MSAE in points, error bars indicate standard deviations over four seeds. \textsc{Locality} selects the best-matching concept for each image-label region, whereas \textsc{Locality consistency} uses one fixed concept per label across images. Absolute scores are reported in \cref{app:winner-locality}.}
    \label{fig:winner-locality-gain}
\end{figure}

\subsection{Concept Localization}
\label{sec:experiments:locality}

While our aim is not to turn SAEs into segmentation models, we next examine whether the consistency of complete sparse codes also holds for individual concepts: \textbf{(RQ2)} \emph{Does semantic supervision improve the accuracy and consistency of individual concept localization?}
We evaluate two complementary metrics~\citep{pham2026interpretable}. \textsc{Locality} measures how well an individual concept mask matches an annotated semantic region, selecting the best-matching concept separately for each image. \textsc{Locality consistency} instead selects one fixed concept per semantic label across images. This tests whether a concept consistently localizes the same semantic category, rather than allowing different concepts to represent it in different images.

\begin{figure*}[t!]
    \centering
    \resizebox{0.95\textwidth}{!}{%
        \input{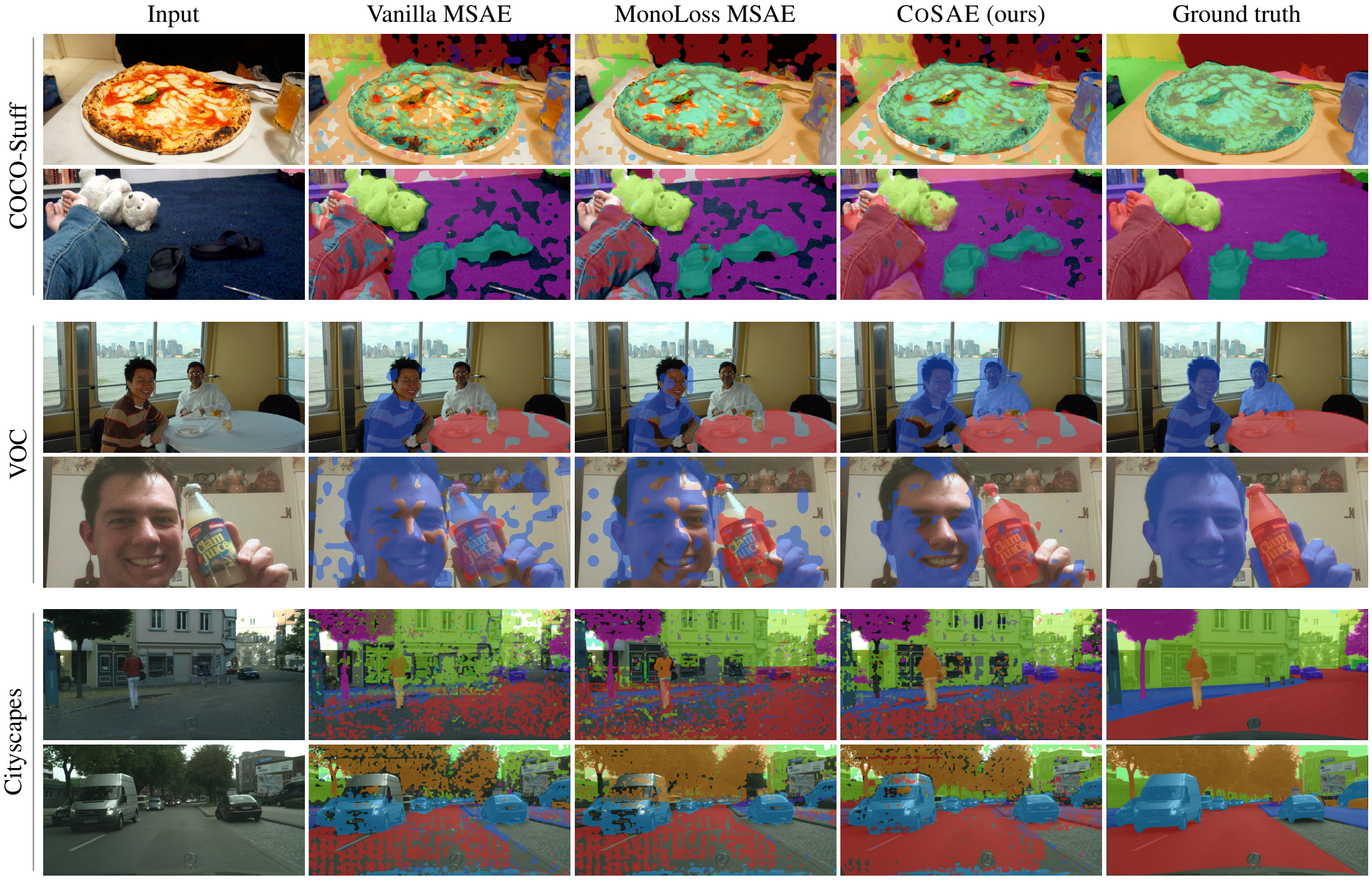}%
    }
    \caption{\textbf{Qualitative concept localization.}
    Two examples per dataset compare Vanilla MSAE,
    MonoLoss MSAE, and \method with ground truth segmentation.
    For each semantic label in an image, we overlay the
    single concept mask with the highest IoU against its
    ground-truth region. Colors correspond to ground-truth
    labels within each row, where overlapping masks blend colors.}
    \label{fig:qualitative-locality-seed42}
\end{figure*}

\cref{fig:winner-locality-gain} shows improvements in both metrics over Vanilla MSAE and MonoLoss MSAE across VOC, COCO-Stuff, PartImageNet, and Cityscapes~\citep{cityscapes}. On VOC, for example, \method improves \textsc{Locality} by 4.9 points and \textsc{Locality consistency} by 3.7 points over Vanilla MSAE. Thus, individual concepts localize semantic regions more accurately, and the gains persist when concept identity is fixed across images. \cref{fig:qualitative-locality-seed42} illustrates the improved localization through more complete and spatially coherent concept masks. Absolute scores are in \cref{app:winner-locality} and more examples in \cref{app:more-locality}. \Cref{app:all-prefix-supervision,app:prefix-weights} examine which prefixes to supervise, including all of them, and how to weight them.

\begin{table}[t!]
\centering
\caption{\textbf{Semantic supervision improves concept consistency
and decoder stability.}
Concept consistency (C$^2$)~\citep{c2} and decoder stability~\citep{fel2025archetypal} (mean $\pm$ sample standard deviation). C$^2$ uses DINOv2 or TIPSv2 as the semantic reference on ImageNet validation.  Decoder stability averages Hungarian-matched cosine scores over six seed pairs. Bold marks the best mean and underline the second best.
}
\label{tab:dictionary-quality}
\small
\setlength{\tabcolsep}{5pt}
\renewcommand{\arraystretch}{1.18}

\begin{tabular}{lccc}  %
\toprule
& \multicolumn{2}{c}{C$^2$ $\uparrow$} & Decoder \\
\cmidrule(lr){2-3}
Model & DINOv2 & TIPSv2 & stability $\uparrow$ \\
\midrule
Vanilla MSAE & $0.25$\std{0.002} & $0.19$\std{0.002} & \second{0.61}\std{0.003} \\
MonoLoss MSAE & \second{0.27}\std{0.002} & \second{0.21}\std{0.002} & $0.60$\std{0.001} \\
\rowcolor{ourmethod} \methodName & \best{0.30}\std{0.001} & \best{0.24}\std{0.001} & \best{0.63}\std{0.002} \\
\bottomrule
\end{tabular}
\vspace{-5pt}
\end{table}

\subsection{Concept Consistency}
\label{sec:experiments:c2}

We further examine semantic consistency beyond annotated categories: \textbf{(RQ3)} \emph{Do individual concepts respond to the same semantic content across different images?} C$^2$~\citep{c2} measures the semantic similarity of regions highlighted by a concept’s activation map across its strongest-activating images, capturing visual properties such as textures, materials, and parts~\citep{c2}.
We evaluate on ImageNet validation~\citep{imagenet} using DINOv2 features~\citep{oquab2024dinov2} as the semantic reference. Since training uses a DINOv3 teacher, we also use TIPSv2~\citep{tipsv2} as a second reference.

\cref{tab:dictionary-quality} shows that \method achieves higher C$^2$ than both Vanilla MSAE and MonoLoss MSAE under both references. Compared with Vanilla MSAE, scores increase from 0.25 to 0.30 with DINOv2 and from 0.19 to 0.24 with TIPSv2. These results complement the localization findings: the learned concepts exhibit greater semantic consistency across images, beyond their alignment with annotated categories. Qualitative examples are in \cref{app:c2-examples}.

\subsection{Dictionary Reproducibility}
\label{sec:experiments:stability}

We next examine reproducibility across training runs: \textbf{(RQ4)} \emph{Does semantic supervision yield more stable dictionary directions across training seeds?} We measure decoder stability~\citep{fel2025archetypal} by matching concepts one-to-one between independently trained SAEs using the Hungarian algorithm, then computing the mean cosine similarity of the matched decoder directions.

\cref{tab:dictionary-quality} shows that \method achieves the highest decoder stability, 0.63 compared with 0.61 for Vanilla MSAE and 0.60 for MonoLoss MSAE. Alongside the semantic consistency gains, this improvement indicates that training also recovers more similar dictionary directions across seeds.

\begin{table}[t]
\centering
\caption{\textbf{Semantic supervision costs some reconstruction fidelity but little class information.} Reconstruction $R^2$ of CLIP features on CC3M validation and ImageNet top-1 accuracy of a linear classifier on the sparse codes (mean $\pm$ sample standard deviation over four seeds). Bold and underline mark the best and second-best means.}
\label{tab:imagenet-classification}
\setlength{\tabcolsep}{6pt}
\renewcommand{\arraystretch}{1.18}
\begin{tabular}{lcc}
\toprule
& Reconstruction & ImageNet \\
Model & $R^2$ $\uparrow$ & accuracy (\%) $\uparrow$ \\
\midrule
Vanilla MSAE & \best{0.605}\std{0.001} & \best{76.1}\std{0.06} \\
MonoLoss MSAE & \second{0.602}\std{0.001} & \second{76.0}\std{0.05} \\
\rowcolor{ourmethod} \methodName & $0.524$\std{0.002} & $75.1$\std{0.11} \\
\bottomrule
\end{tabular}
\end{table}

\subsection{Fidelity and Class Information}
\label{sec:imagenet-classification}
As noted in \cref{sec:method:semantic}, semantic consistency can conflict with faithful reconstruction because semantically related patches may still differ in visual details that the SAE needs to preserve. We thus ask: \textbf{(RQ5)} \emph{How much information do the sparse codes keep under this tension?} We report reconstruction $R^2$ on CC3M validation and additionally train a linear classifier on the sparse codes for ImageNet classification. \cref{tab:imagenet-classification} shows that $R^2$ decreases, while ImageNet accuracy stays on par with Vanilla MSAE. Interestingly, this suggests \method's sparse codes retain nearly all of the relevant class information, while demonstrating reduced overall reconstruction. Classifier settings are in \cref{app:classification-protocol}.
However, while classification tests whether information can be read out of the codes, it does not test whether the codes indeed remain \textit{useful} \textit{and} \textit{aligned} when they are edited and passed back to a model. We test this next with a comprehensive steering analysis: removing target content while preserving the rest of the scene.

\subsection{Selective Model Steering}
\label{sec:experiments:steering}
\begin{figure}[t!]
    \centering
    \begingroup
\definecolor{ssaePlain}{HTML}{2A78D6}%
\definecolor{ssaeSpatial}{HTML}{EB6834}%
\definecolor{ssaeGrid}{HTML}{E6E5E1}%
\definecolor{ssaeAxis}{HTML}{8A8984}%
\definecolor{ssaeInk}{HTML}{52514E}%
\pgfmathsetlengthmacro{\tbL}{0.95cm}%
\pgfmathsetlengthmacro{\tbR}{0.3cm}%
\pgfmathsetlengthmacro{\tbW}{min(8cm,\linewidth-\tbL-\tbR)}%
\pgfmathsetlengthmacro{\tbH}{0.6*\tbW}%
\pgfmathsetmacro{\tbRu}{\tbR/\tbW}%
\begin{tikzpicture}[x=\tbW, y=\tbH,
  tbGrid/.style={draw=ssaeGrid, line width=0.3pt},
  tbAxis/.style={draw=ssaeAxis, line width=0.45pt},
  tbTick/.style={font=\scriptsize, text=ssaeInk, inner sep=2pt},
  tbLabel/.style={font=\footnotesize\bfseries, inner sep=0pt},
  tbPlainLine/.style={draw=ssaePlain, line width=1.0pt, line join=round, line cap=round},
  tbSpatialLine/.style={draw=ssaeSpatial, line width=1.0pt, line join=round, line cap=round},
  tbPlainMark/.style={rectangle, fill=ssaePlain, draw=white, line width=0.35pt, minimum size=3.6pt, inner sep=0pt},
  tbSpatialMark/.style={circle, fill=ssaeSpatial, draw=white, line width=0.35pt, minimum size=4.0pt, inner sep=0pt},
  tbHalo/.style={font=\scriptsize, inner sep=0.6pt, fill=white, fill opacity=0.85, text opacity=1},
  tbCount/.style={tbHalo, anchor=south west, xshift=1.5pt, yshift=1pt},
  tbCountLow/.style={tbHalo, anchor=north east, xshift=-1.5pt, yshift=-1pt},
  tbCountBelow/.style={tbHalo, anchor=north west, yshift=-1.5pt},
  tbRandom/.style={line width=0.6pt, dash pattern=on 1.6pt off 1.4pt, opacity=0.7},
  tbLegend/.style={font=\scriptsize, anchor=west, inner sep=0pt},
]
  \useasboundingbox (-\tbL,-0.33) rectangle ({1+\tbRu},1.04);
  \draw[tbGrid] (0.0000,0) -- (0.0000,1);
  \draw[tbGrid] (0.2500,0) -- (0.2500,1);
  \draw[tbGrid] (0.5000,0) -- (0.5000,1);
  \draw[tbGrid] (0.7500,0) -- (0.7500,1);
  \draw[tbGrid] (1.0000,0) -- (1.0000,1);
  \draw[tbGrid] (0,0.0000) -- (1,0.0000);
  \draw[tbGrid] (0,0.2500) -- (1,0.2500);
  \draw[tbGrid] (0,0.5000) -- (1,0.5000);
  \draw[tbGrid] (0,0.7500) -- (1,0.7500);
  \draw[tbGrid] (0,1.0000) -- (1,1.0000);
  \draw[tbAxis] (0,1) -- (0,0) -- (1,0);
  \node[tbTick, anchor=north] at (0.0000,0) {60};
  \node[tbTick, anchor=north] at (0.2500,0) {70};
  \node[tbTick, anchor=north] at (0.5000,0) {80};
  \node[tbTick, anchor=north] at (0.7500,0) {90};
  \node[tbTick, anchor=north] at (1.0000,0) {100};
  \node[tbTick, anchor=east] at (0,0.0000) {0};
  \node[tbTick, anchor=east] at (0,0.2500) {20};
  \node[tbTick, anchor=east] at (0,0.5000) {40};
  \node[tbTick, anchor=east] at (0,0.7500) {60};
  \node[tbTick, anchor=east] at (0,1.0000) {80};
  \node[tbLabel, anchor=north] at (0.5,-0.13) {Context retained (\%)};
  \node[tbLabel, rotate=90, anchor=south] at ([xshift=-0.62cm]0,0.5) {Target suppression (\%)};
  \begin{scope}[transparency group, opacity=0.2]
    \fill[ssaePlain] (0.7534,0.1453) -- (0.8030,0.0422) -- (0.8611,0.0422) -- (0.8611,0.0766) -- (0.8165,0.1969) -- (0.7534,0.1969) -- cycle;
    \fill[ssaePlain] (0.7282,0.1828) -- (0.7534,0.1453) -- (0.8165,0.1453) -- (0.8165,0.1969) -- (0.7958,0.2391) -- (0.7282,0.2391) -- cycle;
    \fill[ssaePlain] (0.6642,0.3562) -- (0.7282,0.1828) -- (0.7958,0.1828) -- (0.7958,0.2391) -- (0.7406,0.4266) -- (0.6642,0.4266) -- cycle;
    \fill[ssaePlain] (0.5270,0.5390) -- (0.6642,0.3562) -- (0.7406,0.3562) -- (0.7406,0.4266) -- (0.6206,0.6141) -- (0.5270,0.6141) -- cycle;
    \fill[ssaePlain] (0.3109,0.6688) -- (0.5270,0.5390) -- (0.6206,0.5390) -- (0.6206,0.6141) -- (0.4212,0.7438) -- (0.3109,0.7438) -- cycle;
    \fill[ssaePlain] (0.0788,0.7906) -- (0.3109,0.6688) -- (0.4212,0.6688) -- (0.4212,0.7438) -- (0.1972,0.8594) -- (0.0788,0.8594) -- cycle;
  \end{scope}
  \begin{scope}[transparency group, opacity=0.2]
    \fill[ssaeSpatial] (0.7911,0.1672) -- (0.8091,0.0484) -- (0.8673,0.0484) -- (0.8673,0.0844) -- (0.8504,0.2219) -- (0.7911,0.2219) -- cycle;
    \fill[ssaeSpatial] (0.7782,0.2109) -- (0.7911,0.1672) -- (0.8504,0.1672) -- (0.8504,0.2219) -- (0.8385,0.2703) -- (0.7782,0.2703) -- cycle;
    \fill[ssaeSpatial] (0.7021,0.3766) -- (0.7782,0.2109) -- (0.8385,0.2109) -- (0.8385,0.2703) -- (0.7765,0.4484) -- (0.7021,0.4484) -- cycle;
    \fill[ssaeSpatial] (0.5942,0.5766) -- (0.7021,0.3766) -- (0.7765,0.3766) -- (0.7765,0.4484) -- (0.6834,0.6516) -- (0.5942,0.6516) -- cycle;
    \fill[ssaeSpatial] (0.4497,0.7531) -- (0.5942,0.5766) -- (0.6834,0.5766) -- (0.6834,0.6516) -- (0.5502,0.8250) -- (0.4497,0.8250) -- cycle;
    \fill[ssaeSpatial] (0.1660,0.8750) -- (0.4497,0.7531) -- (0.5502,0.7531) -- (0.5502,0.8250) -- (0.2828,0.9422) -- (0.1660,0.9422) -- cycle;
  \end{scope}
    \draw[tbRandom, draw=ssaePlain] (0.8328,0.0594) -- (0.8419,0.0609) -- (0.8359,0.0641) -- (0.8391,0.0656) -- (0.8324,0.0641) -- (0.8217,0.0828) -- (0.3102,0.5094);
    \draw[tbRandom, draw=ssaeSpatial] (0.8391,0.0656) -- (0.8363,0.0641) -- (0.8333,0.0625) -- (0.8394,0.0641) -- (0.8265,0.0672) -- (0.8276,0.0781) -- (0.3258,0.4203);
    \draw[tbPlainLine] (0.8328,0.0594) -- (0.7856,0.1703) -- (0.7629,0.2109) -- (0.7032,0.3906) -- (0.5745,0.5766) -- (0.3661,0.7062) -- (0.1377,0.8250);
    \node[tbPlainMark] at (0.8328,0.0594) {};
    \node[tbPlainMark] at (0.7856,0.1703) {};
    \node[tbPlainMark] at (0.7629,0.2109) {};
    \node[tbPlainMark] at (0.7032,0.3906) {};
    \node[tbPlainMark] at (0.5745,0.5766) {};
    \node[tbPlainMark] at (0.3661,0.7062) {};
    \node[tbPlainMark] at (0.1377,0.8250) {};
    \draw[tbSpatialLine] (0.8391,0.0656) -- (0.8215,0.1938) -- (0.8093,0.2406) -- (0.7400,0.4125) -- (0.6396,0.6141) -- (0.5000,0.7891) -- (0.2242,0.9094);
    \node[tbSpatialMark] at (0.8391,0.0656) {};
    \node[tbSpatialMark] at (0.8215,0.1938) {};
    \node[tbSpatialMark] at (0.8093,0.2406) {};
    \node[tbSpatialMark] at (0.7400,0.4125) {};
    \node[tbSpatialMark] at (0.6396,0.6141) {};
    \node[tbSpatialMark] at (0.5000,0.7891) {};
    \node[tbSpatialMark] at (0.2242,0.9094) {};
  \node[tbCount, text=ssaeSpatial!70!black] at (0.8673,0.0844) {0};
  \node[tbCount, text=ssaeSpatial!70!black] at (0.8504,0.2219) {1.1};
  \node[tbCount, text=ssaeSpatial!70!black] at (0.8385,0.2819) {1.9};
  \node[tbCount, text=ssaeSpatial!70!black] at (0.7765,0.4484) {4.8};
  \node[tbCount, text=ssaeSpatial!70!black] at (0.6834,0.6516) {12.6};
  \node[tbCount, text=ssaeSpatial!70!black] at (0.5502,0.8250) {41.5};
  \node[tbCount, text=ssaeSpatial!70!black] at (0.2828,0.9422) {608};
  \node[tbCountBelow, text=ssaePlain!70!black] at (0.0788,0.7906) {665};
  \node[tbCountLow, text=ssaePlain!70!black] at (0.3109,0.6687) {55.6};
  \node[tbCountLow, text=ssaePlain!70!black] at (0.5270,0.5390) {17.3};
  \node[tbCountLow, text=ssaePlain!70!black] at (0.6642,0.3563) {5.9};
  \node[tbCountLow, text=ssaePlain!70!black] at (0.7282,0.1828) {2.0};
  \node[tbCountLow, text=ssaePlain!70!black] at (0.7534,0.1228) {1.2};
  \draw[tbPlainLine] (0.67,0.960) -- (0.77,0.960);
  \node[tbPlainMark] at (0.72,0.960) {};
  \node[tbLegend] at (0.795,0.960) {{Vanilla MSAE}};
  \draw[tbSpatialLine] (0.67,0.880) -- (0.77,0.880);
  \node[tbSpatialMark] at (0.72,0.880) {};
  \node[tbLegend] at (0.795,0.880) {{\methodName}};
  \draw[tbRandom, draw=ssaeAxis] (0.67,0.800) -- (0.77,0.800);
  \node[tbLegend] at (0.795,0.800) {Rand. concepts};
  \node[tbLegend, text=ssaeInk] at (0.03,0.05) {Numbers: mean concepts zeroed per image};
\end{tikzpicture}%
\endgroup
    \vspace{-20pt}
    \caption{\textbf{Suppression and context retention when zeroing target-attributed concept activations.} Each point zeros the activations of the highest-attributed concepts that together account for 0, 10, 20, 40, 60, 80, or 100\% of the positive attribution. Labels give the mean number zeroed per image, which is lower for \method at every nonzero attribution budget. Bands span four runs on different images. Dashed lines zero as many random concepts.}
    \label{fig:steering-tradeoff-budget}
\end{figure}
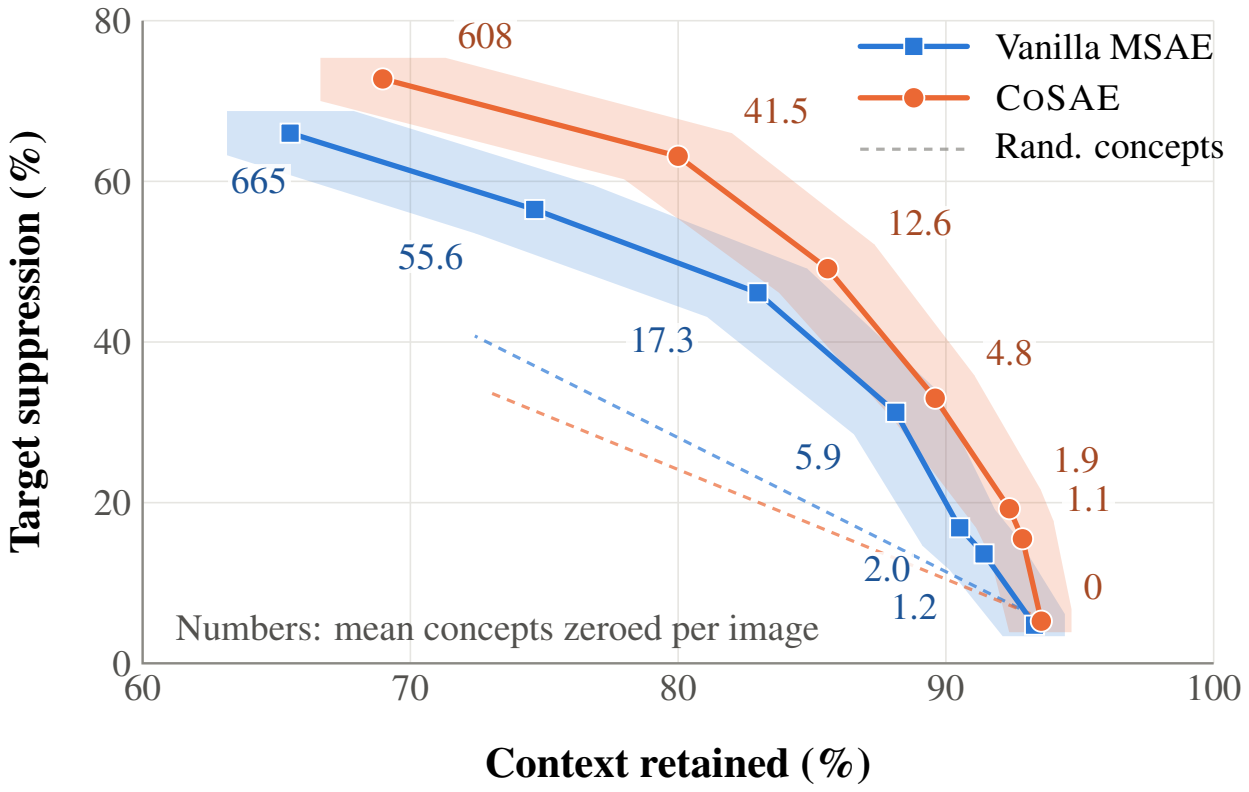

Having observed improvements in representation consistency and concept localization, we next ask: \textbf{(RQ6)} \emph{Do the learned concepts enable more selective control of a vision-language model?} We evaluate object suppression in LLaVA-1.5-7B on the 80 COCO object classes, comparing Vanilla MSAE and \method on identical image--target pairs. Both SAEs are trained on patch representations from LLaVA's image encoder.
For each image--target pair, we ask whether the target object is present and compute the gradient of the difference between the Yes and No logits with respect to the concept activations. Multiplying each activation by its gradient and summing across patches yields one attribution score per concept. We rank concepts by their positive scores and select those accounting for a fixed share (budget) of the total positive attribution mass. We then zero the selected concepts' activations across all image patches. Target suppression is the fraction of captions that omit the target, and context retention is the fraction of other originally mentioned objects that remain. Protocol details are in \cref{app:steering-protocol} and examples in \cref{app:steering-examples}.

\cref{fig:steering-tradeoff-budget} traces the suppression--retention trade-off at matched attribution-mass budgets. Because each budget is a fraction of each model's own attribution mass, equal budgets can zero different numbers of concepts, which the point labels report. Compared with Vanilla MSAE, \method achieves higher target suppression at comparable context retention and preserves more context at comparable suppression, while zeroing fewer concepts on average. At the 60\% attribution-mass budget, for example, \method zeros 12.6 concepts on average, compared with 17.3 for Vanilla MSAE, while achieving both greater target suppression and higher context retention.

\section{Discussion \& Limitations}

Our findings suggest that semantic relationships between patches provide a useful training signal for SAEs. They improve representation consistency, concept localization and consistency, and dictionary reproducibility, and they enable more selective model steering. Below, we discuss implications for learning, evaluating, and using SAE concepts.

\paragraph{Concept utility beyond reconstruction.}
\method's concepts support more selective target suppression with interventions on fewer concepts at matched attribution-mass budgets, despite lower reconstruction fidelity. Reconstruction scores measure numerical agreement with the original features, but do not directly capture how reconstruction errors affect model behavior. Since the VLM receives reconstructed features, preserving mentions of non-target objects provides evidence that information useful for describing the surrounding scene remains available to the model. These findings support evaluating SAE concepts through their downstream effects alongside reconstruction, consistent with the trade-offs between reconstruction and interpretability reported for spatially regularized SAEs~\citep{mencattini2026independencepriorsaesfragments}.

\textbf{Consistency beyond the supervised pairs.}
Although training \method{} uses only patch pairs within an image, we observe that the learned organization extends across images.
This suggests that within-image relationships can encourage a shared dictionary organization beyond the pairs directly supervised during training. The object--part analysis
(see \cref{app:object-part-analysis}) also shows
improvements in part-level localization and representation
consistency, extending the benefits beyond whole-object regions.

\textbf{Guiding the dictionary without fixing its vocabulary.}
\method supervises relationships between patches rather
than assigning labels to individual concepts.
The teacher specifies which patches should have similar
representations, while the SAE learns the concepts used
to express those relationships.
This guides the decomposition of a frozen backbone's
representations without prescribing a fixed inventory
of objects, attributes, or parts.
The nested dictionary further allows consistency
supervision to act on selected prefixes while leaving
the final group available for patch-specific variation.
How these roles emerge across groups, and how teachers
emphasizing different visual properties shape concept
granularity, remain promising directions for further study.

\textbf{Scope and future directions.}
Our current implementation uses a global affinity
threshold and assumes aligned teacher and backbone
patch grids.
Adaptive or continuous supervision and explicit spatial
alignment could be valuable extensions.
Extending interventions beyond object suppression,
particularly to attribute and relation control,
would further test the utility of the learned concepts.

Taken together, these findings motivate learning SAE
dictionaries with their intended use in mind.
Semantic consistency provides a practical objective
for making their concepts useful for both interpretation
and downstream usability, e.g. targeted interventions in foundation models.

\section{Conclusion}

We introduced \method, a patch-level Matryoshka SAE that uses teacher-derived semantic affinities to encourage consistency in the leading feature groups, while leaving the final group without direct semantic supervision to accommodate local variation. Across datasets, \method improves representation consistency, concept localization, and semantic consistency. These gains are reflected in more selective steering of a downstream vision-language model, enabling stronger target suppression while better preserving other scene content. %
These results demonstrate the potential of semantic supervision to improve the organization and practical utility of SAE features.

\section*{Acknowledgements}
Funded in part by the DFG (German Research Foundation, RTG 2853/1).

\section*{LLM Usage Statement}

We used ChatGPT to rephrase and shorten parts of the manuscript. We used Claude to help design and refine the layout, spacing, and colors of plots and figures and to write Bash scripts for running experiments on GPUs. The authors reviewed and edited all suggestions and take full responsibility for the content of the paper.

{
    \small
    \bibliographystyle{arxiv/ieeenat_fullname}
    \bibliography{arxiv/main}

@article{pach2025monosemantic,
  title={Sparse Autoencoders Learn Monosemantic Features in Vision-Language Models},
  author={Pach, Mateusz and Karthik, Shyamgopal and Bouniot, Quentin and Belongie, Serge and Akata, Zeynep},
  journal={arXiv preprint arXiv:2504.02821},
  year={2025}
}

@article{bhalla2025temporal,
  title={Temporal Sparse Autoencoders: Leveraging the Sequential Nature of Language for Interpretability},
  author={Bhalla, Usha and Oesterling, Alex and Verdun, Claudio Mayrink and Lakkaraju, Himabindu and Calmon, Flavio P.},
  journal={arXiv preprint arXiv:2511.05541},
  year={2025}
}

@inproceedings{dokme2026spatiotemporal,
  title={Interpreting Video Representations with Spatio-Temporal Sparse Autoencoders},
  author={Dokme, Atahan and Vishwanath, Sriram},
  booktitle={Proceedings of the 34th ACM International Conference on Multimedia},
  year={2026},
  doi={10.1145/3767308.3836082}
}

@article{wittenmayer2026cfm,
  title={CFM: Language-Aligned Concept Foundation Model for Vision},
  author={Wittenmayer, Kai and Rao, Sukrut and Parchami-Araghi, Amin and Schiele, Bernt and Fischer, Jonas},
  journal={arXiv preprint arXiv:2601.13798},
  year={2026}
}

@article{bussmann2025matryoshka,
  title={Learning Multi-Level Features with Matryoshka Sparse Autoencoders},
  author={Bussmann, Bart and Nabeshima, Noa and Karvonen, Adam and Nanda, Neel},
  journal={arXiv preprint arXiv:2503.17547},
  year={2025}
}

@article{oquab2024dinov2,
  title={DINOv2: Learning Robust Visual Features without Supervision},
  author={Oquab, Maxime and others},
  journal={Transactions on Machine Learning Research},
  year={2024}
}

@article{olah2020zoom,
  title={Zoom In: An Introduction to Circuits},
  author={Olah, Chris and Cammarata, Nick and Schubert, Ludwig and Goh, Gabriel and Petrov, Michael and Carter, Shan},
  journal={Distill},
  year={2020},
  doi={10.23915/distill.00024.001}
}

@inproceedings{rao2024discover,
  title={Discover-then-Name: Task-Agnostic Concept Bottlenecks via Automated Concept Discovery},
  author={Rao, Sukrut and Mahajan, Sweta and B{\"o}hle, Moritz and Schiele, Bernt},
  booktitle={European Conference on Computer Vision},
  year={2024}
}

@article{bricken2023monosemanticity,
  title={Towards Monosemanticity: Decomposing Language Models With Dictionary Learning},
  author={Bricken, Trenton and others},
  journal={Transformer Circuits Thread},
  year={2023}
}

@inproceedings{wysoczanska2024clipdinoiser,
  title={CLIP-DINOiser: Teaching CLIP a Few DINO Tricks for Open-Vocabulary Semantic Segmentation},
  author={Wysocza{\'n}ska, Monika and Sim{\'e}oni, Oriane and Ramamonjisoa, Micha{\"e}l and Bursuc, Andrei and Trzci{\'n}ski, Tomasz and P{\'e}rez, Patrick},
  booktitle={European Conference on Computer Vision},
  year={2024}
}

@inproceedings{yun2021transformer,
  title={Transformer visualization via dictionary learning: contextualized embedding as a linear superposition of transformer factors},
  author={Yun, Zeyu and Chen, Yubei and Olshausen, Bruno and LeCun, Yann},
  booktitle={Proceedings of Deep Learning Inside Out (DeeLIO): The 2nd Workshop on Knowledge Extraction and Integration for Deep Learning Architectures},
  pages={1--10},
  year={2021}
}

@inproceedings{huben2024sparse,
  title={Sparse autoencoders find highly interpretable features in language models},
  author={Huben, Robert and Cunningham, Hoagy and Smith, Logan and Ewart, Aidan and Sharkey, Lee},
  booktitle={International Conference on Learning Representations},
  volume={2024},
  pages={7827--7845},
  year={2024}
}

@misc{sharkey2022superposition,
  author       = {Lee Sharkey and Dan Braun and beren},
  title        = {Taking Features Out of Superposition with Sparse Autoencoders},
  year         = {2022},
  month        = dec,
  note         = {AI Alignment Forum, December 14, 2022},
  url          = {https://www.lesswrong.com/posts/z6QQJbtpkEAX3Aojj/interim-research-report-taking-features-out-of-superposition}
}

@article{bussmann2024batchtopk,
  title={Batchtopk sparse autoencoders},
  author={Bussmann, Bart and Leask, Patrick and Nanda, Neel},
  journal={arXiv preprint arXiv:2412.06410},
  year={2024}
}

@article{templeton2026scaling,
  title={Scaling monosemanticity: Extracting interpretable features from claude 3 sonnet},
  author={Templeton, Adly and Conerly, Tom and Marcus, Jonathan and Lindsey, Jack and Bricken, Trenton and Chen, Brian and Pearce, Adam and Citro, Craig and Ameisen, Emmanuel and Jones, Andy and others},
  journal={arXiv preprint arXiv:2605.29358},
  year={2026}
}

@article{rajamanoharan2024improving,
  title={Improving dictionary learning with gated sparse autoencoders},
  author={Rajamanoharan, Senthooran and Conmy, Arthur and Smith, Lewis and Lieberum, Tom and Varma, Vikrant and Kram{\'a}r, J{\'a}nos and Shah, Rohin and Nanda, Neel},
  journal={arXiv preprint arXiv:2404.16014},
  year={2024}
}

@inproceedings{lim2025sparse,
  title={Sparse autoencoders reveal selective remapping of visual concepts during adaptation},
  author={Lim, Hyesu and Choi, Jinho and Choo, Jaegul and Schneider, Steffen},
  booktitle={International Conference on Learning Representations},
  volume={2025},
  pages={24444--24469},
  year={2025}
}

@article{thasarathan2025universal,
  title={Universal sparse autoencoders: Interpretable cross-model concept alignment},
  author={Thasarathan, Harrish and Forsyth, Julian and Fel, Thomas and Kowal, Matthew and Derpanis, Konstantinos G},
  journal={arXiv preprint arXiv:2502.03714},
  year={2025}
}

@article{makhzani2013k,
  title={K-sparse autoencoders},
  author={Makhzani, Alireza and Frey, Brendan},
  journal={arXiv preprint arXiv:1312.5663},
  year={2013}
}

@misc{simeoni2025dinov3,
  title={{DINOv3}},
  author={Sim{\'e}oni, Oriane and Vo, Huy V. and Seitzer, Maximilian and Baldassarre, Federico and Oquab, Maxime and Jose, Cijo and Khalidov, Vasil and Szafraniec, Marc and Yi, Seungeun and Ramamonjisoa, Micha{\"e}l and Massa, Francisco and Haziza, Daniel and Wehrstedt, Luca and Wang, Jianyuan and Darcet, Timoth{\'e}e and Moutakanni, Th{\'e}o and Sentana, Leonel and Roberts, Claire and Vedaldi, Andrea and Tolan, Jamie and Brandt, John and Couprie, Camille and Mairal, Julien and J{\'e}gou, Herv{\'e} and Labatut, Patrick and Bojanowski, Piotr},
  year={2025},
  eprint={2508.10104},
  archivePrefix={arXiv},
  primaryClass={cs.CV},
  url={https://arxiv.org/abs/2508.10104},
}

@inproceedings{CC3M,
  title={Conceptual captions: A cleaned, hypernymed, image alt-text dataset for automatic image captioning},
  author={Sharma, Piyush and Ding, Nan and Goodman, Sebastian and Soricut, Radu},
  booktitle={Proceedings of the 56th Annual Meeting of the Association for Computational Linguistics (Volume 1: Long Papers)},
  pages={2556--2565},
  year={2018}
}

@inproceedings{clip,
  title={Learning transferable visual models from natural language supervision},
  author={Radford, Alec and Kim, Jong Wook and Hallacy, Chris and Ramesh, Aditya and Goh, Gabriel and Agarwal, Sandhini and Sastry, Girish and Askell, Amanda and Mishkin, Pamela and Clark, Jack and others},
  booktitle={International conference on machine learning},
  pages={8748--8763},
  year={2021},
  organization={PmLR}
}

@inproceedings{imagenet,
  title={Imagenet: A large-scale hierarchical image database},
  author={Deng, Jia and Dong, Wei and Socher, Richard and Li, Li-Jia and Li, Kai and Fei-Fei, Li},
  booktitle={2009 IEEE conference on computer vision and pattern recognition},
  pages={248--255},
  year={2009},
  organization={Ieee}
}

@misc{voc,
	author = "Everingham, M. and Van~Gool, L. and Williams, C. K. I. and Winn, J. and Zisserman, A.",
	title = "The {PASCAL} {V}isual {O}bject {C}lasses {C}hallenge 2007 {(VOC2007)} {R}esults",
	howpublished = "http://www.pascal-network.org/challenges/VOC/voc2007/workshop/index.html"
    }

@inproceedings{cityscapes,
  title={The cityscapes dataset for semantic urban scene understanding},
  author={Cordts, Marius and Omran, Mohamed and Ramos, Sebastian and Rehfeld, Timo and Enzweiler, Markus and Benenson, Rodrigo and Franke, Uwe and Roth, Stefan and Schiele, Bernt},
  booktitle={Proceedings of the IEEE conference on computer vision and pattern recognition},
  pages={3213--3223},
  year={2016}
}

@inproceedings{partimagenet,
  author       = {Ju He and
                  Shuo Yang and
                  Shaokang Yang and
                  Adam Kortylewski and
                  Xiaoding Yuan and
                  Jieneng Chen and
                  Shuai Liu and
                  Cheng Yang and
                  Qihang Yu and
                  Alan L. Yuille},
  title        = {PartImageNet: {A} Large, High-Quality Dataset of Parts},
  booktitle    = {Computer Vision - {ECCV} 2022 - 17th European Conference, Tel Aviv,
                  Israel, October 23-27, 2022, Proceedings, Part {VIII}},
  series       = {Lecture Notes in Computer Science},
  volume       = {13668},
  pages        = {128--145},
  publisher    = {Springer},
  year         = {2022},
}

@inproceedings{c2,
 author = {Parchami-Araghi, Amin and Rao, Sukrut and Fischer, Jonas and Schiele, Bernt},
 booktitle = {Advances in Neural Information Processing Systems},
 doi = {10.52202/085713-4083},
 editor = {D. Belgrave and C. Zhang and H. Lin and R. Pascanu and P. Koniusz and M. Ghassemi and N. Chen},
 pages = {122410--122453},
 publisher = {Curran Associates, Inc.},
 title = {FaCT: Faithful Concept Traces for Explaining Neural Network Decisions},
 url = {https://proceedings.neurips.cc/paper_files/paper/2025/file/b115c688cbc8c3402f56b26333c7c53a-Paper-Conference.pdf},
 volume = {38, Main Conference},
 year = {2025}
}

@inproceedings{
pham2026interpretable,
title={Interpretable 3D Neural Object Volumes for Robust Conceptual Reasoning},
author={Nhi Pham and Artur Jesslen and Bernt Schiele and Adam Kortylewski and Jonas Fischer},
booktitle={The Fourteenth International Conference on Learning Representations},
year={2026},
url={https://openreview.net/forum?id=VSPLa2Sito}
}

@article{monoloss,
      title={MonoLoss: A Training Objective for Interpretable Monosemantic Representations}, 
      author={Ali Nasiri-Sarvi and Anh Tien Nguyen and Hassan Rivaz and Dimitris Samaras and Mahdi S. Hosseini},
      year={2026},
      journal   = {arXiv:2602.12403 [cs.CV]},
}

@inproceedings{cocostuff,
  title={{COCO-Stuff}: Thing and stuff classes in context},
  author={Caesar, Holger and Uijlings, Jasper and Ferrari, Vittorio},
  booktitle={Proceedings of the IEEE conference on computer vision and pattern recognition},
  year={2018}
}

@inproceedings{fel2025archetypal,
  title={Archetypal {SAE}: Adaptive and stable dictionary learning for concept extraction in large vision models},
  author={Fel, Thomas and Lubana, Ekdeep Singh and Prince, Jacob S. and Kowal, Matthew and Boutin, Victor and Papadimitriou, Isabel and Wang, Binxu and Wattenberg, Martin and Ba, Demba and Konkle, Talia},
  booktitle={International conference on machine learning},
  year={2025}
}

@inproceedings{tipsv2,
  title     = {{TIPSv2: Advancing Vision-Language Pretraining with Enhanced Patch-Text Alignment}},
  author    = {Cao, Bingyi and Chen, Koert and Maninis, Kevis-Kokitsi and Chen, Kaifeng and Karpur, Arjun and Xia, Ye and Dua, Sahil and Dabral, Tanmaya and Han, Guangxing and Han, Bohyung and Ainslie, Joshua and Bewley, Alex and Jacob, Mithun and Wagner, Rene and Ramos, Washington and Choromanski, Krzysztof and Seyedhosseini, Mojtaba and Zhou, Howard and Araujo, Andre},
  booktitle = {Proceedings of the IEEE/CVF Conference on Computer Vision and Pattern Recognition (CVPR)},
  year      = {2026}
}

@inproceedings{Fel:2023:HAU,
  author       = {Thomas Fel and
                  Victor Boutin and
                  Louis B{\'{e}}thune and
                  R{\'{e}}mi Cad{\`{e}}ne and
                  Mazda Moayeri and
                  L{\'{e}}o And{\'{e}}ol and
                  Mathieu Chalvidal and
                  Thomas Serre},
  title        = {A Holistic Approach to Unifying Automatic Concept Extraction and Concept
                  Importance Estimation},
  booktitle    = {{NeurIPS}},
  year         = {2023},
}

@article{Olah:2017:FVZ,
  author = {Olah, Chris and Mordvintsev, Alexander and Schubert, Ludwig},
  title = {Feature Visualization},
  journal = {Distill},
  year = {2017},
  note = {https://distill.pub/2017/feature-visualization},
  doi = {10.23915/distill.00007}
}

@inproceedings{Costa:2025:FFH,
  author       = {Val{\'{e}}rie Costa and
                  Thomas Fel and
                  Ekdeep Singh Lubana and
                  Bahareh Tolooshams and
                  Demba E. Ba},
  title        = {From Flat to Hierarchical: Extracting Sparse Representations with
                  Matching Pursuit},
  booktitle    = {NeurIPS},
  year         = {2025},
}

@inproceedings{Hesse:2025:DPC,
  author       = {Robin Hesse and
                  Jonas Fischer and
                  Simone Schaub{-}Meyer and
                  Stefan Roth},
  title        = {Disentangling Polysemantic Channels in Convolutional Neural Networks},
  booktitle    = {CVPRW},
  pages        = {4799--4803},
  year         = {2025},
}

@article{mencattini2026independencepriorsaesfragments,
      title={The Independence Prior of SAEs Fragments Visual Concepts}, 
      author={Tommaso Mencattini and Giorgos Nikolaou and Donato Crisostomi and Thomas Fel and Francesco Montagna and Emanuele Rodolà and Francesco Locatello},
      year={2026},
      journal   = {arXiv:2610.04112 [cs.AI]},
}

@inproceedings{harle:2025:MGM,
  author       = {Ruben H{\"{a}}rle and
                  Felix Friedrich and
                  Manuel Brack and
                  Bj{\"{o}}rn Deiseroth and
                  Stephan W{\"{a}}ldchen and
                  Patrick Schramowski and
                  Kristian Kersting},
  title        = {Measuring and Guiding Monosemanticity},
  booktitle    = {{NeurIPS}},
  year         = {2025},
}

@misc{Elhage:2022:TMS,
   title={Toy Models of Superposition},
   author={Elhage, Nelson and Hume, Tristan and Olsson, Catherine and Schiefer, Nicholas and Henighan, Tom and Kravec, Shauna and Hatfield-Dodds, Zac and Lasenby, Robert and Drain, Dawn and Chen, Carol and Grosse, Roger and McCandlish, Sam and Kaplan, Jared and Amodei, Dario and Wattenberg, Martin and Olah, Christopher},
   year={2022},
   howpublished = {\url{https://transformer-circuits.pub/2022/toy_model/index.html}},
   note={Transformer Circuits Thread (accessed: January 2026)},
}

@inproceedings{Conmy:2023:TAC,
  author       = {Arthur Conmy and
                  Augustine N. Mavor{-}Parker and
                  Aengus Lynch and
                  Stefan Heimersheim and
                  Adri{\`{a}} Garriga{-}Alonso},
  title        = {Towards Automated Circuit Discovery for Mechanistic Interpretability},
  booktitle    = {{NeurIPS}},
  year         = {2023},
}

@InProceedings{Jin:2026:csc,
  title = 	 {C$^{2}$R: Cross-sample Consistency Regularization Mitigates Feature Splitting and Absorption in Sparse Autoencoders},
  author =       {Jin, Haoran and Wang, Xiting and Ren, Shijie and Xie, Hong and Lian, Defu},
  booktitle = 	 {Proceedings of the 43rd International Conference on Machine Learning},
  pages = 	 {54047--54070},
  year = 	 {2026},
  volume = 	 {306},
  series = 	 {Proceedings of Machine Learning Research},
}

@inproceedings{Leask:2025:SAD,
  author       = {Patrick Leask and
                  Bart Bussmann and
                  Michael T. Pearce and
                  Joseph Isaac Bloom and
                  Curt Tigges and
                  Noura Al Moubayed and
                  Lee Sharkey and
                  Neel Nanda},
  title        = {Sparse Autoencoders Do Not Find Canonical Units of Analysis},
  booktitle    = {{ICLR}},
  year         = {2025},
}
}

\clearpage
\setcounter{page}{1}
\appendix
\onecolumn
\begin{center}
  {\Large \textbf{\thetitle}\\
  \vspace{0.5em}Supplementary Material\\}
  \vspace{1.0em}
\end{center}

\section{Appendix}

\begingroup
\def\cvprtoctitle\hskip-1em.~#1\cvprtocend{#1}
\hypersetup{linkcolor=black}
\etocsetnexttocdepth{subsubsection}
\etocsetstyle{subsection}{}{}
  {\par\begingroup
   \leftskip=2.9em \rightskip=2.6em plus 1fil \parfillskip=-\rightskip
   \noindent\hskip-2.9em\makebox[2.9em][l]{\bfseries\etocnumber}%
   \etoclink{\bfseries\expandafter\cvprtoctitle\etocthename\cvprtocend}\nobreak\leaders\hbox to 0.55em{\hss.\hss}\hfill\nobreak
   \makebox[1.6em][r]{\etocpage}\par\endgroup\vspace{2pt}}
  {}
\etocsetstyle{subsubsection}{}{}
  {\par\begingroup
   \leftskip=5.2em \rightskip=2.6em plus 1fil \parfillskip=-\rightskip
   \noindent\hskip-4em\makebox[4em][l]{\etocnumber}%
   \etoclink{\expandafter\cvprtoctitle\etocthename\cvprtocend}\nobreak\leaders\hbox to 0.55em{\hss.\hss}\hfill\nobreak
   \makebox[1.6em][r]{\etocpage}\par\endgroup\vspace{1pt}}
  {}
\etocsettocstyle
  {\noindent\rule{\linewidth}{0.8pt}\par\vspace{2pt}%
   \noindent{\large\bfseries Contents}\par\vspace{1pt}%
   \noindent\rule{\linewidth}{0.4pt}\par\vspace{5pt}}
  {\vspace{2pt}\noindent\rule{\linewidth}{0.8pt}\par\vspace{10pt}}
\localtableofcontents
\endgroup
\clearpage

\subsection{SAE Architecture and Training}
\label{app:training-settings}

We summarize the default settings for training all SAEs in \cref{tab:sae-settings}, then describe the shared
architecture and the training objectives. The ablations in \cref{app:ablations} change only the settings stated
in their respective sections.

\begin{table}[!htbp]
\centering
\caption{\textbf{Default SAE training settings.} Semantic supervision settings apply to \method.}
\label{tab:sae-settings}
\small
\setlength{\tabcolsep}{8pt}
\renewcommand{\arraystretch}{1.12}
\begin{tabular}{@{}p{0.36\textwidth}p{0.58\textwidth}@{}}
\toprule
Setting & Value \\
\midrule
Training data & CC3M \\
Frozen backbone & CLIP ViT-B/16, final patch features after visual projection \\
Image size and feature dimension & $224\times224$ inputs, 512 dimensions per patch \\
Dictionary & 4096 concepts, expansion factor 8 \\
Disjoint group sizes & 256, 512, 1024, 2304 \\
Cumulative prefix sizes & 256, 768, 1792, 4096 \\
Sparsity control & BatchTopK, $k=20$ \\
\midrule
Optimizer and learning rate & Adam, $10^{-4}$ \\
Training duration and batch size & Three epochs, 1024 images per batch \\
Learning-rate warmup & Linear warmup over 50 steps, then constant \\
Auxiliary-loss weight & $1/32$ \\
\midrule
Frozen semantic teacher & DINOv3 ViT-B/16, final attention-value features \\
Supervised prefixes & First three, with weights $4/7$, $2/7$, $1/7$ \\
Semantic-loss weight & $\lambda_{\mathrm{sem}}=10$ \\
Teacher threshold & $\gamma=0.2$ \\
Positive and negative margins & $m_+=0.7$, $m_-=0.1$ \\
Temperature & $\tau=0.1$ \\
Semantic-loss input & Post-BatchTopK sparse codes with STE \\
\bottomrule
\end{tabular}
\end{table}

Training images are resized and center cropped to $224\times224$, producing a $14\times14$
patch grid. We extract CLIP's final patch tokens after its final layer normalization and
visual projection. Only the SAE is trained. The backbone and teacher remain frozen.

\FloatBarrier
\subsubsection{Architecture and Training Objective}
\label{app:sae-details}

\paragraph{Encoder and decoder.}
The same SAE processes every patch independently. For a patch feature $x_i\in\mathbb{R}^{d}$,
the encoder computes
\begin{equation}
    a_i=\operatorname{ReLU}\!\big(W_{\mathrm{enc}}(x_i-b_{\mathrm{dec}})+b_{\mathrm{enc}}\big),
    \qquad
    z_i=\operatorname{BatchTopK}(a_i),
    \label{eq:sae-encoder}
\end{equation}
where $W_{\mathrm{enc}}\in\mathbb{R}^{M\times d}$ maps the $d=512$ CLIP dimensions to $M=4096$
concept activations. BatchTopK keeps the $kT$ largest activations among all $T$ patches of the
training batch, so $k=20$ is an average budget per patch rather than an exact count. It is
applied once, and each prefix code $z_i^{(k)}$ keeps a subset of this sparse code. All prefixes
share one decoder,
\begin{equation}
    \psi\big(z_i^{(k)}\big)=W_{\mathrm{dec}}\,z_i^{(k)}+b_{\mathrm{dec}}.
    \label{eq:sae-decoder}
\end{equation}
Encoder and decoder weights are initialized as transposes of each other but are not tied during
training. Decoder columns are rescaled to unit norm after every optimizer step, and
$b_{\mathrm{dec}}$ is initialized to the geometric median of the first training batch.

\paragraph{Training objective.}
The training objective extends \cref{eq:method-objective},
\begin{equation}
    \mathcal{L}_{\mathrm{train}}
    =\mathcal{L}_{\mathrm{rec}}+\lambda_{\mathrm{sem}}\sum_{k=1}^{G-1}\omega_k\mathcal{L}_{\mathrm{sem}}(P_k),
    \qquad
    \mathcal{L}_{\mathrm{rec}}
    =\frac{1}{TG}\sum_{i=1}^{T}\sum_{k=1}^{G}\big\|x_i-\psi\big(z_i^{(k)}\big)\big\|_2^2,
    \label{eq:sae-train-objective}
\end{equation}
where reconstruction errors are summed over feature dimensions and
averaged over patches and prefixes, which is \cref{eq:msae-standard} averaged over the batch.
There is no additional sparsity penalty, since BatchTopK fixes the sparsity. As is common for
BatchTopK SAEs~\citep{bussmann2024batchtopk}, all models also use a small auxiliary loss that encourages rarely active concepts
to become active again. It is the same for all models and its weight is given in \cref{tab:sae-settings}. Vanilla MSAE omits
the semantic term, and MonoLoss MSAE replaces it with the objective in
\cref{app:patch-monoloss}.

\paragraph{Semantic loss details.}
The teacher supplies value features from its final self-attention layer.
We supervise the first three cumulative prefixes, leaving the final
group trained only for reconstruction and the auxiliary objective.

When no anchor in the batch has both positive and negative partners,
$\mathcal{L}_{\mathrm{sem}}(P_k)=0$. With equal margins $m_+=m_-=m$, the two pair penalties in
\cref{sec:method:semantic} become the binary cross-entropy of each pair with logit
$(s_{ij}^{(k)}-m)/\tau$, while positive and negative partners are still averaged separately for
each anchor.

\FloatBarrier
\subsubsection{Patch-Level MonoLoss}
\label{app:patch-monoloss}

MonoLoss~\citep{monoloss} encourages each concept to activate
on semantically similar images. We adapt it to patch-level SAEs by
replacing image-level activations and reference embeddings with their
patch-level counterparts. For each concept, we compare all patch pairs
from different images in the training batch, excluding within-image pairs.

Let $a_{ipc}$ denote the post-BatchTopK activation of concept $c$
at patch $p$ of image $i$, min--max normalized over all patches in the
batch for that concept. Let $h_{ip}$ be the corresponding L2-normalized
final-layer patch embedding from frozen DINOv3 ViT-B/16.
The concept score is
\begin{equation}
    M_c =
    \frac{
        \sum_{i<j}\sum_{p,q}
        a_{ipc}a_{jqc}\,h_{ip}^{\top}h_{jq}
    }{
        \sum_{i<j}\sum_{p,q}a_{ipc}a_{jqc}
    }.
    \label{eq:patch-monoscore}
\end{equation}
Thus, patch pairs receive more weight when both strongly
activate the concept. We minimize one minus the mean score over
eligible concepts. Reconstruction and auxiliary losses remain unchanged, and
the final group concepts receive no MonoLoss supervision. We use ordinary
post-BatchTopK codes without STE, a teacher threshold, or margins.

\FloatBarrier
\subsection{Evaluation Methods}
\label{app:evaluation-protocol}
\label{app:metric-definitions}

We evaluate whether the sparse codes preserve semantic relationships, whether individual
concepts identify consistent content, and how much information the SAE retains. Below, we
describe each metric together with its evaluation procedure. We use the full dictionary
unless stated otherwise.

\subsubsection{Datasets and Image Processing}
\paragraph{Localization and representation consistency.}
These evaluations use the validation splits of
VOC~\citep{voc}, COCO-Stuff~\citep{cocostuff}, Cityscapes~\citep{cityscapes}, and
PartImageNet~\citep{partimagenet}. PartImageNet provides both whole-object and part masks.
These annotations are used only for evaluation.

We resize each image and its mask together using
\cref{tab:spatial-evaluation-inputs}, preserving their alignment and aspect ratio.
We then process overlapping $448\times448$ windows with stride 224. This covers the
full scene rather than discarding regions outside a central crop. These settings
apply to Locality, Locality consistency, and representation consistency.

\begin{table}[!htbp]
\centering
\caption{\textbf{Image resizing for localization and representation consistency.} Sizes are in pixels.}
\label{tab:spatial-evaluation-inputs}
\small
\setlength{\tabcolsep}{12pt}
\begin{tabular}{@{}lcc@{}}
\toprule
Dataset & Target shorter side & Maximum longer side \\
\midrule
VOC & 448 & 2048 \\
COCO-Stuff & 512 & 2048 \\
Cityscapes & 1024 & 2048 \\
PartImageNet & 448 & 2048 \\
\bottomrule
\end{tabular}
\end{table}

\paragraph{C$^2$, classification, and reconstruction.}
These evaluations instead use $224\times224$ resized and center-cropped inputs.
C$^2$ and classification are evaluated on ImageNet validation, while reconstruction
uses CC3M validation. Their individual protocols are described below.

\subsubsection{Representation Consistency}
Representation consistency asks whether patches depicting the same content use similar sparse
codes while remaining distinct from their surroundings. We assign a patch to a label when
that label covers at least 50\% of its pixels, then compare the SAE codes using cosine similarity.

\paragraph{Same.}
Within an image, Same averages the similarity between distinct patches assigned to the same
label. Higher values indicate that patches of a semantic region activate similar combinations
of concepts.

\paragraph{Rest.}
Rest compares a target label's patches with all remaining patches in that image, including
unlabeled background. Reading Same together with Rest distinguishes agreement within
regions from making all patch codes similar.

\subsubsection{Locality and Locality Consistency}
Following \citet{pham2026interpretable}, we ask whether individual concepts identify annotated
regions and whether the same concept does so across images. We first assemble each concept's
activation map over the full image, averaging overlapping windows. We then keep the pixels
with the largest activations until they contain 90\% of the positive activation mass, giving
a binary concept mask.

Let $M_c(x)$ be this mask for concept $c$ in image $x$, and let $G_l(x)$ be the ground-truth
mask of label $l$. Their overlap is measured by intersection over union,
\begin{equation}
    J_{c,l}(x)=\operatorname{IoU}\!\left(M_c(x),G_l(x)\right).
    \label{eq:evaluation-iou}
\end{equation}
For the images $I_l$ containing label $l$, Locality selects the best concept separately
in each image,
\begin{equation}
    \mathrm{Locality}_l=\frac{1}{|I_l|}\sum_{x\in I_l}\max_c J_{c,l}(x).
    \label{eq:locality}
\end{equation}
Locality consistency instead selects one concept for the whole label,
\begin{equation}
    \mathrm{Consistency}_l=\max_c\frac{1}{|I_l|}\sum_{x\in I_l}J_{c,l}(x).
    \label{eq:consistency}
\end{equation}
Thus, Locality measures whether some concept captures each region, while Locality consistency
measures whether one concept captures that label across images. Concept selection and scoring
use the same evaluation images. Both scores range from 0 to 1, with higher values indicating
better overlap.

\subsubsection{Concept Consistency $C^2$~\citep{c2}}
Following FaCT~\citep{c2}, C$^2$ asks whether a concept responds to similar visual
content across images, without requiring segmentation labels. We evaluate on ImageNet
validation~\citep{imagenet}, using DINOv2-S/14~\citep{oquab2024dinov2} and
TIPSv2-B/14~\citep{tipsv2} separately to provide semantic features.

For each concept, we select its strongest-activating images. We extract patch features with
the chosen backbone model and use AnyUp to increase their spatial resolution. The concept's activation
map weights these features to produce one vector describing the highlighted content in each
image. We compare these vectors across images using the C$^2$ scoring procedure.

\subsubsection{Decoder Stability~\citep{fel2025archetypal}}
Decoder stability~\citep{fel2025archetypal} measures whether independently trained SAEs recover similar dictionary
directions. We match concepts one-to-one between two SAEs using the Hungarian algorithm to
maximize the cosine similarity of their decoder vectors. The score is the average similarity
of the matched vectors, summarized across training runs. Higher values indicate more
reproducible dictionaries.

\subsubsection{Reconstruction Fidelity~\citep{fel2025archetypal}}
We measure reconstruction fidelity on CC3M validation using $R^2$, comparing the SAE's
full-dictionary reconstructions with the original CLIP patch features. The score measures
the feature variance explained by reconstruction relative to predicting the mean feature.
Higher values indicate better preservation of the original representations.

\FloatBarrier

\subsubsection{ImageNet Classification Protocol}
\label{app:classification-protocol}

Classification tests how much class information can be read from the sparse codes.
For \cref{tab:imagenet-classification}, we freeze each SAE and obtain full-dictionary patch
codes. We concatenate max- and average-pooled codes
to form one vector.

We train a linear classifier for each SAE on the 1,281,167 ImageNet
training images. Training uses Adam with learning rate $10^{-4}$, batches of 4096 images,
and 50 epochs. We report top-1 accuracy on all 50,000 validation images.

\FloatBarrier
\subsubsection{Steering Protocol}
\label{app:steering-protocol}

\paragraph{Models and inputs.}
We use LLaVA-1.5-7B with frozen weights and intervene at block 22 of its CLIP ViT-L/14-336 image
encoder. Native preprocessing produces a $336\times336$ image with 576 patches, each represented
by a 1024-dimensional feature. We use the full dictionary, and the language model receives the SAE reconstruction in place of the original
image features. Both SAEs are trained on CC3M features from this layer with the default training settings
(\cref{tab:sae-settings}), including three epochs and $k=20$, and \method uses DINOv2 ViT-B/14 as its
teacher, which has the same 14-pixel patch size as the image encoder. The expansion factor of 8 gives their 8192 concepts.

\paragraph{Images.}
We evaluate the 80 COCO object classes with 10 images per class in each run. We repeat the
evaluation four times, each time on different images. The COCO validation split does not contain
enough distinct images per class for four such runs, so we draw the images from the COCO
training split. The SAEs are trained only on CC3M and never see COCO images.

\paragraph{Selecting concepts.}
For each image and target object, we ask ``Is there a \{target\} in the image? Answer Yes or
No.'' We differentiate the difference between the Yes and No logits with respect to the SAE
activations and score each concept $j$ by
\begin{equation}
    a_j=\sum_{p=1}^{576} z_{p,j}\,
    \frac{\partial(\ell_{\mathrm{Yes}}-\ell_{\mathrm{No}})}{\partial z_{p,j}},
    \label{eq:steering-attribution}
\end{equation}
where $z_{p,j}$ is the activation of concept $j$ at patch $p$. We keep concepts with positive
scores and rank them in descending order. Selection is done separately for each image, target,
and SAE, and the ranking is computed once and reused for all budgets.

\paragraph{Budgets and intervention.}
For a budget of 10\%, 20\%, 40\%, 60\%, 80\%, or 100\%, we select the smallest set of
top-ranked concepts whose scores cover that share of the total positive attribution. The number
of selected concepts can therefore differ between images and SAEs. We set the selected concepts
to zero at every patch, decode the edited code, and pass the reconstruction to the language
model.

\paragraph{Captions and controls.}
We generate captions with the prompt ``Describe this image in detail, mentioning every distinct
object you can see.'' using greedy decoding with at most 256 new tokens. The 0\% condition passes
the image features through the SAE without removing concepts. Random controls remove the same
number of active concepts as the corresponding targeted intervention.

\paragraph{Judging and metrics.}
An LLM judge (GPT-6-Luna) receives the original caption, which LLaVA generates without any SAE,
the edited caption, the target label, and the annotated context labels, but not the image. Clear synonyms count as mentions. We only
count image--target pairs whose original caption mentions the target. Target
suppression is the fraction of edited captions that omit the target. Context retention is the
fraction of originally mentioned context labels that the edited caption retains. Joint success
requires that the target is omitted and that all originally mentioned context labels are
retained. Images whose original caption mentions no context label are excluded from context
retention and joint success but are kept for target suppression.

\paragraph{Aggregation.}
Within each of the four runs, we compute each metric separately for each class and average over
classes. We report the mean over the four runs, and the bands in \cref{fig:steering-tradeoff-budget}
span the four runs.

\FloatBarrier

\subsection{Additional Results}
\label{app:additional-results}

We extend the main comparisons with across-image and part-level analyses, additional
visualizations, and a closer look at the use of the Matryoshka groups.

\subsubsection{Across-Image Representation Consistency}
\label{app:across-image-representation}

\cref{tab:representation-consistency-across} extends the comparison to different
images. Although \method receives semantic supervision only within images, it achieves
higher across-image Same than both baselines, including MonoLoss, which uses cross-image
pairs during training. Rest also increases, but by less than Same.
\begin{table*}[!t]
\centering
\caption{\textbf{Across-image representation consistency.} Cosine similarity $\times 100$ (mean $\pm$ sample standard deviation over four seeds).
Same compares normalized image-region mean directions of the same label.
Rest averages patch-pair cosines between a target label and all
non-target patches in distinct images, including unlabeled background
and images without the target label.
Scores are label-balanced. Bold and underline mark the best and second-best means in each column.}
\label{tab:representation-consistency-across}
\small
\setlength{\tabcolsep}{2pt}
\renewcommand{\arraystretch}{1.18}
\setlength{\medmuskip}{1mu}
\begin{tabular*}{\textwidth}{@{\extracolsep{\fill}}l*{4}{c}@{}}
\toprule
& \multicolumn{2}{c}{VOC}
& \multicolumn{2}{c}{COCO-Stuff} \\
\cmidrule(lr){2-3}\cmidrule(lr){4-5}
Model
& Same $\uparrow$ & Rest $\downarrow$
& Same $\uparrow$ & Rest $\downarrow$ \\
\midrule
Vanilla MSAE & $53.05$\std{0.32} & \best{5.86}\std{0.06} & $37.82$\std{0.09} & \best{5.78}\std{0.07} \\
MonoLoss MSAE & \second{53.62}\std{0.60} & \second{6.48}\std{0.09} & \second{38.99}\std{0.40} & \second{6.57}\std{0.14} \\
\methodName & \best{69.45}\std{0.38} & $9.68$\std{0.12} & \best{57.41}\std{0.19} & $13.56$\std{0.12} \\
\bottomrule
\end{tabular*}
\end{table*}

\FloatBarrier
\subsubsection{Object--Part Analysis}
\label{app:object-part-analysis}

We examine whether patches within the same object part use similar sparse codes.
\cref{tab:representation-consistency-parts} shows higher Same for \method.
For all three models, Same is also higher for parts than for whole objects
(\cref{tab:representation-consistency}), consistent with greater visual similarity
within a part. Object- and part-level localization scores are reported separately in
\cref{tab:winner-locality}.
\begin{table}[!htbp]
\centering
\caption{\textbf{Representation consistency on PartImageNet parts.} Within-image cosine similarity $\times 100$ (mean $\pm$ sample standard deviation over four seeds). Same compares distinct patch codes assigned to the same part label. Bold marks the best mean and underline the second best.}
\label{tab:representation-consistency-parts}
\small
\setlength{\tabcolsep}{6pt}
\renewcommand{\arraystretch}{1.18}
\setlength{\medmuskip}{1mu}
\begin{tabular}{lc}
\toprule
Model & Same $\uparrow$ \\
\midrule
Vanilla MSAE & $52.35$\std{0.49} \\
MonoLoss MSAE & \second{53.67}\std{0.31} \\
\rowcolor{ourmethod} \method & \best{64.79}\std{0.11} \\
\bottomrule
\end{tabular}
\end{table}

\FloatBarrier
\subsubsection{Additional PCA Examples}
\label{app:more-pca}

\begin{figure}[!htbp]
\centering
\includegraphics[width=0.8\textwidth]{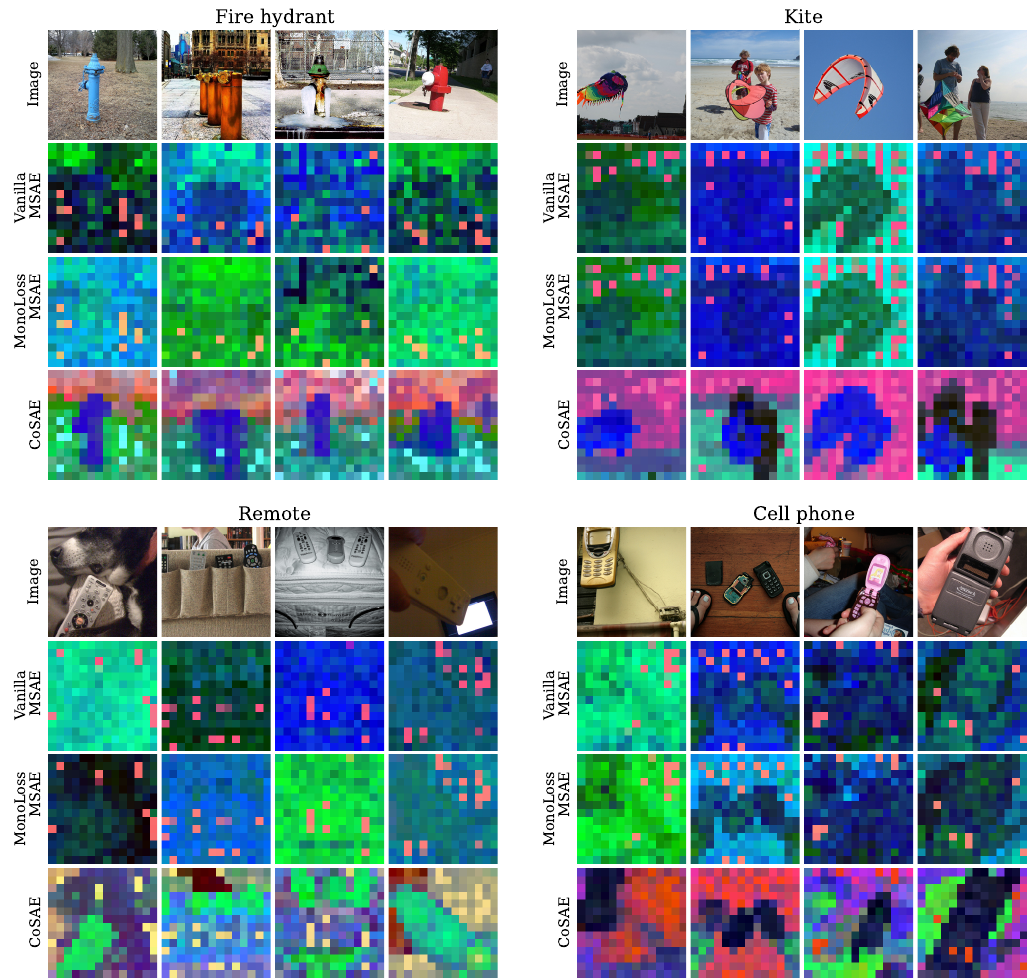}\\[8pt]
\includegraphics[width=0.8\textwidth]{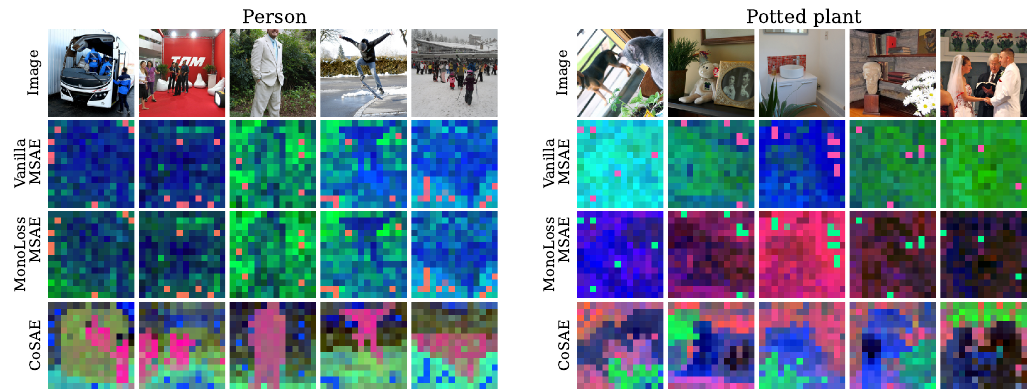}
\caption{\textbf{Additional PCA examples.} Shared PCA of patch-level SAE codes (first three
components as RGB) for COCO images per class, fit separately for
each model, as in \cref{fig:pca-classes}.}
\label{fig:more-pca}
\end{figure}

\cref{fig:more-pca} shows additional COCO images grouped by class. For each class and model,
one PCA is fit to the patch codes of all its images, and the first three components are shown
as RGB. These examples illustrate more coherent colors over related regions for \method,
while the baselines often mix object and background colors.

\FloatBarrier
\subsubsection{Localization: Absolute Scores}
\label{app:winner-locality}

\cref{tab:winner-locality} lists the absolute scores behind \cref{fig:winner-locality-gain}.

\begin{table*}[!htbp]
\centering
\caption{\textbf{Locality and Locality consistency.} Scores $\times 100$ (four-seed mean $\pm$ sample standard deviation). Locality selects a winner per image-label region, while Consistency selects one fixed concept per label across images. Bold and underline mark the best and second-best means in each metric, and \methodName{} is shaded.}
\label{tab:winner-locality}
\small
\setlength{\tabcolsep}{4pt}
\renewcommand{\arraystretch}{1.2}
\begin{tabular}{@{}l cc>{\columncolor{ourmethod}}c cc>{\columncolor{ourmethod}}c@{}}
\toprule
& \multicolumn{3}{c}{Locality $\uparrow$} & \multicolumn{3}{c}{Consistency $\uparrow$} \\
\cmidrule(lr){2-4}\cmidrule(lr){5-7}
Dataset & Vanilla MSAE & MonoLoss MSAE & \methodName & Vanilla MSAE & MonoLoss MSAE & \methodName \\
\midrule
VOC & $57.14$\std{0.25} & \second{57.20}\std{0.30} & \best{62.07}\std{0.16} & $46.65$\std{0.63} & \second{47.57}\std{0.22} & \best{50.31}\std{0.30} \\
Cityscapes & $37.35$\std{0.55} & \second{38.48}\std{0.28} & \best{40.83}\std{0.45} & $25.80$\std{0.89} & \second{28.26}\std{0.28} & \best{29.15}\std{1.05} \\
COCO-Stuff & \second{47.28}\std{0.07} & $47.09$\std{0.13} & \best{49.69}\std{0.06} & $28.30$\std{0.12} & \second{28.33}\std{0.27} & \best{30.36}\std{0.17} \\
PartImageNet objects & $67.02$\std{0.95} & \second{67.18}\std{1.36} & \best{73.65}\std{0.23} & $61.98$\std{1.35} & \second{62.13}\std{2.09} & \best{67.51}\std{0.53} \\
PartImageNet parts & \second{45.10}\std{0.13} & $44.83$\std{0.20} & \best{46.27}\std{0.26} & $33.32$\std{0.13} & \second{33.57}\std{0.21} & \best{34.82}\std{0.37} \\
\bottomrule
\end{tabular}
\end{table*}

\FloatBarrier
\subsubsection{Additional Localization Examples}
\label{app:more-locality}

\begin{figure}[p]
\centering
\resizebox{0.86\textwidth}{!}{%
    \input{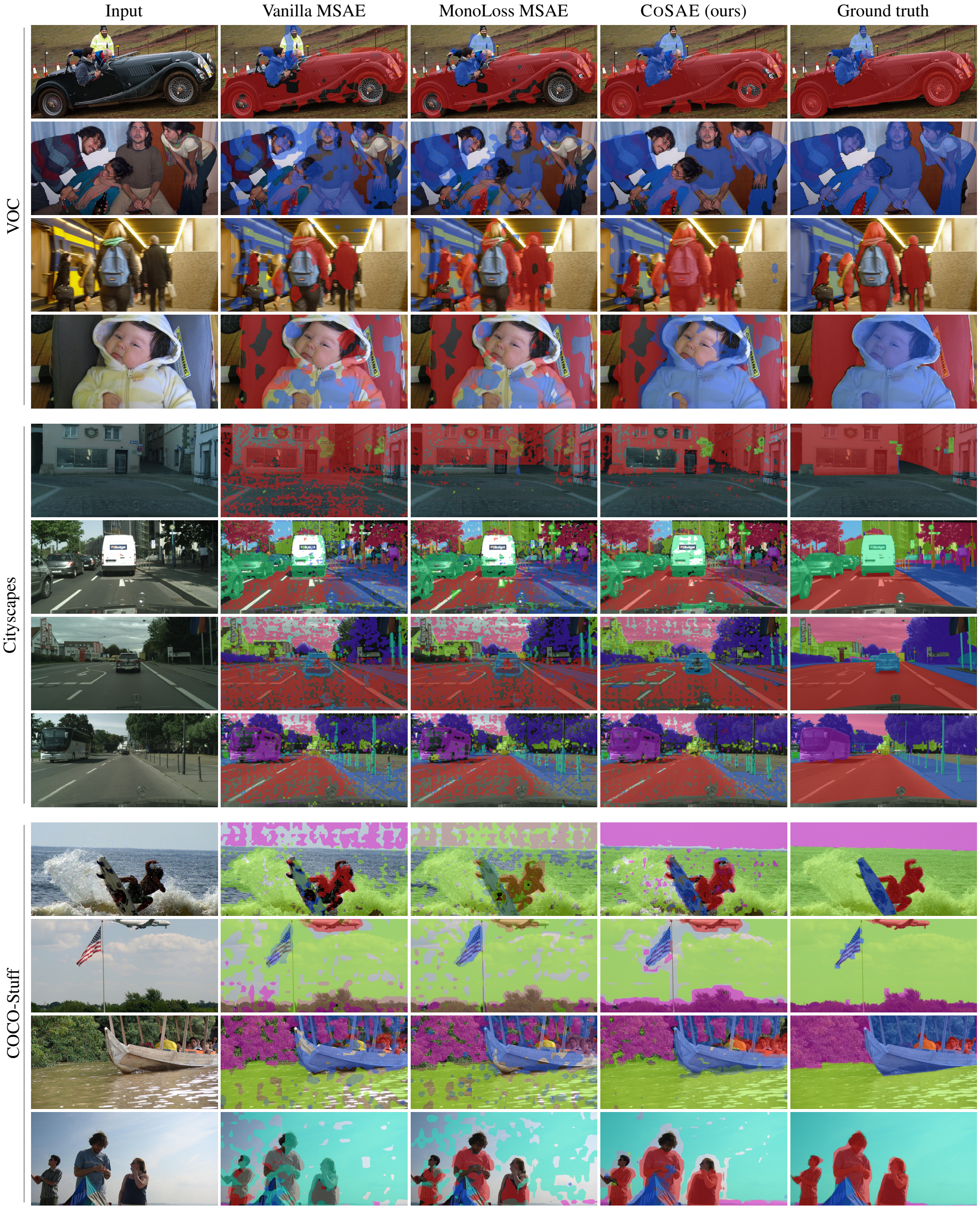}%
}
\caption{\textbf{Additional qualitative concept localization on VOC, Cityscapes, and COCO-Stuff.} As in
\cref{fig:qualitative-locality-seed42}, we compare Vanilla MSAE, MonoLoss MSAE, and \method with
ground truth segmentation. For each semantic label in an image, we overlay the single concept
mask with the highest IoU against its ground-truth region. Colors correspond to ground-truth
labels within each row, where overlapping masks blend colors.}
\label{fig:supp-locality-a}
\end{figure}

\cref{fig:supp-locality-a} shows more examples in the format of
\cref{fig:qualitative-locality-seed42}, from VOC, Cityscapes, and COCO-Stuff. For every evaluated
label of a scene, each model's single concept with the highest IoU against that label is shown.

\clearpage
\subsubsection{Concept Consistency Examples}
\label{app:c2-examples}

\begin{figure}[!htbp]
\centering
\includegraphics[width=\textwidth,height=0.85\textheight,keepaspectratio]{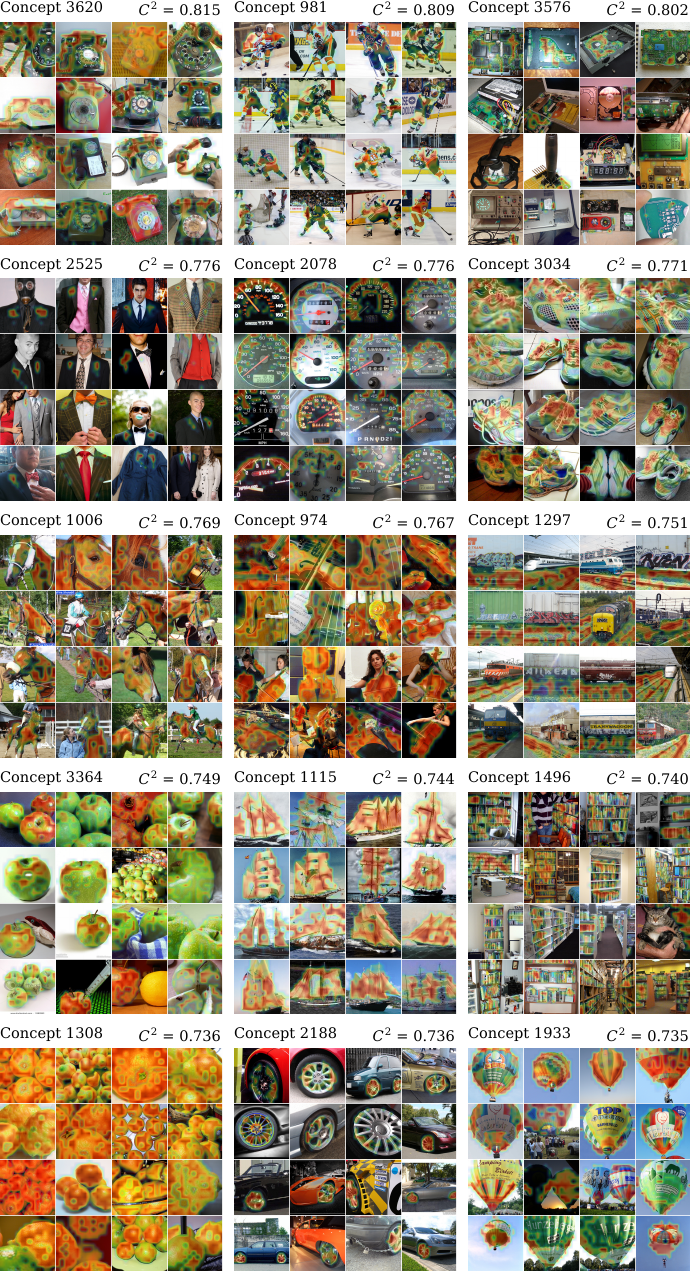}
\caption{\textbf{Concept activations for \method on ImageNet.} Each $4\times4$ block shows
16 activation heatmaps for one concept, with its ID and per-concept C$^2$ score (DINOv2).}
\label{fig:supp-c2}
\end{figure}

\cref{fig:supp-c2} shows how individual \method concepts respond across images.
Each square block shows one concept, with its ID and C$^2$ score.

\FloatBarrier
\subsubsection{Usage of the Matryoshka Groups}
\label{app:group-analysis}

\begin{figure}[!htbp]
\centering
\includegraphics[width=0.60\textwidth]{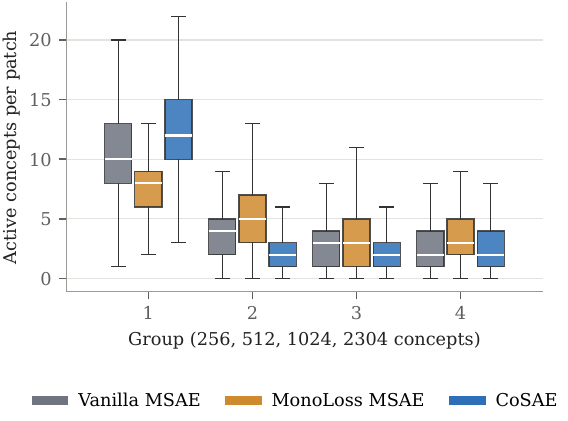}
\caption{\textbf{Activity of each Matryoshka group.} Number of active
concepts per patch in each group. Boxes show the median and quartiles, and whiskers extend to
1.5 times the interquartile range, without outliers. All 2.63M CC3M validation patches. One training seed.}
\label{fig:groups-active}
\end{figure}

We examine how the four groups of the default models are used, with one training seed per model. Each model encodes
all 2.63M CC3M validation patches.
\cref{fig:groups-active} shows that \method places more active concepts in the first
group than Vanilla MSAE, with a median of 12 versus 10 per patch. Its later groups each
have a median of 2 active concepts.

\begin{figure}[!htbp]
\centering
\includegraphics[width=\textwidth]{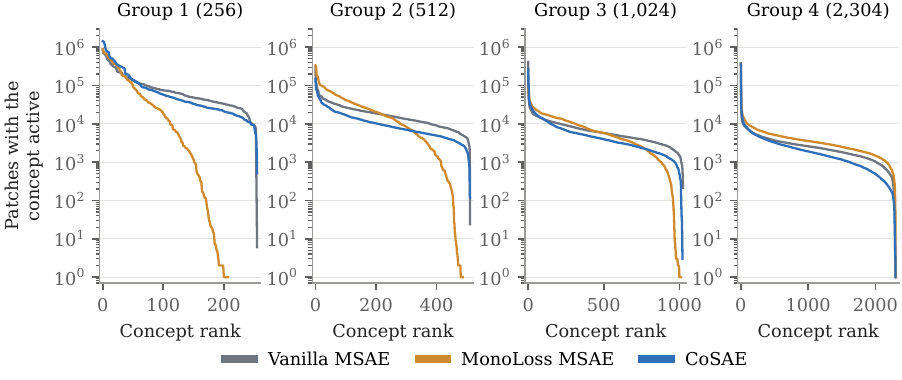}
\caption{\textbf{Concept usage within each Matryoshka group.} For every concept, we count the
CC3M validation patches (2.63M) on which it is active. Within each group, the concepts
of each model are sorted from most to least used, so the same rank refers to different concepts
in different models. A curve that ends before the group size means that the remaining concepts
never activate on this data. A flatter curve means that the concepts of the group are used more
evenly. One training seed.}
\label{fig:groups-usage}
\end{figure}

\cref{fig:groups-usage} checks whether each group uses its full set of concepts or
relies on only a subset. Vanilla MSAE and \method activate nearly every concept, whereas
MonoLoss MSAE leaves 18.8\% of the first group unused on this data. Thus, the greater
first-group activity of \method is accompanied by broad use of that group's dictionary.

\FloatBarrier
\subsubsection{Steering Examples}
\label{app:steering-examples}
\cref{fig:steering-examples,fig:steering-examples-2} show four examples at the 80\% budget. In each,
both SAEs remove the target, but \method keeps all originally mentioned context objects, whereas
Vanilla MSAE drops some of them.

\providecommand{\stT}[1]{{\setlength{\fboxsep}{0.5pt}\smash{\colorbox{red!20}{\vphantom{Ag}#1}}}}
\providecommand{\stC}[1]{{\setlength{\fboxsep}{0.5pt}\smash{\colorbox{green!22}{\vphantom{Ag}#1}}}}
\begin{figure}[!htbp]
\centering
\noindent{\small\textbf{Remove the refrigerator}}\par\smallskip
\noindent
\begin{minipage}[t]{0.16\textwidth}\scriptsize\raggedright\vspace{0pt}\includegraphics[width=\linewidth]{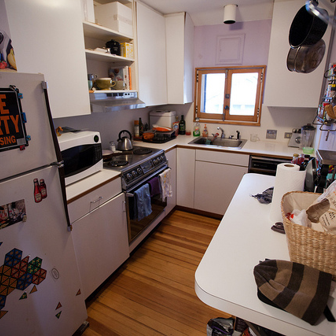}\par\smallskip
\textbf{Target}\par \stT{refrigerator}\par\smallskip
\textbf{Context}\par \stC{book}, \stC{bottle}, \stC{cup}, \stC{microwave}, \stC{oven}, \stC{sink}
\end{minipage}\hfill
\begin{minipage}[t]{0.262\textwidth}\scriptsize\raggedright\textbf{Original (no SAE)}\par
\smallskip
The image depicts a small, well-organized kitchen with white cabinets and a white countertop. The kitchen is equipped with a \stT{refrigerator} on the left side, a \stC{microwave} on the countertop, and an \stC{oven} below the countertop. There is also a \stC{sink} located towards the right side of the kitchen.\par\smallskip Various items can be seen throughout the kitchen, including a bowl placed on the countertop, a \stC{cup} near the \stC{sink}, and a \stC{bottle} on the countertop. Additionally, there are two knives, one near the \stC{sink} and the other closer to the \stC{oven}. A spoon is also visible on the countertop.\par\smallskip The kitchen is decorated with a few \stC{books}, which are placed on the countertop, and a vase is located near the \stC{sink}. A handbag can be seen on the floor, close to the right side of the kitchen.
\end{minipage}\hfill
\begin{minipage}[t]{0.262\textwidth}\scriptsize\raggedright\textbf{Vanilla MSAE}\par
{\color{black!60}Target removed, context kept 2/6\par Dropped: book, microwave, oven, sink}\par\smallskip
The image features a kitchen with a wooden table and a chair. On the table, there is a \stC{cup} and a bowl, possibly containing food or drinks. A spoon is also present on the table, likely used for eating or serving the contents of the bowl.\par\smallskip In addition to the table and chair, there are two \stC{bottles} in the scene, one located near the left edge of the image and the other towards the right side. A handbag can be seen placed on the floor, close to the right side of the table.
\end{minipage}\hfill
\begin{minipage}[t]{0.262\textwidth}\scriptsize\raggedright\textbf{\methodName}\par
{\color{black!60}Target removed, context kept 6/6}\par\smallskip
The image features a cozy kitchen with a wooden floor and a dining table. The table is set with various items, including a \stC{cup}, a bowl, a spoon, and a fork. There are also two \stC{bottles} placed on the table.\par\smallskip In addition to the tableware, the kitchen is equipped with a \stC{microwave} and an \stC{oven}. A \stC{sink} can be seen in the background, and a potted plant is placed near the edge of the room. A chair is positioned close to the dining table, and a handbag is placed on the floor.\par\smallskip The kitchen is well-organized, with a few \stC{books} scattered around, possibly cookbooks or other reading materials. A clock is mounted on the wall, and a vase is placed on the dining table, adding a decorative touch to the space.
\end{minipage}

\medskip\noindent\rule{\textwidth}{0.3pt}\par\medskip
\noindent{\small\textbf{Remove the bed}}\par\smallskip
\noindent
\begin{minipage}[t]{0.16\textwidth}\scriptsize\raggedright\vspace{0pt}\includegraphics[width=\linewidth]{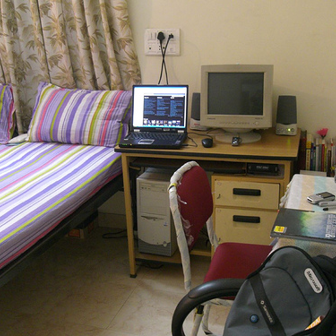}\par\smallskip
\textbf{Target}\par \stT{bed}\par\smallskip
\textbf{Context}\par \stC{backpack}, \stC{book}, \stC{chair}, \stC{laptop}, \stC{mouse}, \stC{tv}
\end{minipage}\hfill
\begin{minipage}[t]{0.262\textwidth}\scriptsize\raggedright\textbf{Original (no SAE)}\par
\smallskip
The image depicts a small, cozy bedroom with a \stT{bed} occupying the left side of the room. On the \stT{bed}, there is a \stC{laptop} and a \stC{mouse}, indicating that the room is used for work or study. A \stC{chair} is placed in the room, situated near the right side of the \stT{bed}.\par\smallskip In addition to the bedroom furniture, there are several \stC{books} scattered throughout the room, with some placed on the \stT{bed} and others on the floor. A \stC{backpack} can be seen on the right side of the room, possibly containing more \stC{books} or personal belongings. A \stC{TV} is mounted on the wall, providing entertainment in the bedroom.
\end{minipage}\hfill
\begin{minipage}[t]{0.262\textwidth}\scriptsize\raggedright\textbf{Vanilla MSAE}\par
{\color{black!60}Target removed, context kept 5/6\par Dropped: chair}\par\smallskip
The image features a room with a desk and a \stC{laptop} computer on it. The \stC{laptop} is positioned towards the center of the desk, and a \stC{mouse} can be seen on the right side of the desk. There are also several \stC{books} scattered around the room, with some placed on the desk and others on the floor.\par\smallskip In addition to the \stC{laptop} and \stC{books}, there is a \stC{TV} mounted on the wall in the background. A \stC{backpack} is located on the left side of the room, and a handbag can be seen on the right side. The room appears to be a comfortable workspace or study area.
\end{minipage}\hfill
\begin{minipage}[t]{0.262\textwidth}\scriptsize\raggedright\textbf{\methodName}\par
{\color{black!60}Target removed, context kept 6/6}\par\smallskip
The image features a room with a desk and a \stC{laptop} computer on it. The desk is surrounded by various items, including a \stC{TV}, a \stC{mouse}, and a keyboard. There are also several \stC{books} scattered around the room, some on the desk and others on the floor.\par\smallskip In addition to the desk setup, there is a \stC{chair} positioned in the room, and a \stC{backpack} can be seen placed near the desk. The room also has a dining table, and a handbag is placed on the floor. A cell phone is visible on the desk, and a bottle is located near the edge of the room.
\end{minipage}

\caption{\textbf{Steering examples.} Captions of LLaVA-1.5-7B for the original image without any SAE, and after zeroing the concepts selected for the target object at the 80\% attribution-mass budget with Vanilla MSAE and with \method (\cref{app:steering-protocol}). Mentions of the target are shown in red and mentions of context objects in green, found by word matching. Whether the target is removed and which context objects are kept is judged by the LLM judge from the captions.}
\label{fig:steering-examples}
\end{figure}

\begin{figure}[!htbp]
\centering
\noindent{\small\textbf{Remove the sandwich}}\par\smallskip
\noindent
\begin{minipage}[t]{0.16\textwidth}\scriptsize\raggedright\vspace{0pt}\includegraphics[width=\linewidth]{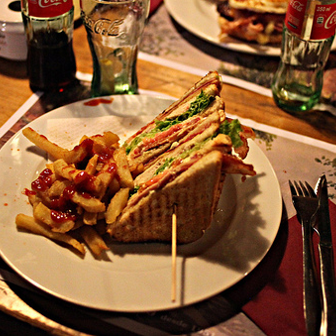}\par\smallskip
\textbf{Target}\par \stT{sandwich}\par\smallskip
\textbf{Context}\par \stC{bottle}, \stC{cup}, \stC{dining table}, \stC{fork}, \stC{knife}
\end{minipage}\hfill
\begin{minipage}[t]{0.262\textwidth}\scriptsize\raggedright\textbf{Original (no SAE)}\par
\smallskip
The image features a \stC{dining table} with a plate of food, including a \stT{sandwich} and a side of french fries. The \stT{sandwich} is cut in half, making it easier to eat. There are also two glasses on the table, one near the top left corner and the other near the top right corner.\par\smallskip In addition to the food and glasses, there are two \stC{bottles} on the table, one located near the top left corner and the other near the top right corner. A \stC{fork} can be seen on the right side of the table, and a \stC{knife} is placed on the left side. A \stC{cup} is also present on the left side of the table.
\end{minipage}\hfill
\begin{minipage}[t]{0.262\textwidth}\scriptsize\raggedright\textbf{Vanilla MSAE}\par
{\color{black!60}Target removed, context kept 2/5\par Dropped: bottle, cup, knife}\par\smallskip
The image features a \stC{dining table} with a white plate on it, containing a variety of food items. There are several pieces of broccoli spread across the plate, as well as a few carrots. A \stC{fork} is placed on the table, ready to be used for enjoying the meal.\par\smallskip In addition to the main \stC{dining table}, there are two smaller \stC{dining tables} visible in the scene. One of the smaller tables is located near the left edge of the image, while the other is situated towards the right side.
\end{minipage}\hfill
\begin{minipage}[t]{0.262\textwidth}\scriptsize\raggedright\textbf{\methodName}\par
{\color{black!60}Target removed, context kept 5/5}\par\smallskip
The image features a \stC{dining table} with a variety of items on it. There are two plates, one on the left side and the other on the right side of the table. A \stC{fork} is placed on the left side of the table, while a \stC{knife} is located on the right side.\par\smallskip In addition to the tableware, there are two \stC{bottles} on the table, one near the top left corner and the other near the top right corner. A \stC{cup} can be seen on the left side of the table, and a bowl is placed in the middle of the table. A spoon is also present on the right side of the table.\par\smallskip The table is surrounded by chairs, with one on the left side and another on the right side. A potted plant is situated near the top right corner of the table, adding a touch of greenery to the scene.
\end{minipage}

\medskip\noindent\rule{\textwidth}{0.3pt}\par\medskip
\noindent{\small\textbf{Remove the oven}}\par\smallskip
\noindent
\begin{minipage}[t]{0.16\textwidth}\scriptsize\raggedright\vspace{0pt}\includegraphics[width=\linewidth]{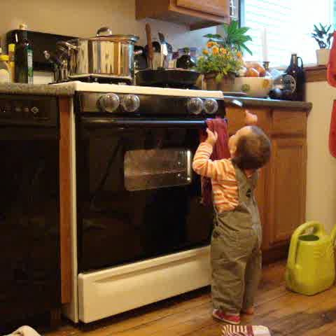}\par\smallskip
\textbf{Target}\par \stT{oven}\par\smallskip
\textbf{Context}\par \stC{bottle}, \stC{bowl}, \stC{person}, \stC{potted plant}
\end{minipage}\hfill
\begin{minipage}[t]{0.262\textwidth}\scriptsize\raggedright\textbf{Original (no SAE)}\par
\smallskip
The image features a young child standing in a kitchen, reaching up to grab a towel hanging from an \stT{oven} door. The child is wearing a striped shirt and appears to be focused on the task at hand.\par\smallskip The kitchen is well-equipped with various appliances and items. There is a refrigerator on the left side of the room, an \stT{oven} in the center, and a sink towards the right side. A \stC{potted plant} can be seen in the background, adding a touch of greenery to the space.\par\smallskip In addition to the appliances, there are several \stC{bottles} scattered throughout the kitchen, with some placed on the countertops and others on the floor. A \stC{bowl} is also visible on the countertop, likely used for food preparation.
\end{minipage}\hfill
\begin{minipage}[t]{0.262\textwidth}\scriptsize\raggedright\textbf{Vanilla MSAE}\par
{\color{black!60}Target removed, context kept 2/4\par Dropped: bottle, bowl}\par\smallskip
The image features a young child standing in a room, holding a red towel. The child appears to be in the process of putting on the towel. The room has a dining table in the background, and a \stC{potted plant} is placed nearby.\par\smallskip There are several cups scattered around the room, with one near the dining table, another on the floor, and a third one closer to the child. A vase can also be seen in the room, adding to the overall decoration of the space.
\end{minipage}\hfill
\begin{minipage}[t]{0.262\textwidth}\scriptsize\raggedright\textbf{\methodName}\par
{\color{black!60}Target removed, context kept 4/4}\par\smallskip
The image features a young child standing in a room, holding a towel. The child appears to be in the process of drying off after a bath. The room is furnished with a dining table and a chair, both located towards the right side of the room.\par\smallskip There are several \stC{potted plants} in the room, with one placed near the left side, another in the middle, and the third one on the right side. A vase can be seen on the dining table, and a \stC{bottle} is located near the top left corner of the room. Additionally, there is a \stC{bowl} placed on the table, and a cup is situated on the right side of the room.
\end{minipage}

\caption{\textbf{Steering examples, continued.} Same setup as \cref{fig:steering-examples}.}
\label{fig:steering-examples-2}
\end{figure}

\FloatBarrier
\subsection{Ablations}
\label{app:ablations}

These experiments examine the dictionary structure, semantic objective, and teacher.
Each subsection states what changes relative to the default setting that were used in the main paper.

\subsubsection{CoSAE Without a Matryoshka Hierarchy}
\label{app:non-matryoshka}

\emph{Does semantic supervision also help without nested dictionaries?}
We train matched Vanilla SAE (Not Matryoshka SAE) and \method variants with one group containing all
4096 concepts. This removes the nested reconstruction objectives. The semantic variant supervises the full
sparse code. Both use the default CLIP ViT-B/16 features, CC3M training data,
and three training epochs. For comparison, both tables also include the default Vanilla MSAE and
\method models, which use the Matryoshka hierarchy.

\cref{tab:non-matryoshka-regions} shows that semantic supervision
improves Locality and Locality consistency on every evaluated label set
even without a Matryoshka hierarchy. C$^2$ also increases under both
the DINOv2 and TIPSv2 references (\cref{tab:non-matryoshka-quality}). These improvements
therefore do not require nested dictionaries. Same increases, while
Rest decreases on VOC and
PartImageNet but increases on COCO-Stuff and Cityscapes. The agreement
within regions and the separation from their surroundings should thus be
considered together.

The condensed comparison in \cref{tab:non-matryoshka-quality} also shows the
effect of the hierarchy: Matryoshka \method retains more reconstruction fidelity than
its single-group counterpart, with similar average localization and lower C$^2$.

\begin{table*}[!htbp]
\centering
\caption{\textbf{Reconstruction, concept consistency, and localization with and without a Matryoshka hierarchy.} Locality and Locality consistency ($\times100$) average over VOC, COCO-Stuff, Cityscapes, and PartImageNet objects and parts. We average datasets per seed, then report the mean and sample standard deviation over four seeds. $R^2$ and C$^2$ use their native scales. Bold marks the better mean within each architecture. The Matryoshka rows are the default models, with \method shaded.}
\label{tab:non-matryoshka-quality}
\small
\setlength{\tabcolsep}{4pt}
\renewcommand{\arraystretch}{1.18}
\begin{tabular}{@{}lcccccc@{}}
\toprule
& & Reconstruction & \multicolumn{2}{c}{C$^2$ $\uparrow$} & \multicolumn{2}{c}{Localization} \\
\cmidrule(lr){4-5}\cmidrule(lr){6-7}
Model & Matryoshka & $R^2$ $\uparrow$ & DINOv2 & TIPSv2 & Locality $\uparrow$ & Consistency $\uparrow$ \\
\midrule
Vanilla & \xmark & \best{0.615}\std{0.001} & $0.22$\std{0.001} & $0.16$\std{0.001} & $50.23$\std{0.14} & $37.75$\std{0.20} \\
\method & \xmark & $0.507$\std{0.002} & \best{0.31}\std{0.001} & \best{0.24}\std{0.001} & \best{54.97}\std{0.03} & \best{42.60}\std{0.07} \\
\midrule
Vanilla & \cmark & \best{0.605}\std{0.001} & $0.25$\std{0.002} & $0.19$\std{0.002} & $50.78$\std{0.31} & $39.21$\std{0.44} \\
\rowcolor{ourmethod} \method & \cmark & $0.524$\std{0.002} & \best{0.30}\std{0.001} & \best{0.24}\std{0.001} & \best{54.50}\std{0.16} & \best{42.43}\std{0.32} \\
\bottomrule
\end{tabular}
\end{table*}

\begin{table*}[!htbp]
\centering
\caption{\textbf{Localization and within-image representation consistency with and without a Matryoshka hierarchy.} All scores are multiplied by 100 and report four-seed means and sample standard deviations. PartImageNet part localization is object-balanced, while representation scores are label-balanced. Bold marks the better mean of Vanilla and \method within each architecture, with or without a Matryoshka hierarchy, per dataset and column. The rows with a Matryoshka hierarchy are the default Vanilla MSAE and \method models, with \method shaded.}
\label{tab:non-matryoshka-regions}
\small
\setlength{\tabcolsep}{3pt}
\renewcommand{\arraystretch}{1.15}
\begin{tabular}{@{}llccccc@{}}
\toprule
& & & \multicolumn{2}{c}{Localization} & \multicolumn{2}{c}{Representation Consistency} \\
\cmidrule(lr){4-5}\cmidrule(lr){6-7}
Dataset & Model & Matryoshka & Locality $\uparrow$ & Consistency $\uparrow$ & Same $\uparrow$ & Rest $\downarrow$ \\
\midrule
\multirow{4}{*}[-0.5ex]{VOC} & Vanilla & \xmark & $56.35$\std{0.21} & $44.66$\std{0.31} & $42.74$\std{0.12} & $18.42$\std{0.18} \\
 & \method & \xmark & \best{62.72}\std{0.13} & \best{50.68}\std{0.26} & \best{61.41}\std{0.23} & \best{13.63}\std{0.10} \\
\cmidrule(lr){2-7}
 & Vanilla & \cmark & $57.14$\std{0.25} & $46.65$\std{0.63} & $46.46$\std{0.41} & $21.75$\std{0.41} \\
\rowcolor{ourmethod} \cellcolor{white} & \method & \cmark & \best{62.07}\std{0.16} & \best{50.31}\std{0.30} & \best{58.01}\std{0.25} & \best{13.78}\std{0.08} \\
\midrule
\multirow{4}{*}[-0.5ex]{COCO-Stuff} & Vanilla & \xmark & $47.05$\std{0.03} & $26.19$\std{0.14} & $40.30$\std{0.13} & \best{17.23}\std{0.16} \\
 & \method & \xmark & \best{49.95}\std{0.07} & \best{30.59}\std{0.15} & \best{61.94}\std{0.15} & $20.15$\std{0.06} \\
\cmidrule(lr){2-7}
 & Vanilla & \cmark & $47.28$\std{0.07} & $28.30$\std{0.12} & $43.98$\std{0.04} & $20.61$\std{0.04} \\
\rowcolor{ourmethod} \cellcolor{white} & \method & \cmark & \best{49.69}\std{0.06} & \best{30.36}\std{0.17} & \best{57.94}\std{0.20} & \best{19.21}\std{0.02} \\
\midrule
\multirow{4}{*}[-0.5ex]{Cityscapes} & Vanilla & \xmark & $37.10$\std{0.27} & $25.27$\std{0.68} & $31.54$\std{0.37} & \best{12.81}\std{0.37} \\
 & \method & \xmark & \best{41.88}\std{0.19} & \best{28.63}\std{0.28} & \best{53.61}\std{0.19} & $17.60$\std{0.19} \\
\cmidrule(lr){2-7}
 & Vanilla & \cmark & $37.35$\std{0.55} & $25.80$\std{0.89} & $34.42$\std{0.54} & \best{14.46}\std{0.83} \\
\rowcolor{ourmethod} \cellcolor{white} & \method & \cmark & \best{40.83}\std{0.45} & \best{29.15}\std{1.05} & \best{49.74}\std{0.66} & $16.22$\std{0.38} \\
\midrule
\multirow{4}{*}[-0.5ex]{PartImageNet objects} & Vanilla & \xmark & $64.83$\std{0.34} & $58.61$\std{0.64} & $41.45$\std{0.11} & $18.94$\std{0.16} \\
 & \method & \xmark & \best{73.66}\std{0.21} & \best{67.75}\std{0.26} & \best{58.81}\std{0.32} & \best{10.86}\std{0.18} \\
\cmidrule(lr){2-7}
 & Vanilla & \cmark & $67.02$\std{0.95} & $61.98$\std{1.35} & $44.49$\std{0.54} & $21.74$\std{0.33} \\
\rowcolor{ourmethod} \cellcolor{white} & \method & \cmark & \best{73.65}\std{0.23} & \best{67.51}\std{0.53} & \best{55.79}\std{0.08} & \best{11.31}\std{0.12} \\
\midrule
\multirow{4}{*}[-0.5ex]{PartImageNet parts} & Vanilla & \xmark & $45.81$\std{0.09} & $34.03$\std{0.07} & $49.60$\std{0.14} & $21.58$\std{0.19} \\
 & \method & \xmark & \best{46.64}\std{0.12} & \best{35.36}\std{0.17} & \best{68.35}\std{0.29} & \best{17.35}\std{0.18} \\
\cmidrule(lr){2-7}
 & Vanilla & \cmark & $45.10$\std{0.13} & $33.32$\std{0.13} & $52.35$\std{0.49} & $24.62$\std{0.34} \\
\rowcolor{ourmethod} \cellcolor{white} & \method & \cmark & \best{46.27}\std{0.26} & \best{34.82}\std{0.37} & \best{64.79}\std{0.11} & \best{17.20}\std{0.07} \\
\bottomrule
\end{tabular}
\end{table*}

\FloatBarrier
\subsubsection{Supervising All Matryoshka Prefixes}
\label{app:all-prefix-supervision}

\emph{What changes when the final group also receives semantic supervision?}
We retain the four-group Matryoshka architecture and extend the semantic
loss from the first three cumulative prefixes to all four, including the
full dictionary. The final group is always trained for reconstruction,
so this ablation changes semantic supervision, not whether the group is
trained. Backbone, teacher, sparsity, margins, and training settings match
the default \method.
Normalized geometric prefix weights change from $(4/7,2/7,1/7)$ to
$(8/15,4/15,2/15,1/15)$, so adding the full prefix also redistributes the
fixed supervision weight. We compare both variants with the default
Vanilla MSAE across four seeds.

\cref{tab:all-prefix-quality} compares the full dictionaries. Supervising all
prefixes gives small gains in average Locality, Locality consistency, and
within-image Same, while Rest is almost unchanged. Reconstruction $R^2$ decreases from 0.524 to 0.51, and decoder stability decreases from 0.63 to 0.62. Leaving the final group free of direct semantic
supervision therefore preserves slightly more reconstruction fidelity
and more reproducible decoder directions, with similar localization
and representation consistency.

\begin{table*}[!htbp]
\centering
\caption{\textbf{Full-dictionary evaluation when supervising all prefixes.} Locality and Locality consistency average over VOC, COCO-Stuff, Cityscapes, and PartImageNet objects and parts. Within-image Same and Rest average over VOC, COCO-Stuff, and PartImageNet objects. These four scores are multiplied by 100. Dataset averages are computed per seed, then reported as mean and sample standard deviation over four seeds. Decoder stability summarizes the six seed pairs. Bold and underline mark the best and second-best means, respectively. The shaded row is the default \method.}
\label{tab:all-prefix-quality}
\label{tab:all-prefix-regions}
\small
\setlength{\tabcolsep}{4pt}
\renewcommand{\arraystretch}{1.18}
\begin{tabular}{@{}lcccccc@{}}
\toprule
& Reconstruction & Decoder & \multicolumn{2}{c}{Localization} & \multicolumn{2}{c}{Representation Consistency} \\
\cmidrule(lr){4-5}\cmidrule(lr){6-7}
Model & $R^2$ $\uparrow$ & stability $\uparrow$ & Locality $\uparrow$ & Consistency $\uparrow$ & Same $\uparrow$ & Rest $\downarrow$ \\
\midrule
Vanilla MSAE & \best{0.605}\std{0.001} & $0.61$\std{0.003} & $50.78$\std{0.31} & $39.21$\std{0.44} & $44.98$\std{0.31} & $21.37$\std{0.23} \\
\rowcolor{ourmethod} \method & \second{0.524}\std{0.002} & \best{0.63}\std{0.002} & \second{54.50}\std{0.16} & \second{42.43}\std{0.32} & \second{57.24}\std{0.15} & \best{14.77}\std{0.05} \\
\method (all prefixes) & $0.51$\std{0.002} & \second{0.62}\std{0.004} & \best{54.75}\std{0.11} & \best{42.48}\std{0.16} & \best{57.88}\std{0.09} & \second{14.78}\std{0.03} \\
\bottomrule
\end{tabular}
\end{table*}

\FloatBarrier
\subsubsection{Semantic Prefix Weights}
\label{app:prefix-weights}

We retrain \method with equal semantic-loss weights $(1/3,1/3,1/3)$ for the first three
prefixes, replacing the default normalized geometric weights $(4/7,2/7,1/7)$ (ratio $1/2$),
with all other settings unchanged (\cref{tab:prefix-weights}).

\begin{table*}[!htbp]
\centering
\caption{\textbf{Semantic prefix weights.} Locality, Consistency, and within-image Same and Rest are averaged equally over VOC, COCO-Stuff, Cityscapes, and PartImageNet objects and parts. $R^2$ uses CC3M validation; C$^2$ uses ImageNet validation. Bold marks the better score.}
\label{tab:prefix-weights}
\small
\setlength{\tabcolsep}{5pt}
\renewcommand{\arraystretch}{1.15}
\begin{tabular}{@{}lccccccc@{}}
\toprule
& Reconstruction & \multicolumn{2}{c}{C$^2$ $\uparrow$} & \multicolumn{2}{c}{Localization} & \multicolumn{2}{c}{Representation Consistency} \\
\cmidrule(lr){3-4}\cmidrule(lr){5-6}\cmidrule(lr){7-8}
Prefix weights & $R^2$ $\uparrow$ & DINOv2 & TIPSv2 & Locality $\uparrow$ & Consistency $\uparrow$ & Same $\uparrow$ & Rest $\downarrow$ \\
\midrule
\rowcolor{ourmethod} Geometric (default) & \best{52.23} & \best{29.58} & \best{23.53} & \best{54.45} & \best{42.18} & \best{57.30} & \best{15.49} \\
Equal & $51.55$ & $29.10$ & $23.33$ & $54.35$ & $42.04$ & $57.27$ & $15.60$ \\
\bottomrule
\end{tabular}
\end{table*}

\FloatBarrier
\subsubsection{Matryoshka Group Layout}
\label{app:layout}

\emph{Does the benefit of semantic supervision depend on how the dictionary is split into nested
groups?} We train Vanilla MSAE and \method once with three additional layouts of the
4096 concepts, which change both the number of groups and their sizes (\cref{tab:layout}). All
models use $k=20$. For \method, the semantic loss supervises every prefix except the full
dictionary, and all other settings match the default setting.

The configured fractions below allocate concepts to disjoint groups, in order.
Each cumulative prefix contains all groups up to that point.
\begin{itemize}
    \item Two groups: $(20,\,80)\%$.
    \item Four groups (default): $(6.25,\,12.5,\,25,\,56.25)\%$.
    \item Five groups: $(0.2,\,0.9,\,3.5,\,18.9,\,76.5)\%$.
    \item Six groups: $(0.8,\,3,\,6,\,12,\,24,\,54.2)\%$.
\end{itemize}
\cref{tab:layout} gives the resulting integer group sizes and scores.

\method improves over Vanilla MSAE in every layout. It raises C$^2$, Locality, Locality
consistency, and Same, and lowers Rest, while $R^2$ decreases as in the main paper. The layout
mainly shifts the balance between reconstruction and concept consistency. Layouts with a very
small first group of 8 or 32 concepts keep more reconstruction fidelity but reach a lower
C$^2$, whereas localization is similar across layouts. We use the four-group layout as the default because it balances the size of the first group against the number of groups, and it
gives the highest C$^2$ of the four layouts. The preferred layout may differ for other
dictionary sizes.

\begin{table*}[!htbp]
\centering
\caption{\textbf{Matryoshka group layouts.} Each block splits the 4096 concepts into a different number of nested groups, listed by size. All models use $k=20$ and one training seed. Locality and Locality consistency are averaged over VOC, COCO-Stuff, Cityscapes, and PartImageNet objects and parts. Same and Rest are within-image scores averaged over VOC, COCO-Stuff, and PartImageNet objects. Locality, Locality consistency, Same, and Rest are multiplied by 100. Bold marks the better of Vanilla MSAE and \method within each layout. The default layout is 256, 512, 1024, 2304.}
\label{tab:layout}
\small
\setlength{\tabcolsep}{5pt}
\renewcommand{\arraystretch}{1.15}
\begin{tabular}{@{}llccccccc@{}}
\toprule
& & Reconstruction & \multicolumn{2}{c}{C$^2$ $\uparrow$} & \multicolumn{2}{c}{Localization} & \multicolumn{2}{c}{Representation Consistency} \\
\cmidrule(lr){4-5}\cmidrule(lr){6-7}\cmidrule(lr){8-9}
Group sizes & Model & $R^2$ $\uparrow$ & DINOv2 & TIPSv2 & Locality $\uparrow$ & Consistency $\uparrow$ & Same $\uparrow$ & Rest $\downarrow$ \\
\midrule
\multirow{2}{2.3cm}{\raggedright 819, 3277} & Vanilla MSAE & \best{0.607} & $0.24$ & $0.18$ & $50.61$ & $38.70$ & $44.18$ & $20.09$ \\
 & \method & $0.525$ & \best{0.29} & \best{0.23} & \best{54.40} & \best{42.20} & \best{56.95} & \best{14.77} \\
\midrule
\multirow{2}{2.3cm}{\raggedright 256, 512, 1024, 2304} & Vanilla MSAE & \best{0.605} & $0.25$ & $0.19$ & $51.07$ & $39.60$ & $45.40$ & $21.66$ \\
 & \method & $0.522$ & \best{0.30} & \best{0.24} & \best{54.65} & \best{42.39} & \best{57.35} & \best{14.70} \\
\midrule
\multirow{2}{2.3cm}{\raggedright 8, 36, 143, 774, 3135} & Vanilla MSAE & \best{0.599} & $0.25$ & $0.19$ & $51.01$ & $39.75$ & $47.05$ & $23.98$ \\
 & \method & $0.544$ & \best{0.27} & \best{0.22} & \best{54.26} & \best{42.32} & \best{53.81} & \best{15.53} \\
\midrule
\multirow{2}{2.3cm}{\raggedright 32, 122, 245, 491, 983, 2223} & Vanilla MSAE & \best{0.600} & $0.25$ & $0.19$ & $50.84$ & $39.48$ & $46.02$ & $22.29$ \\
 & \method & $0.534$ & \best{0.29} & \best{0.23} & \best{54.19} & \best{42.30} & \best{54.04} & \best{14.81} \\
\bottomrule
\end{tabular}
\end{table*}

\FloatBarrier
\subsubsection{Sparsity}
\label{app:sparsity-k}

\emph{How does the average number of active concepts per patch affect \method?} We compare
Vanilla MSAE and \method at $k=10$ and the default $k=20$, keeping the four-group layout
and all other training settings unchanged (\cref{tab:sparsity-k}).

At $k=10$, \method still improves the averaged Locality, Locality consistency, Same, and Rest
over Vanilla MSAE. Halving $k$ lowers $R^2$ for both models, and more for \method. The localization
and representation gains of semantic supervision hold at both values of $k$.

\begin{table*}[!htbp]
\centering
\caption{\textbf{Sparsity $k$.} Locality and Locality consistency are averaged over VOC, COCO-Stuff, Cityscapes, and PartImageNet objects and parts. Same and Rest are within-image scores averaged over VOC, COCO-Stuff, and PartImageNet objects. Bold marks the better of Vanilla MSAE and \method at each $k$.}
\label{tab:sparsity-k}
\small
\setlength{\tabcolsep}{5pt}
\renewcommand{\arraystretch}{1.15}
\begin{tabular}{@{}llccccc@{}}
\toprule
& & Reconstruction & \multicolumn{2}{c}{Localization} & \multicolumn{2}{c}{Representation Consistency} \\
\cmidrule(lr){4-5}\cmidrule(lr){6-7}
$k$ & Model & $R^2$ $\uparrow$ & Locality $\uparrow$ & Consistency $\uparrow$ & Same $\uparrow$ & Rest $\downarrow$ \\
\midrule
\multirow{2}{*}{10} & Vanilla MSAE & \best{0.525} & $49.58$ & $38.52$ & $45.01$ & $18.90$ \\
 & \method & $0.405$ & \best{52.14} & \best{41.01} & \best{57.51} & \best{14.70} \\
\midrule
\multirow{2}{*}{20 (default)} & Vanilla MSAE & \best{0.605} & $51.07$ & $39.60$ & $45.40$ & $21.66$ \\
 & \method & $0.522$ & \best{54.65} & \best{42.39} & \best{57.35} & \best{14.70} \\
\bottomrule
\end{tabular}
\end{table*}

\raggedbottom
\FloatBarrier
\subsubsection{Straight-Through Estimator}
\label{app:ste}

\emph{What does the straight-through estimator add?} BatchTopK passes no gradient to discarded
activations, so without STE the semantic loss can only reshape concepts that are already
selected (\cref{sec:method:semantic}). We train the default setting without STE, keeping all
other settings identical, and compare it with the same model trained with STE, using one training seed.

\cref{tab:ste} shows that STE raises C$^2$ from 0.23 to 0.30 and improves Locality and
Locality consistency on VOC, COCO-Stuff, and PartImageNet objects, while part-level localization
decreases slightly. STE lowers $R^2$ from 0.572 to 0.522, which matches the trade-off between
reconstruction and concept consistency in \cref{app:sweep}. 

\begin{table}[!htbp]
\centering
\caption{\textbf{Straight-through estimator.} The default setting trained without and with
STE (one training seed). Locality and Locality consistency are multiplied by 100. Bold marks the higher score.}
\label{tab:ste}
\small
\setlength{\tabcolsep}{6pt}
\renewcommand{\arraystretch}{1.15}
\begin{tabular}{@{}lcc@{}}
\toprule
Metric & Without STE & With STE \\
\midrule
$R^2$ & \best{0.572} & $0.522$ \\
C$^2$ (DINOv2) & $0.23$ & \best{0.30} \\
VOC Locality & $60.86$ & \best{62.12} \\
VOC Locality consistency & $49.97$ & \best{50.18} \\
COCO-Stuff Locality & $49.45$ & \best{49.63} \\
COCO-Stuff Locality consistency & $29.70$ & \best{30.14} \\
PartImageNet objects Locality & $71.44$ & \best{73.96} \\
PartImageNet objects Locality consistency & $65.99$ & \best{67.95} \\
PartImageNet parts Locality & \best{46.69} & $46.22$ \\
PartImageNet parts Locality consistency & \best{34.89} & $34.57$ \\
\bottomrule
\end{tabular}
\end{table}

\FloatBarrier
\subsubsection{Form of the Semantic Loss}
\label{app:semantic-loss}

\emph{Does the form of the semantic loss matter?} We replace the two-margin loss of
\cref{sec:method:semantic} with a weighted cosine objective. For each supervised prefix, it
maximizes the code similarity of every patch pair in an image, weighted by the raw teacher
affinity,
\begin{equation}
    \mathcal{L}_{\mathrm{cos}}(P_k)=-\frac{1}{|\Omega|}\sum_{(i,j)\in\Omega} A_{ij}\, s_{ij}^{(k)},
    \label{eq:weighted-cosine}
\end{equation}
where $\Omega$ contains all pairs of distinct patches in the same image, $A_{ij}$ is the cosine
similarity of the teacher features of patches $i$ and $j$, and $s_{ij}^{(k)}$ is the code
similarity of \cref{sec:method:semantic}. This objective has no teacher threshold and no margins. All other settings match the default setting, including the supervised prefixes, STE, and
$\lambda_{\mathrm{sem}}=10$, and we train four seeds.

\cref{tab:semantic-loss} shows that weighted cosine collapses the codes of each image. Same and
Rest both exceed 98, so a labeled region and its surroundings receive nearly identical
codes, whereas \method keeps them apart (57.2 versus 14.8). Every pair with a positive teacher affinity is pulled
together, so nearly all codes of an image become similar. As a result, C$^2$ and
localization stay close to Vanilla MSAE, and decoder stability is lower than for both other
models. Weighted cosine keeps more reconstruction fidelity than \method, but it does not provide
the gains of semantic supervision, which suggests the need for a contrastive loss pushing unrelated patches apart.

\begin{table*}[!htbp]
\centering
\caption{\textbf{Form of the semantic loss.} Weighted cosine replaces the two-margin loss of
\method with an affinity-weighted similarity objective, and all other settings match the default setting. Locality and Locality consistency are averaged over VOC, COCO-Stuff, Cityscapes, and
PartImageNet objects and parts. Same and Rest are within-image scores averaged over VOC,
COCO-Stuff, and PartImageNet objects. Locality, Locality consistency, Same, and Rest are multiplied by 100. Values are means and sample standard deviations over four seeds, or over all six seed pairs for decoder stability.
The default \method is shaded.}
\label{tab:semantic-loss}
\small
\setlength{\tabcolsep}{3.5pt}
\renewcommand{\arraystretch}{1.18}
\begin{tabular}{@{}lcccccccc@{}}
\toprule
& Reconstruction & \multicolumn{2}{c}{C$^2$ $\uparrow$} & Decoder & \multicolumn{2}{c}{Localization} & \multicolumn{2}{c}{Representation Consistency} \\
\cmidrule(lr){3-4}\cmidrule(lr){6-7}\cmidrule(lr){8-9}
Model & $R^2$ $\uparrow$ & DINOv2 & TIPSv2 & stability $\uparrow$ & Locality $\uparrow$ & Consistency $\uparrow$ & Same $\uparrow$ & Rest $\downarrow$ \\
\midrule
Vanilla MSAE & $0.605$\std{0.001} & $0.25$\std{0.002} & $0.19$\std{0.002} & $0.61$\std{0.003} & $50.78$\std{0.31} & $39.21$\std{0.44} & $44.98$\std{0.31} & $21.37$\std{0.23} \\
Weighted cosine & $0.591$\std{0.002} & $0.25$\std{0.001} & $0.20$\std{0.002} & $0.56$\std{0.001} & $50.58$\std{0.19} & $39.11$\std{0.19} & $98.81$\std{0.07} & $98.43$\std{0.08} \\
\rowcolor{ourmethod} \method & $0.524$\std{0.002} & $0.30$\std{0.001} & $0.24$\std{0.001} & $0.63$\std{0.002} & $54.50$\std{0.16} & $42.43$\std{0.32} & $57.24$\std{0.15} & $14.77$\std{0.05} \\
\bottomrule
\end{tabular}
\end{table*}

\FloatBarrier
\subsubsection{Alternative Semantic Teachers}
\label{app:alternative-teachers}

\emph{Can \method use teachers other than DINO?}
The semantic loss only needs patch affinities from a frozen teacher, so \method is not
tied to a particular teacher. To show this, we use TIPSv2-B/14~\citep{tipsv2} as the
teacher. The teacher defines pair
targets for the same patches that the SAE encodes, so both models must split each input
image into the same patch grid. All TIPSv2 models use 14-pixel patches, whereas the default CLIP
ViT-B/16 backbone uses 16-pixel patches. We therefore train matched Vanilla MSAE
and \method models on CLIP ViT-L/14, which also uses 14-pixel patches and gives the same
$16\times16$ grid as the teacher for $224\times224$ inputs. CLIP ViT-L/14 projects each
patch to 768 dimensions instead of 512, so the default expansion factor of 8 gives 6144
concepts for both models. Their cumulative prefixes cover the same fractions of the
dictionary as in the default setting, which gives groups of 384, 768, 1536, and 3456 concepts.
Both models use $k=20$, and training follows the default setting. \method keeps the default loss settings and supervises the first
three prefixes. The goal is to show that \method works with a teacher other than DINO,
not to rank teachers.

Compared with its matched baseline, \method improves C$^2$ under both
references and decoder stability (\cref{tab:tips-teacher-quality}).
Because this model is trained with TIPSv2, its TIPSv2-based C$^2$ partly
reflects agreement with its own teacher. Its DINOv2-based C$^2$ is the more
independent check and also increases, from 0.22 to 0.26.
Reconstruction $R^2$ decreases from 0.568 to 0.543. Locality improves on
all five label sets, while part-level Locality consistency changes little
(\cref{tab:tips-teacher-regions}). Same and Rest both increase, so stronger
agreement within labels is not accompanied by lower similarity to their
surroundings.

\begin{table*}[!htbp]
\centering
\caption{\textbf{Reconstruction, concept consistency, and decoder stability with TIPSv2 supervision.} Values are means and sample standard deviations over four seeds, or all six seed pairs for stability. Bold marks the better mean of the two models in each column.}
\label{tab:tips-teacher-quality}
\small
\setlength{\tabcolsep}{5pt}
\renewcommand{\arraystretch}{1.18}
\begin{tabular}{@{}lcccc@{}}
\toprule
& Reconstruction & \multicolumn{2}{c}{C$^2$ $\uparrow$} & Decoder \\
\cmidrule(lr){3-4}
Model & $R^2$ $\uparrow$ & DINOv2 & TIPSv2 & stability $\uparrow$ \\
\midrule
Vanilla MSAE & \best{0.568}\std{0.001} & $0.22$\std{0.001} & $0.17$\std{0.001} & $0.60$\std{0.002} \\
\method (TIPSv2) & $0.543$\std{0.001} & \best{0.26}\std{0.001} & \best{0.21}\std{0.001} & \best{0.63}\std{0.002} \\
\bottomrule
\end{tabular}
\end{table*}

\begin{table*}[!htbp]
\centering
\caption{\textbf{Localization and within-image representation consistency with TIPSv2 supervision.} Scores are multiplied by 100. Values are four-seed means and sample standard deviations. Bold marks the better mean of the two models per dataset and column. Part localization is object-balanced, while representation scores are label-balanced.}
\label{tab:tips-teacher-regions}
\small
\setlength{\tabcolsep}{3pt}
\renewcommand{\arraystretch}{1.15}
\begin{tabular}{@{}llcccc@{}}
\toprule
& & \multicolumn{2}{c}{Localization} & \multicolumn{2}{c}{Representation Consistency} \\
\cmidrule(lr){3-4}\cmidrule(lr){5-6}
Dataset & Model & Locality $\uparrow$ & Consistency $\uparrow$ & Same $\uparrow$ & Rest $\downarrow$ \\
\midrule
\multirow{2}{*}{VOC} & Vanilla MSAE & $54.38$\std{0.34} & $43.94$\std{0.45} & $32.87$\std{0.35} & \best{10.34}\std{0.40} \\
 & \method (TIPSv2) & \best{59.54}\std{0.29} & \best{46.65}\std{0.28} & \best{62.64}\std{0.71} & $22.61$\std{0.40} \\
\midrule
\multirow{2}{*}{COCO-Stuff} & Vanilla MSAE & $47.90$\std{0.10} & $29.22$\std{0.25} & $33.31$\std{0.38} & \best{11.20}\std{0.38} \\
 & \method (TIPSv2) & \best{49.11}\std{0.04} & \best{29.83}\std{0.20} & \best{59.84}\std{0.53} & $29.71$\std{0.46} \\
\midrule
\multirow{2}{*}{Cityscapes} & Vanilla MSAE & $37.03$\std{0.35} & $25.32$\std{0.43} & $28.74$\std{0.23} & \best{9.20}\std{0.36} \\
 & \method (TIPSv2) & \best{38.66}\std{0.33} & \best{26.87}\std{0.67} & \best{55.02}\std{0.78} & $29.00$\std{0.52} \\
\midrule
\multirow{2}{*}{PartImageNet objects} & Vanilla MSAE & $60.55$\std{0.59} & $55.48$\std{0.92} & $27.94$\std{0.29} & \best{9.56}\std{0.41} \\
 & \method (TIPSv2) & \best{70.09}\std{0.60} & \best{61.46}\std{1.17} & \best{62.18}\std{0.95} & $18.29$\std{0.43} \\
\midrule
\multirow{2}{*}{PartImageNet parts} & Vanilla MSAE & $46.69$\std{0.31} & $35.66$\std{0.67} & $38.18$\std{0.40} & \best{11.76}\std{0.40} \\
 & \method (TIPSv2) & \best{47.11}\std{0.26} & \best{35.68}\std{0.46} & \best{68.53}\std{0.65} & $24.58$\std{0.23} \\
\bottomrule
\end{tabular}
\end{table*}

\FloatBarrier
\subsubsection{Sensitivity to the Teacher Threshold, Margins, and Loss Weight}
\label{app:sweep}

\begin{figure*}[!htbp]
\centering
\includegraphics[width=\textwidth]{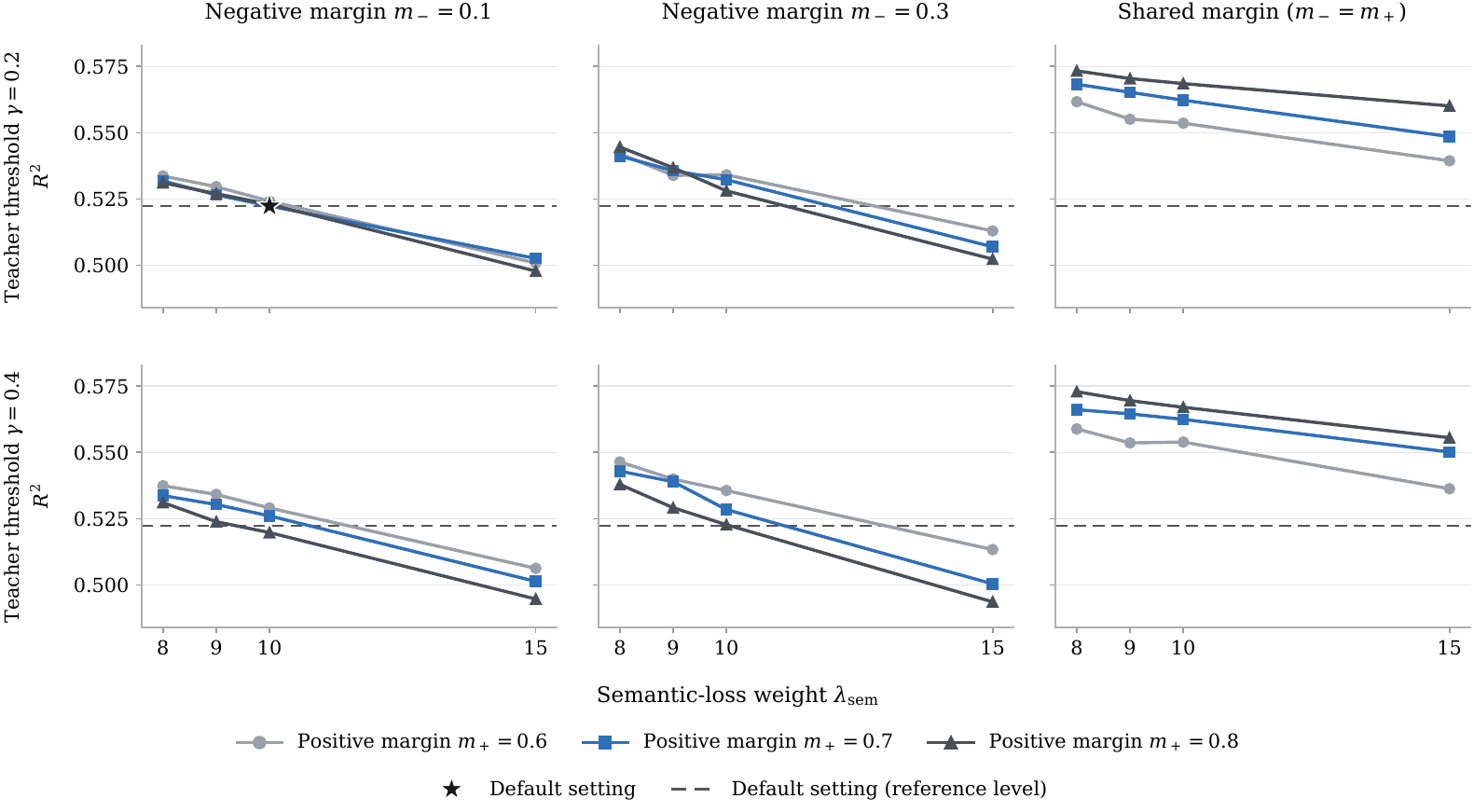}
\caption{\textbf{Sweep, Reconstruction $R^2$ on CC3M validation.} Rows vary the teacher threshold $\gamma$, columns the negative margin $m_-$, lines the positive margin $m_+$, and the horizontal axis the semantic-loss weight $\lambda_{\mathrm{sem}}$. The star marks the default setting and the dashed line its reference level in every panel. Higher is better. One training seed.}
\label{fig:sweep-r2}
\end{figure*}

\begin{figure*}[!htbp]
\centering
\includegraphics[width=\textwidth]{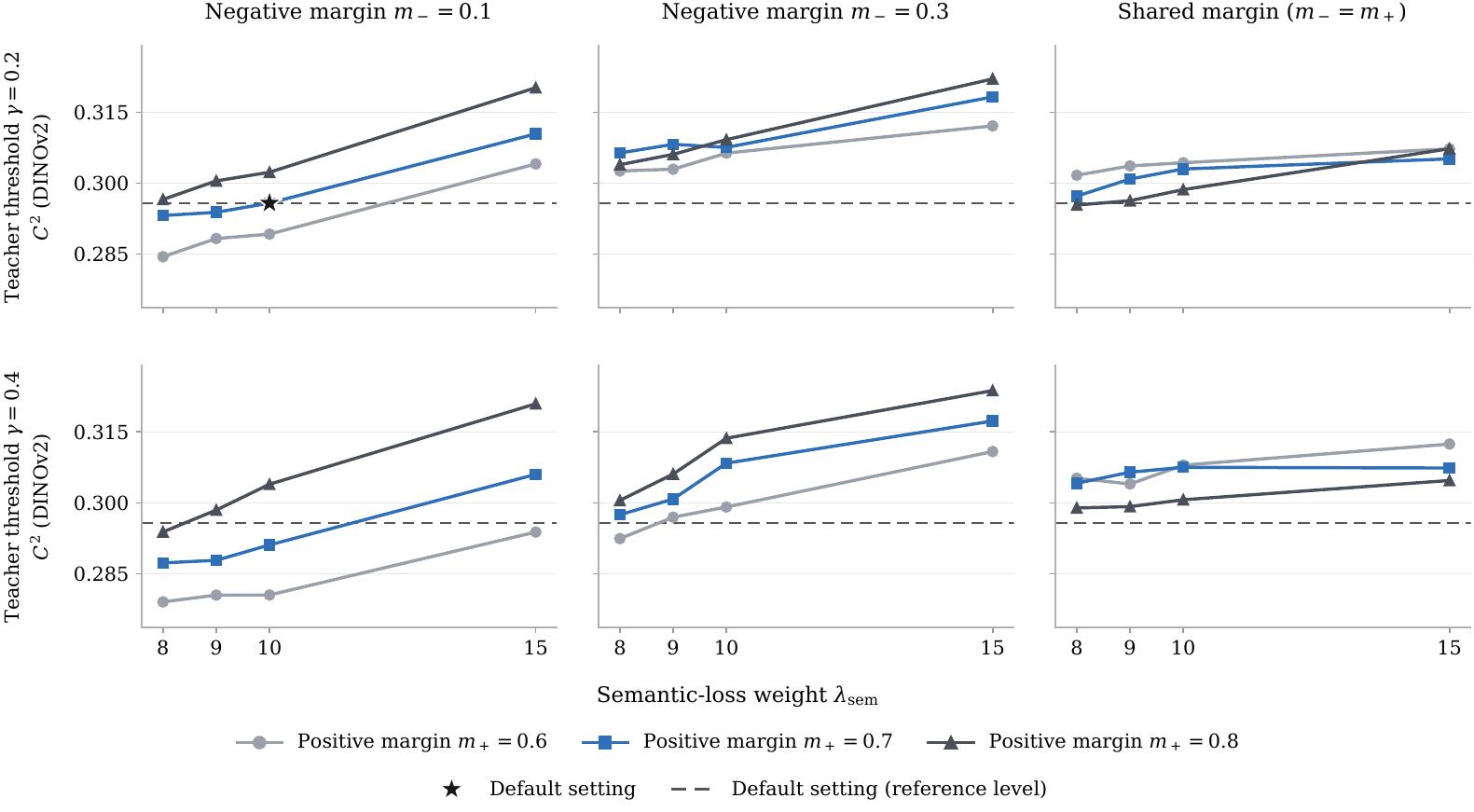}
\caption{\textbf{Sweep, C$^2$ with the DINOv2 reference on ImageNet validation.} Same layout as \cref{fig:sweep-r2}.}
\label{fig:sweep-c2}
\end{figure*}

\begin{figure*}[!htbp]
\centering
\includegraphics[width=\textwidth]{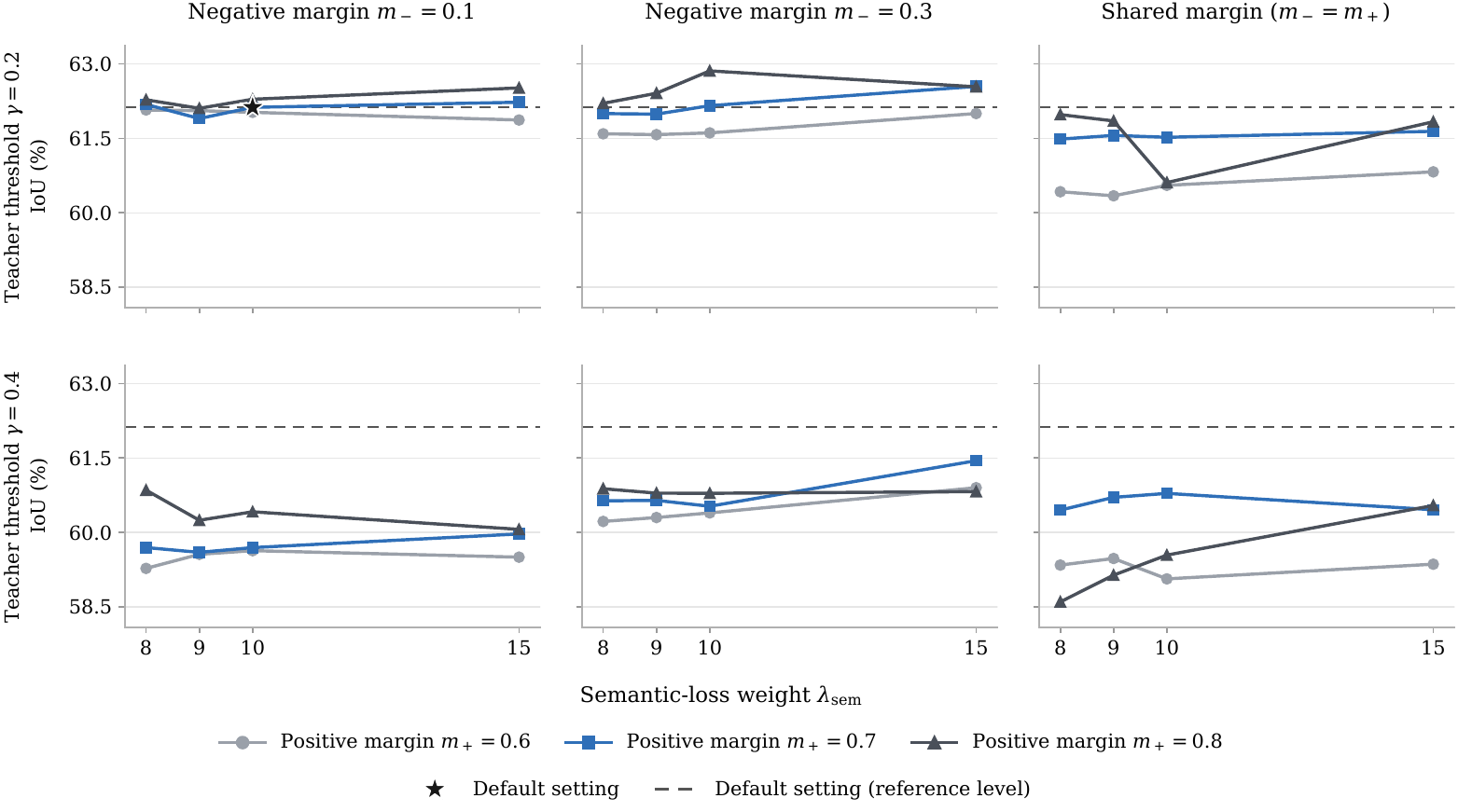}
\caption{\textbf{Sweep, Locality on VOC.} Same layout as \cref{fig:sweep-r2}.}
\label{fig:sweep-voc-l}
\end{figure*}

\begin{figure*}[!htbp]
\centering
\includegraphics[width=\textwidth]{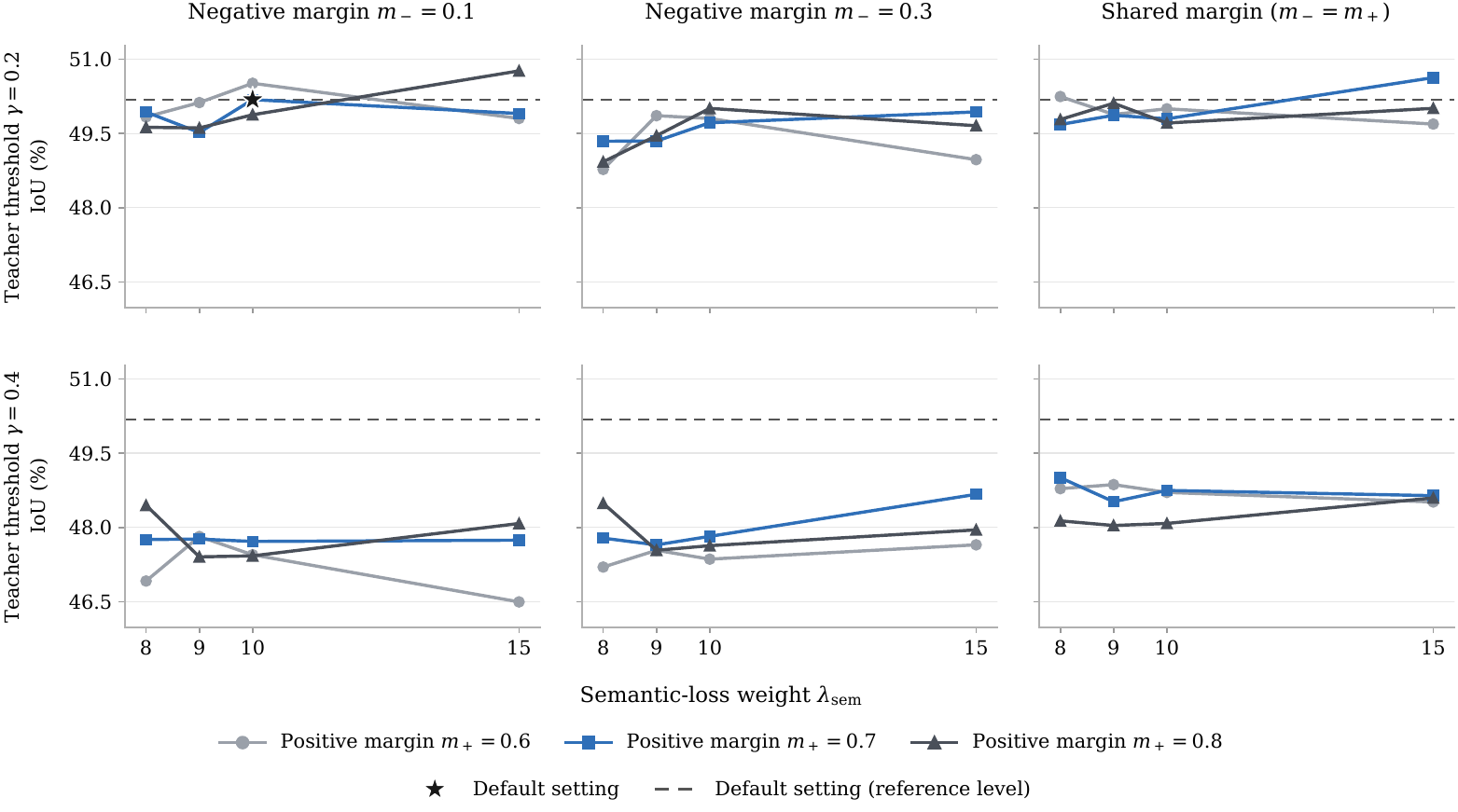}
\caption{\textbf{Sweep, Locality consistency on VOC.} Same layout as \cref{fig:sweep-r2}.}
\label{fig:sweep-voc-c}
\end{figure*}

\begin{figure*}[!htbp]
\centering
\includegraphics[width=\textwidth]{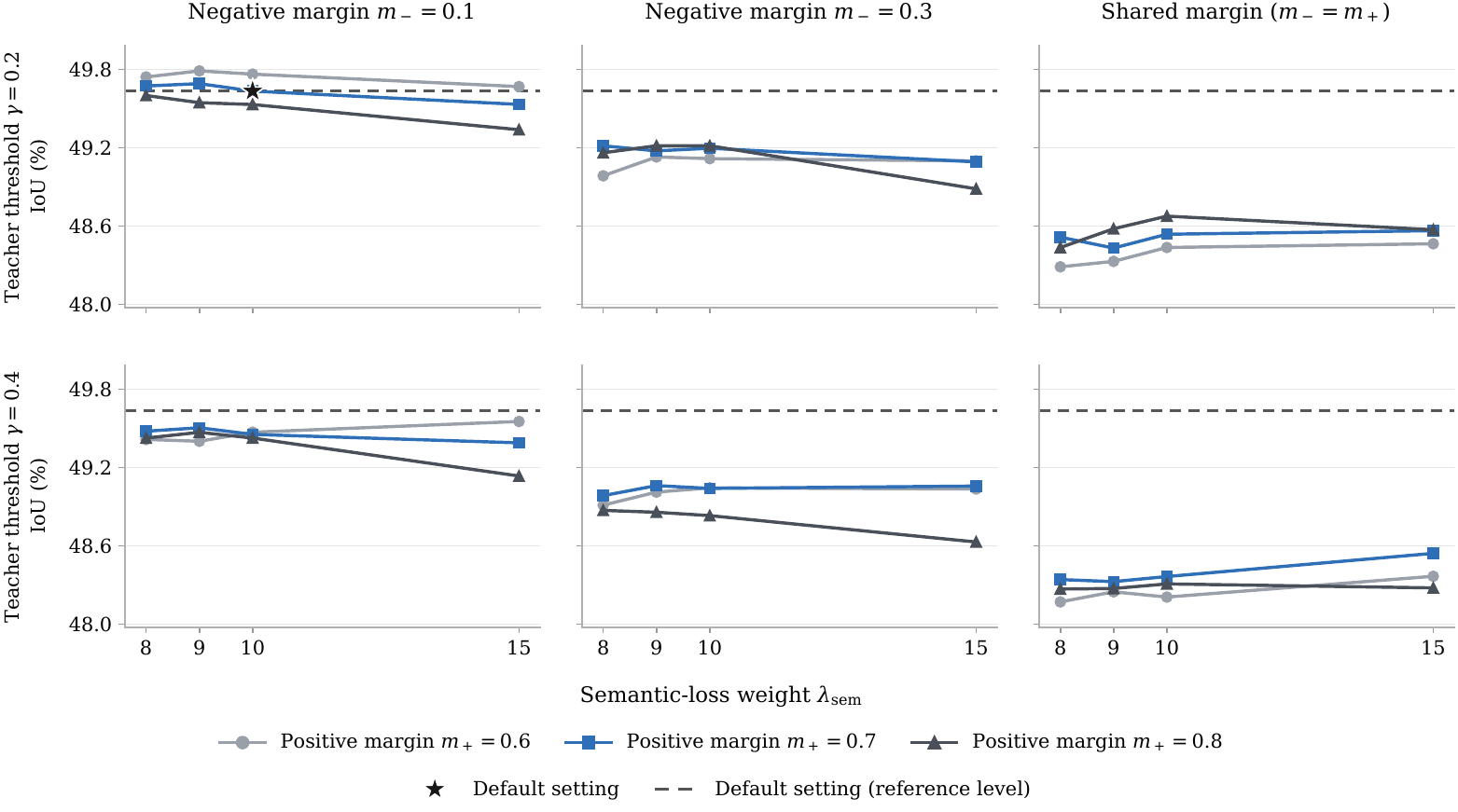}
\caption{\textbf{Sweep, Locality on COCO-Stuff.} Same layout as \cref{fig:sweep-r2}.}
\label{fig:sweep-coco-l}
\end{figure*}

\begin{figure*}[!htbp]
\centering
\includegraphics[width=\textwidth]{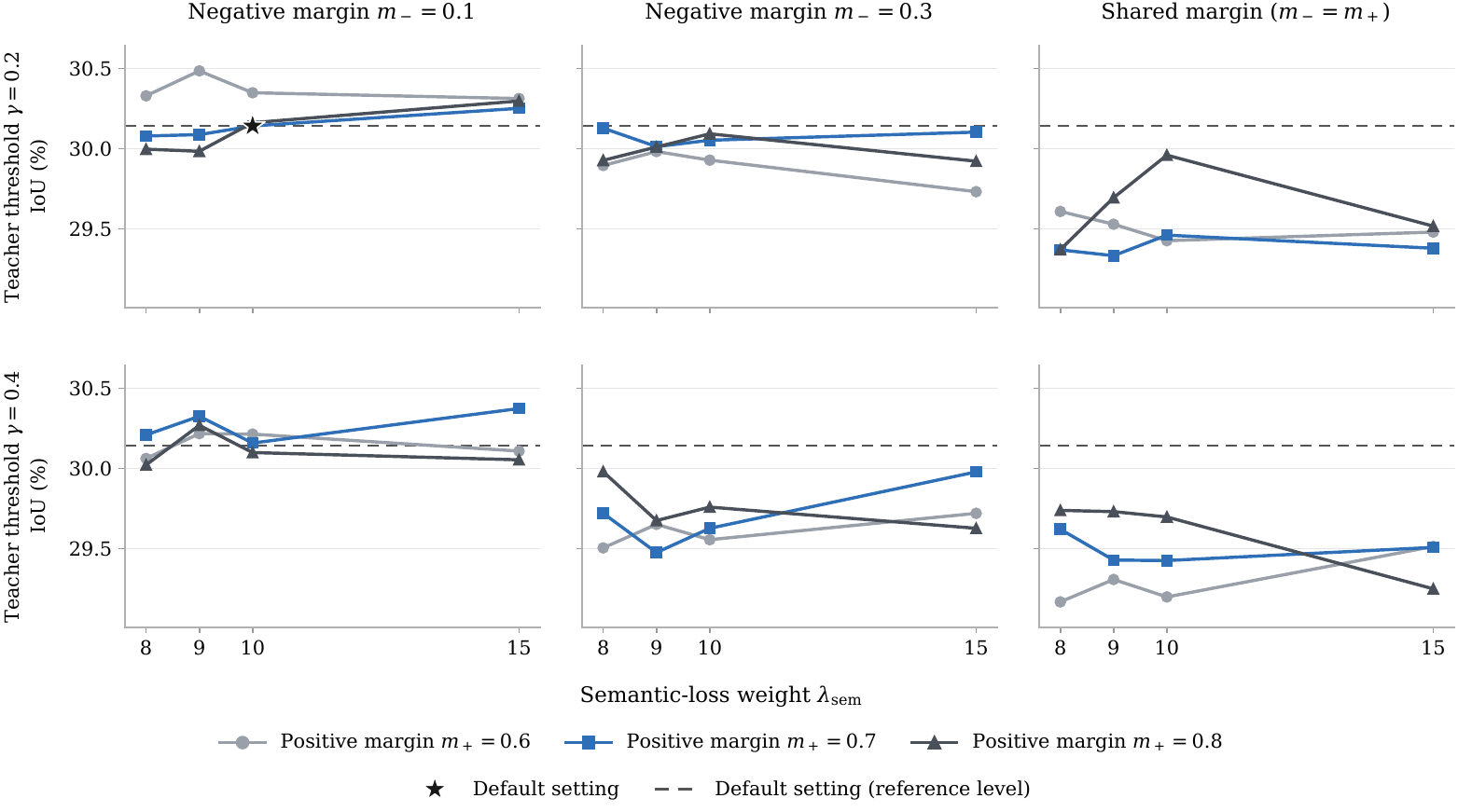}
\caption{\textbf{Sweep, Locality consistency on COCO-Stuff.} Same layout as \cref{fig:sweep-r2}.}
\label{fig:sweep-coco-c}
\end{figure*}

\begin{figure*}[!htbp]
\centering
\includegraphics[width=\textwidth]{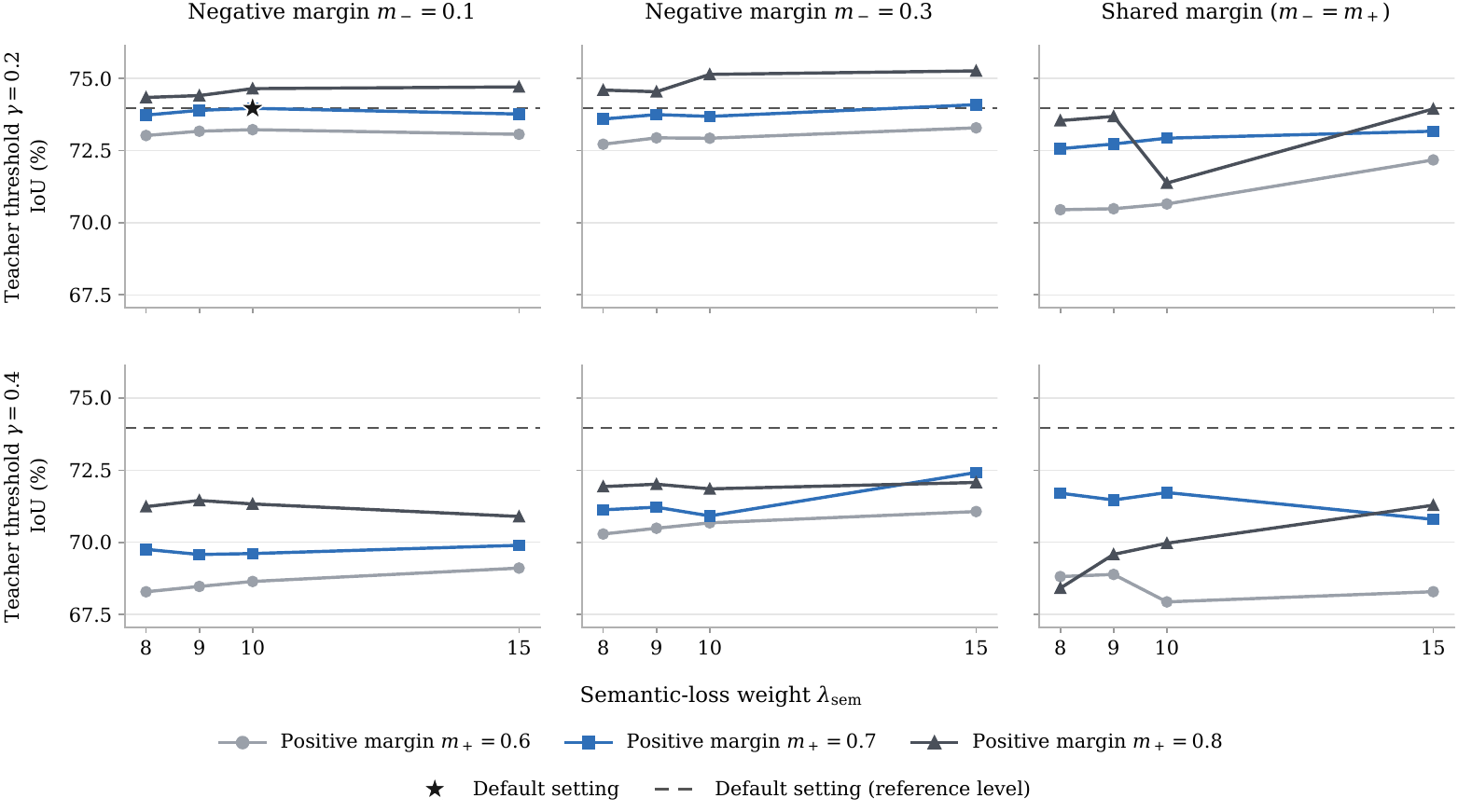}
\caption{\textbf{Sweep, Locality on PartImageNet objects.} Same layout as \cref{fig:sweep-r2}.}
\label{fig:sweep-pino-l}
\end{figure*}

\begin{figure*}[!htbp]
\centering
\includegraphics[width=\textwidth]{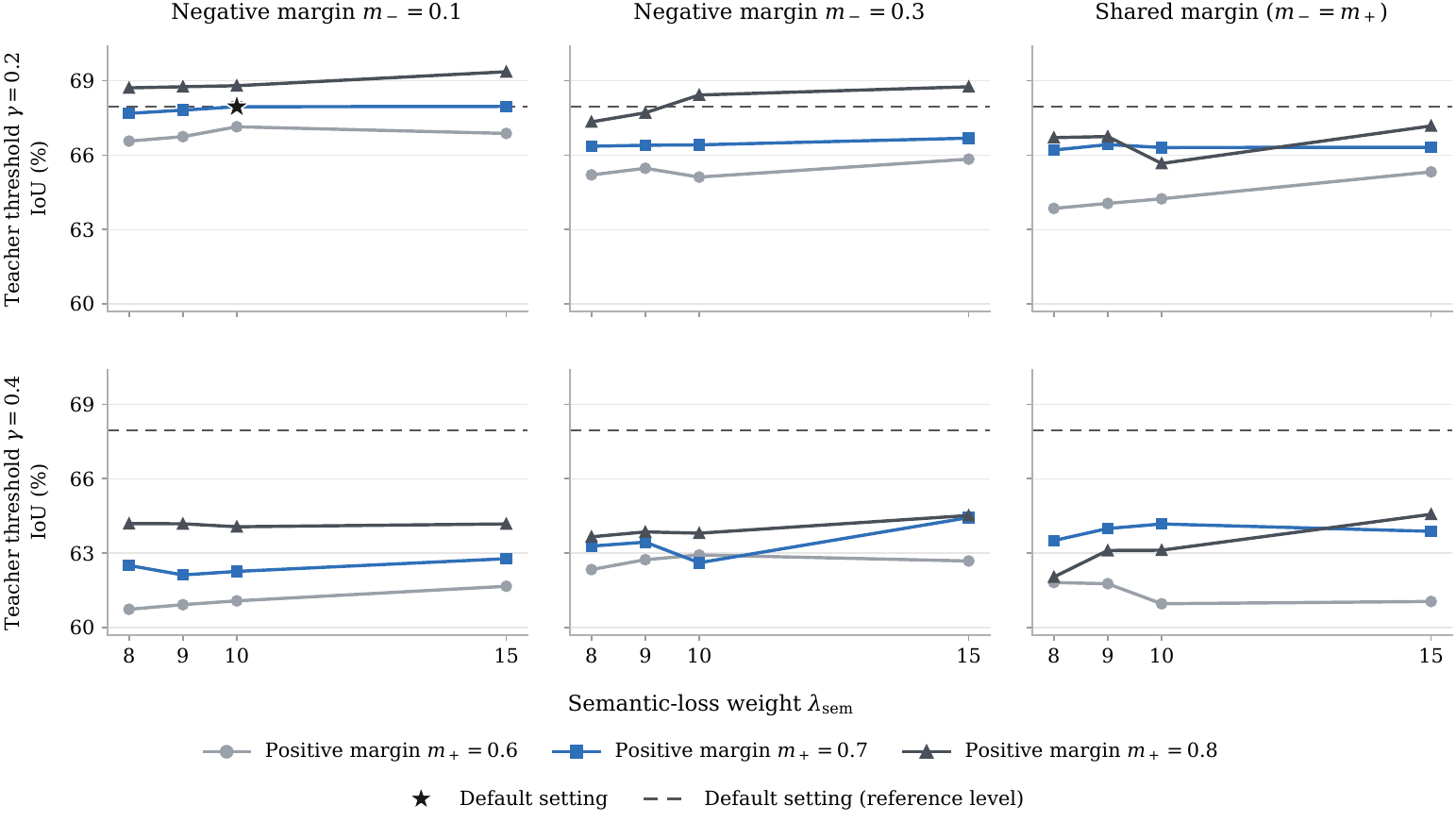}
\caption{\textbf{Sweep, Locality consistency on PartImageNet objects.} Same layout as \cref{fig:sweep-r2}.}
\label{fig:sweep-pino-c}
\end{figure*}

\begin{figure*}[!htbp]
\centering
\includegraphics[width=\textwidth]{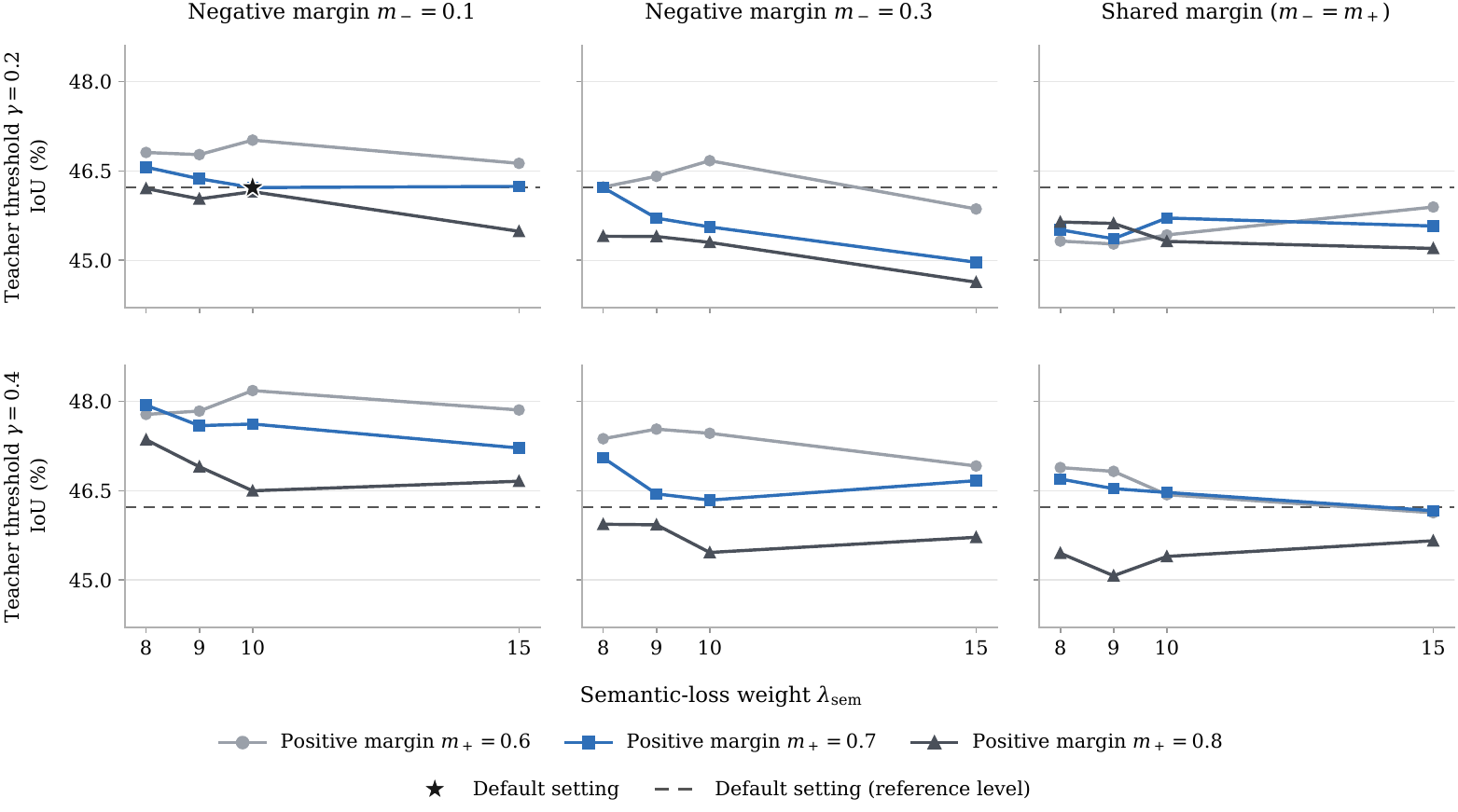}
\caption{\textbf{Sweep, Locality on PartImageNet parts.} Same layout as \cref{fig:sweep-r2}.}
\label{fig:sweep-pinp-l}
\end{figure*}

\begin{figure*}[!htbp]
\centering
\includegraphics[width=\textwidth]{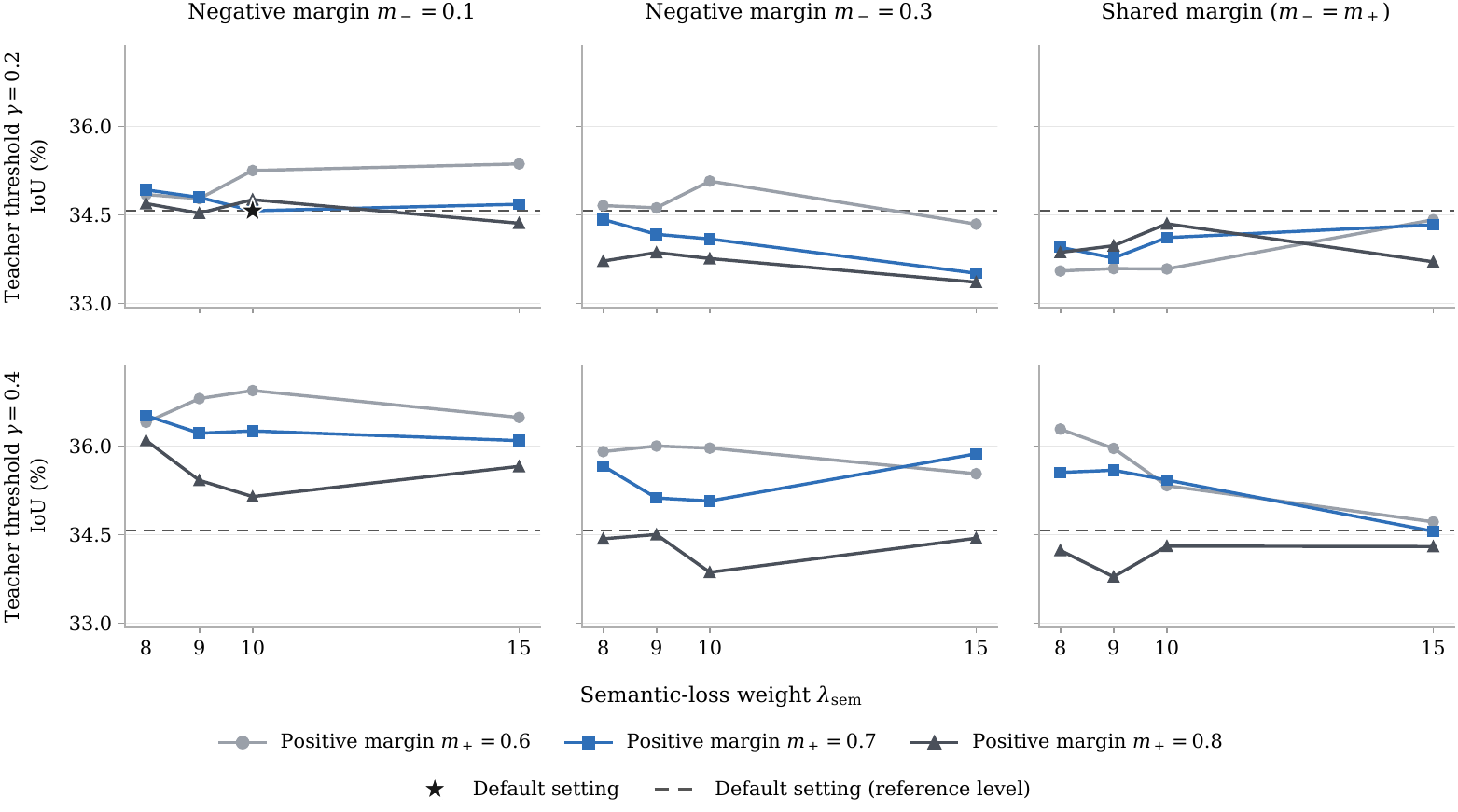}
\caption{\textbf{Sweep, Locality consistency on PartImageNet parts.} Same layout as \cref{fig:sweep-r2}.}
\label{fig:sweep-pinp-c}
\end{figure*}

We train \method with one training seed for all combinations of the teacher threshold
$\gamma\in\{0.2,0.4\}$, the positive margin $m_+\in\{0.6,0.7,0.8\}$, the negative
margin $m_-\in\{0.1,0.3,m_+\}$, and the semantic-loss weight
$\lambda_{\mathrm{sem}}\in\{8,9,10,15\}$, giving 72 settings.
\crefrange{fig:sweep-r2}{fig:sweep-pinp-c} report the results.

No setting is best on every metric. The ten scores are maximized by seven different
settings, and the hyperparameters move the metrics in different directions. The preferred
setting therefore depends on which property matters for the intended use. Averaged over
the other hyperparameters, increasing $\lambda_{\mathrm{sem}}$ from 8 to 15 lowers $R^2$ by about 0.03 and raises C$^2$ by about 0.015, while localization changes by less than 0.6 points. A larger negative margin weakens the separation of unrelated patches. It raises $R^2$ by up to 0.038 and C$^2$ by about 0.01, but lowers localization on
COCO-Stuff and PartImageNet parts. The teacher threshold and the positive margin mainly set
the granularity of the concepts. A lower $\gamma$ or a higher $m_+$ favors whole objects,
whereas a higher $\gamma$ or a lower $m_+$ favors parts.

The default setting ($\gamma=0.2$, $m_+=0.7$, $m_-=0.1$, $\lambda_{\mathrm{sem}}=10$) was
chosen mainly for object-level localization, the focus of our evaluation, and uses
intermediate values of $m_+$ and $\lambda_{\mathrm{sem}}$. Other settings favor
reconstruction, concept consistency, or part-level localization instead, following the
trends above. When reconstruction fidelity matters as much as localization, a larger negative
margin with a smaller $\lambda_{\mathrm{sem}}$ (for example $m_-=0.3$,
$\lambda_{\mathrm{sem}}=8$) gives a more balanced profile, at a small cost in localization.

\end{document}